\documentclass[11pt]{article}
\usepackage{graphicx} 
\usepackage{amsmath, amsthm, amsfonts,amssymb}
\usepackage{bm}
\usepackage{indentfirst}
\usepackage{amsmath}
\usepackage{mathrsfs}
\usepackage{subfiles}
\usepackage{verbatim}
\usepackage{float}
\usepackage{caption}
\usepackage{subcaption}
\usepackage{algorithm}
\usepackage{algorithmic}
\usepackage{longtable}
\usepackage{multirow}
\usepackage{multicol}
\usepackage{xcolor}
\usepackage{latexsym}
\usepackage{amsthm}
\usepackage{amsthm,amsmath,amssymb}
\usepackage[left=1in,right=1in,top=1in,bottom=1in]{geometry}
\usepackage{mathrsfs}
\usepackage{natbib}
\usepackage{booktabs}
\usepackage{siunitx}
\usepackage{adjustbox}

\setcitestyle{authoryear,round}
\usepackage{xr-hyper}
\usepackage[colorlinks, citecolor=blue]{hyperref}

\newtheorem{theorem}{Theorem}
\newtheorem{lemma}{Lemma}
\newtheorem{proposition}{Proposition}
\newtheorem{assumption}{Assumption}
\newtheorem{condition}{Condition}
\newtheorem{definition}{Definition}
\newtheorem{remark}{Remark}
\newtheorem{corollary}{Corollary}
\DeclareMathOperator*{\argmin}{arg\,min}
\DeclareMathOperator*{\argmax}{arg\,max}

\usepackage{array}

\title{Information Borrowing for Multi-Group Fair Classification with Sparse Intersectional Groups}

\author{Kaifeng Zhang\thanks{Department of Statistical Science, Duke University}, ~ Zhengchi Ma\thanks{Department of Electrical \& Computer Engineering, Duke University}, ~ Linjun Zhang\thanks{Department of Statistics, Rutgers University} ~ and ~ Anru R. Zhang\thanks{Department of Biostatistics \& Bioinformatics and Department of Computer Science, Duke University}}

\date{}

\begin{document}

\maketitle

\begin{abstract}
Fair classification with multiple sensitive attributes faces two challenges: intersectional groups may contain too few observations for reliable estimation, while enforcing fairness across all groups requires coordinating an increasing number of classification thresholds. We study these problems under Range Equity of Opportunity, which constrains the maximum difference in true positive rates (TPRs) across intersectional groups. We propose Multi-Group Information Borrowing for Fair Classification (MIB-Fair), which exploits low-order interactions among sensitive attributes to borrow information across groups. We develop a joint estimator of conditional class probabilities and a synthetic TPR estimator that uses positive calibration observations from other groups. Under a rank condition on the donor groups, the latter applies even to groups with no positive calibration observations. We further establish an equivalent common-interval formulation of Range Equity of Opportunity, which reduces joint threshold optimization to separate group-specific calculations and a one-dimensional search. We establish uniform estimation bounds and high-probability fairness and excess-risk guarantees. In simulations and an analysis of U.S. mortgage applications, MIB-Fair achieved a smaller unfairness level than competing methods at comparable test accuracy, even with many intersectional groups.
\end{abstract}

\section{Introduction}\label{sec:intro}

Fair classification aims to control disparities in predictive outcomes across demographic groups while maintaining predictive accuracy. In many applications, fairness must be considered not only across groups defined by individual sensitive attributes but also across their intersections. For example, consider a loan approval system in which applicants are classified by four attributes: race (three categories), gender (two), age (three), and income level (three). Examining fairness with respect to each attribute separately involves only 3, 2, 3, and 3 groups, respectively. Yet these same attributes define $3\times 2\times 3\times 3=54$ intersectional groups. A classifier may exhibit similar true positive rates across the categories of each attribute when considered separately (e.g., male versus female), yet exhibit substantial differences in TPRs between particular intersectional groups, such as older, low-income Black men and younger, high-income White women. Such intersectional disparities may remain undetected when fairness is assessed separately for each sensitive attribute. This phenomenon, related to fairness gerrymandering \citep{kearns2018preventing}, illustrates why enforcing Equal Opportunity \citep{hardt2016equality} for individual sensitive attributes does not guarantee fairness across their intersections. Ensuring fairness across multiple sensitive attributes instead requires controlling disparities over the entire collection of 54 intersectional groups.

This requirement creates a difficult statistical problem. As the population is divided into increasingly fine intersectional groups, the observations available within each group become fewer and often highly uneven. Suppose, for example, that one of the 54 groups contains no positive-label observations in a held-out calibration sample. Its empirical true positive rate (TPR) is not merely imprecise; it cannot be computed. Consequently, the effect of changing that group's classification threshold cannot be assessed directly from its positive calibration observations. Such difficulties in estimating fairness and evaluating predictive performance for small intersectional groups have been documented by \cite{foulds2020bayesian} and \cite{herlihy2024structured}. They are particularly consequential when fairness is measured by the largest TPR difference across all intersectional groups: even a single poorly observed group may determine the maximum disparity, yet excluding that group would leave its fairness unaddressed.

Data sparsity, however, is only one side of the problem. Even if the classification scores and TPR curves were known for every group, constructing a classifier that satisfies fairness constraints across all intersectional groups remains computationally challenging. A threshold-based classifier allows a separate decision threshold for each group, so 54 groups give rise to 54 thresholds that must be coordinated. Adjusting one threshold can change the largest or smallest group-specific TPR, thereby affecting the fairness constraint on the entire collection of groups. A naive grid search with $m$ candidate thresholds per group would involve $m^K$ possible combinations. Thus, increasing the number of intersectional groups creates two distinct difficulties: fewer observations are available to estimate each group's quantities, while more group-specific decisions must be coordinated to achieve simultaneous fairness. Increasing the sample size may alleviate the first difficulty, but does not by itself remove the second.

We approach these difficulties through two distinct forms of structure. The first concerns the relationships among intersectional groups. Building on the use of main effects and interactions in models for cross-classified data \citep{volfovsky2014hierarchical}, we consider low-order group interaction representations that allow observations from different groups to contribute to estimation while retaining group-specific differences. The second concerns the Range Equity of Opportunity constraint itself. Requiring the maximum difference among group-specific TPRs to be at most $\alpha$ is equivalent to requiring all these TPRs to lie within a common interval $[s,s+\alpha]$. For a fixed interval, the threshold adjustments can be determined separately across groups, leaving only a one-dimensional search over $s$. The former is a statistical modeling restriction that enables information borrowing; the latter is an exact characterization of the fairness constraint that simplifies optimization. Together, they provide the basis for our proposed method, Multi-Group Information Borrowing for Fair Classification (MIB-Fair).

Our main contributions are summarized as follows.

\begin{enumerate}
\item \textbf{Information borrowing for conditional class probability estimation.} We develop a joint local polynomial estimator under an order-$q$ group interaction model. Its uniform estimation error is governed by group-specific effective sample sizes, allowing observations from other groups to improve estimation for sparsely observed intersectional groups.

\item \textbf{Synthetic TPR estimation for sparse intersectional groups.} We construct a synthetic TPR estimator using positive calibration observations from donor groups while preserving the target group's fitted score. We derive weights that minimize an upper bound on estimation variance and establish a uniform error bound across groups and thresholds. Under the donor rank condition, estimation remains possible even for groups without positive calibration observations.

\item \textbf{Simultaneous intersectional fairness control and excess-risk analysis.} We characterize the fair Bayes-optimal classifier under Range Equity of Opportunity and develop MIB-Fair, which reduces joint multigroup threshold optimization to separate group-specific calculations and a one-dimensional search. We establish multigroup fairness control and excess-risk guarantees, quantifying the effects of score estimation, synthetic TPR estimation, and independent selection.
\end{enumerate}

\begin{figure}[!htbp]
  \centering
  \includegraphics[width=\linewidth]{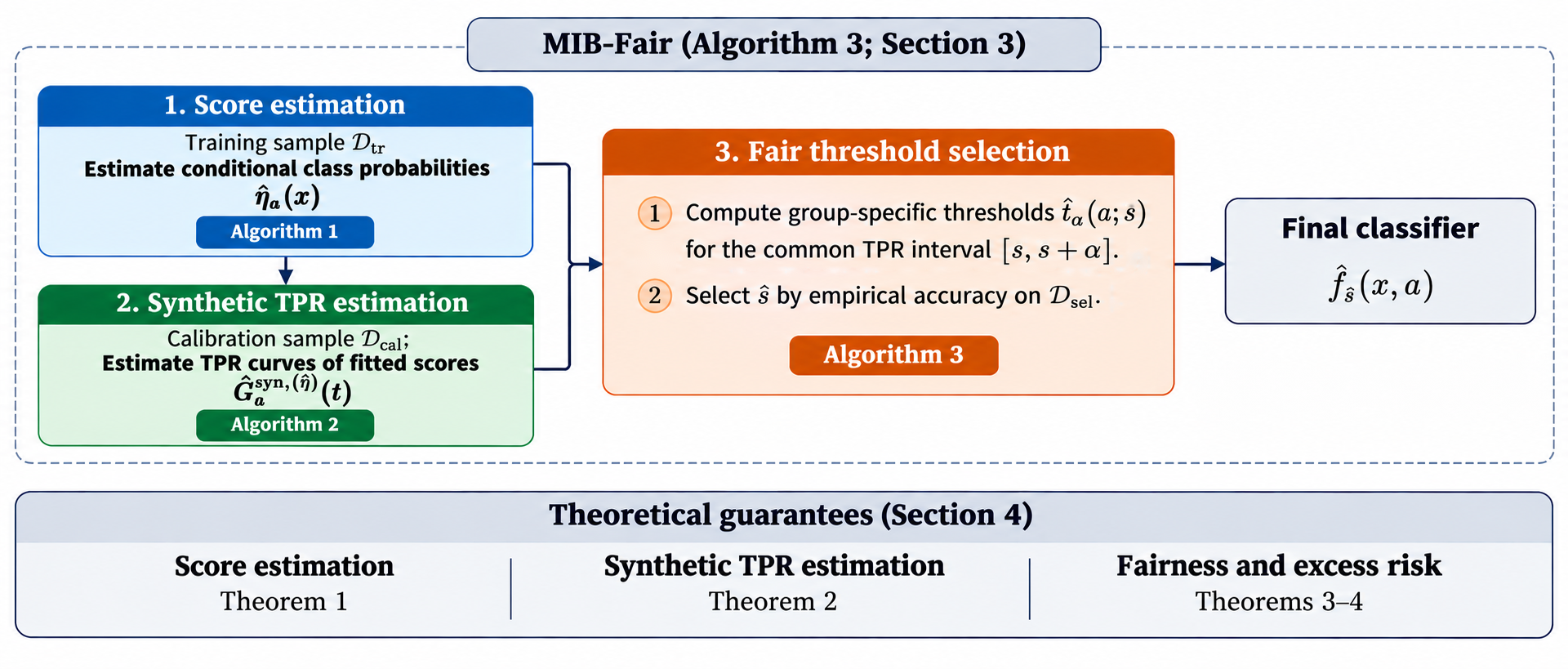}
  \caption{Overview of the MIB-Fair framework.}
  \label{fig:mib_pipeline}
\end{figure}

Figure~\ref{fig:mib_pipeline} provides an overview of the MIB-Fair methodology and its theoretical guarantees.

\subsection{Related Literature}\label{subsec:related}

Intersectional disparities have been documented in various prediction tasks \citep{buolamwini2018gender}, and intersectional and subgroup fairness have been studied through several fairness criteria and statistical approaches \citep{kearns2018preventing,hebert2018multicalibration,kearns2019empirical,foulds2020intersectional,molina2022bounding,gohar2023survey}. In particular, Bayesian models and structured regression have been used to improve the estimation of fairness and predictive performance for small groups \citep{foulds2020bayesian,ji2020can,miller2021model,piratla2021active,herlihy2024structured}. Related work develops statistical inference for fairness auditing \citep{cherian2024statistical} and information borrowing for small-group counterfactual fairness assessment \citep{wastvedt2025counterfactual}. These estimation methods primarily assess the performance of an existing prediction system. Constructing a fair classifier presents a different challenge. For example, \citet{ma2026synthetic} investigate how training-data imbalance affects fairness and propose synthetic data augmentation to improve Equal Opportunity while controlling predictive accuracy. In contrast, threshold-based fairness calibration operates on a given prediction model: changing a group's classification threshold also changes its TPR. Thus, fairness calibration requires accurate estimates across possible thresholds, rather than only a performance estimate for a fixed classifier.

Existing approaches to fair learning with underrepresented groups address data imbalance through data collection, reweighting, and robust learning \citep{chen2018my,hashimoto2018fairness,chai2022fairness,wang2022towards}. Other approaches rely on group-specific training or shared models. For example, \citet{dwork2018decoupled} and \citet{ustun2019fairness} study group-specific classifiers, and \citet{zhao2022scaling} use group-specific models and knowledge distillation, while \citet{shui2022learning,tarzanagh2023fairness,do2023joint} consider joint modeling across groups. Other studies consider pooling or different fairness measures \citep{cousins2024pool,islam2023differential,tian2024multifair}. These approaches do not directly address the estimation of group-specific TPR curves required for threshold selection under Range Equity of Opportunity. \citet{kim2026doubly} address data sparsity by imposing fairness constraints only on selected subgroup-subsets with sufficient data. Our setting instead retains every intersectional group in the fairness constraint and borrows information across groups to estimate the corresponding TPR curves.

Fair classifier construction has also been studied extensively through pre-processing \citep{kamiran2012data,feldman2015certifying,calmon2017optimized,johndrow2019algorithm}, constrained optimization \citep{zafar2017fairness,agarwal2018reductions,donini2018empirical,celis2019classification,hu2024sequentially}, and post-processing \citep{hardt2016equality,chzhen2019leveraging,xian2023fair,chen2024post,xian2024unified}; see \citet{he2025fairness} for a review. Several works characterize fair Bayes classifiers under different disparity measures and investigate the trade-off between fairness and classification risk \citep{corbett2017algorithmic,menon2018cost,zeng2022fair,gaucher2023fair,zeng2026bayes,yang2026bayes}. Related theoretical work studies the statistical limits of fair learning and finite-sample fairness guarantees \citep{woodworth2017learning,li2022fairee,zeng2024minimax,zhang2024fair}, as well as minimax rates in fair regression \citep{chzhen2022minimax}. In particular, \citet{hou2024finite} establish finite-sample fairness and excess-risk guarantees, including extensions to multicategory sensitive attributes. A separate statistical difficulty arises, however, when the group-specific quantities required for fairness calibration cannot be reliably estimated from each group's own data.

\subsection{Organization}

The remainder of this paper is organized as follows. Section~\ref{sec:setup} introduces the statistical setting, the Range Equity of Opportunity criterion, and the order-$q$ group interaction features. Section~\ref{sec:estimation} presents the MIB-Fair procedure: information-borrowing estimators for conditional class probabilities and group-specific TPR curves, followed by fair threshold selection. Section~\ref{sec:theory} collects the assumptions and establishes estimation, fairness, and excess-risk guarantees. Sections~\ref{sec:simulation} and~\ref{sec:realdata} report simulation studies and an application to the Home Mortgage Disclosure Act data, respectively. Section~\ref{sec:discussion} concludes with a discussion. The Supplementary Material contains additional implementation details and all proofs. Its sections, equations, and results are numbered with the prefix~S.

\section{Problem Formulation and Preliminaries}\label{sec:setup}

\subsection{Notation and Statistical Setting}
For any positive integer $m$, let $[m]:=\{1,\ldots,m\}$. We use $\mathbf{1}(\cdot)$ to denote the indicator function and $\otimes$ to denote the Kronecker product. For a vector $u$, a matrix $M$, and a function $g$, let $\|u\|_2$, $\|M\|_F$, and $\|g\|_\infty=\sup_x|g(x)|$ denote the Euclidean, Frobenius, and supremum norms, respectively. For two positive sequences $\{a_n\}$ and $\{b_n\}$, we write $a_n\lesssim b_n$ if $a_n\leq Cb_n$ for some constant $C>0$ independent of the sample sizes and the number of groups, but possibly depending on the fixed regularity constants in the assumptions. We write $a_n\gtrsim b_n$ if $b_n\lesssim a_n$, and $a_n\asymp b_n$ if both $a_n\lesssim b_n$ and $b_n\lesssim a_n$ hold.

Let $(X,Y,A)\sim P$, where $X\in\mathcal X\subseteq\mathbb R^p$, $Y\in\{0,1\}$, and $A=(A_1,\ldots,A_d)\in\mathcal A=\mathcal A_1\times\cdots\times\mathcal A_d$ denotes the sensitive attributes, with $\mathcal A_j=[K_j]$ for $j\in[d]$. The total number of intersectional groups is $K=\prod_{j=1}^dK_j$, and each $a=(a_1,\ldots,a_d)\in\mathcal A$ specifies an intersectional group. We observe i.i.d. samples $\{(X_i,Y_i,A_i)\}_{i=1}^n$. Throughout the paper, $\mathbb P(\cdot)$ and $\mathbb E(\cdot)$ denote probability and expectation under $P$. The observations are randomly partitioned into three mutually disjoint subsamples $\mathcal D_{\mathrm{tr}}$, $\mathcal D_{\mathrm{cal}}$, and $\mathcal D_{\mathrm{sel}}$, used for score estimation, calibration, and selection, respectively. We use the same notation for the corresponding index sets when needed. For $a\in\mathcal A$ and $y\in\{0,1\}$, let $p_a=\mathbb P(A=a)$ and $p_{y,a}=\mathbb P(Y=y,A=a)$. Define $n_a=\sum_{i=1}^n\mathbf{1}(A_i=a)$ and $n_{a,y}=\sum_{i=1}^n\mathbf{1}(A_i=a,Y_i=y)$. The conditional class probability function is defined by $\eta_a(x)=\mathbb P(Y=1\mid X=x,A=a)$, and we write $\eta_A(X)=\mathbb P(Y=1\mid X,A)$.

Throughout, we assume that $p_{1,a}>0$ and $p_{0,a}>0$ for every $a\in\mathcal A$, so that $\eta_a$, the conditional distributions of $X$ given $(Y,A)$, and the group-specific true positive rates defined below are well defined. This positivity requirement imposes no positive lower bound on $p_{1,a}$ or $p_{0,a}$, and a group may have few or no observations in a given sample.

\subsection{Multi-Group Fair Classification}\label{subsec:fair-setup} 
For a classifier $f:\mathcal X\times\mathcal A\to\{0,1\}$, let $\widehat Y_f=f(X,A)$ denote its prediction. Define the overall misclassification risk as $R(f)=\mathbb P(f(X,A)\neq Y)$ and the group-wise misclassification risk as $R_a(f)=\mathbb P(f(X,A)\neq Y,A=a)$. By the definition of $\eta_a$, the overall risk can be written as 
\begin{align*} 
R(f)=\mathbb P(Y=1)-\mathbb E\left[f(X,A)\{2\eta_A(X)-1\}\right]. 
\end{align*} 
In the absence of fairness constraints, the Bayes classifier therefore assigns label $1$ whenever $\eta_a(x)>1/2$.

We consider fairness in terms of the true positive rate (TPR) across intersectional groups. For each $a\in\mathcal A$, define
\begin{align*}
\mathrm{TPR}_a(f)=\mathbb P(f(X,A)=1\mid Y=1,A=a).
\end{align*}
Let $\mathcal B(\mathcal X)$ denote the Borel $\sigma$-field on $\mathcal X$, and define the positive-class conditional distribution by $\mu_a^+(B)=\mathbb P(X\in B\mid Y=1,A=a)$ for $B\in\mathcal B(\mathcal X)$. Then
\begin{align*}
\mathrm{TPR}_a(f)=\int_{\mathcal X}f(x,a)\,d\mu_a^+(x).
\end{align*}
{Both expressions remain valid for a randomized classifier $f:\mathcal X\times\mathcal A\to[0,1]$, where $f(x,a)$ is the probability of predicting label $1$, with $R(f)$ and $\mathrm{TPR}_a(f)$ averaged over the randomization.}

To measure the disparity in TPRs across all $K$ intersectional groups, we consider Range Equity of Opportunity, defined as the maximum pairwise difference in group-specific TPRs.
\begin{definition}[Range Equity of Opportunity Unfairness Metric]\label{def:range_eoo}
For a classifier $f$, define
\begin{align*}
\mathcal U_{\mathrm{EOO}}^{(\mathrm{range})}(f) = \max_{a,b\in\mathcal A}\left|\mathrm{TPR}_a(f)-\mathrm{TPR}_b(f)\right|= \max_{a\in\mathcal A}\mathrm{TPR}_a(f)-\min_{a\in\mathcal A}\mathrm{TPR}_a(f).
\end{align*}
\end{definition}
Unlike a criterion based on average differences, this constraint requires the TPR discrepancy between every pair of intersectional groups to remain within the prescribed tolerance. In particular, a large discrepancy involving a single group cannot be offset by smaller discrepancies among the remaining groups.

The maximum-based nature of Range Equity of Opportunity makes its estimation sensitive to errors in individual group TPRs. To see this, suppose $\widehat{\mathrm{TPR}}_a(f)$ estimates $\mathrm{TPR}_a(f)$ for each $a\in\mathcal A$. Then
\begin{align*}
\left|\mathcal U_{\mathrm{EOO}}^{(\mathrm{range})}(f)-\left\{\max_{a\in\mathcal A}\widehat{\mathrm{TPR}}_a(f)-\min_{a\in\mathcal A}\widehat{\mathrm{TPR}}_a(f)\right\}\right|\leq 2\max_{a\in\mathcal A}\left|\widehat{\mathrm{TPR}}_a(f)-\mathrm{TPR}_a(f)\right|.
\end{align*}
Thus, a uniform bound on the group-specific TPR estimation errors directly controls the estimation error in Range Equity of Opportunity. Small average estimation error alone does not provide such control.

For a given fairness tolerance $\alpha\in[0,1]$, we seek a classifier that minimizes the misclassification risk subject to the Range Equity of Opportunity constraint. Let $\mathcal F$ denote the class of measurable classifiers from $\mathcal X\times\mathcal A$ to $\{0,1\}$. We define the fair Bayes-optimal classifier $f_\alpha^*$ as a solution to
\begin{align}\label{eq:fair_optimization}
f_\alpha^*\in\underset{f\in\mathcal F}{\argmin}\ R(f)\quad\text{subject to}\quad\mathcal U_{\mathrm{EOO}}^{(\mathrm{range})}(f)\leq\alpha.
\end{align}
By the expression for $R(f)$, this is equivalent to maximizing $\mathbb E[f(X,A)\{2\eta_A(X)-1\}]$ under the same fairness constraint.

The optimization problem depends on the unknown conditional class probability functions $\eta_a$ and the positive-class conditional distributions $\mu_a^+$. Estimating these quantities separately can be unreliable when some intersectional groups contain few observations. To address this difficulty, we introduce the order-$q$ group interaction features used for information borrowing across groups.

For each group $a$, let $x_a^{(q)}\in\mathbb R^{p_q}$ denote its order-$q$ group interaction feature vector. This vector encodes the attribute levels of group $a$ and their interactions up to order $q$. It consists of a constant term, reference-level indicators, and their products. For $q=1$, only the constant term and main effects are included. For $q=d$, we have a saturated representation with $p_d=K$. We focus on $1\leq q<d$, so that $p_q<K$. If the feature vectors of a subset of groups span $\mathbb R^{p_q}$, the feature vectors of all other groups can be expressed as linear combinations of them. This is the basis for information borrowing under the order-$q$ models introduced below. See {Section}~\ref{app:features} {of the Supplementary Material} for the detailed construction of $x_a^{(q)}$.

\section{\texorpdfstring{Methodology}{Methodology}}\label{sec:estimation}
MIB-Fair has three steps, each using its own subsample. Section~\ref{subsec:eta_estimation} estimates the conditional class probabilities from the training sample $\mathcal D_{\mathrm{tr}}$. Section~\ref{subsec:tpr_estimation} estimates the TPR curves of the fitted scores from the calibration sample $\mathcal D_{\mathrm{cal}}$. Section~\ref{subsec:threshold} selects group-specific thresholds, using the selection sample $\mathcal D_{\mathrm{sel}}$ to choose a common TPR interval.

\subsection{Conditional Class Probability Estimation}\label{subsec:eta_estimation}
We begin by estimating the conditional class probability functions $\eta_a$ from the training sample $\mathcal D_{\mathrm{tr}}$.

\begin{assumption}[Order-$q$ structure for $\eta_a$]\label{ass:eta_ANOVA}
    For a fixed interaction order $q$ satisfying $1\leq q<d$, there exists a coefficient function $b:\mathcal{X}\to\mathbb{R}^{p_q}$ such that, for every $a\in\mathcal A$ and $x\in\mathcal X$,
\begin{align*}
\eta_a(x)=x_a^{(q)\top}b(x).
\end{align*}
\end{assumption}
Assumption~\ref{ass:eta_ANOVA} imposes an order-$q$ group interaction structure on the conditional class probability functions $\eta_a$. The representation $x_a^{(q)\top}b(x)$ is a varying-coefficient model whose regressors are the group interaction features \citep{hastie1993varying,cai2000efficient}. Related main-effect and interaction decompositions appear in regression models for cross-classified groups \citep{volfovsky2014hierarchical,lim2015learning} and in nonparametric regression \citep{gu1993smoothing}.

When $q<d$, the number of coefficient functions $p_q$ can be substantially smaller than the number of intersectional groups $K$. Rather than estimating each $\eta_a$ separately, Algorithm \ref{alg:eta} estimates the common coefficient function $b(x)$ using observations from multiple groups.

Let $n_b^{\mathrm{tr}}$ denote the number of training observations in group $b$, let $n^{\mathrm{tr}}=|\mathcal D_{\mathrm{tr}}|$, and let $\mathcal D_\eta=\{b\in\mathcal A:n_b^{\mathrm{tr}}>0\}$ denote the groups observed in the training sample. The group information matrix is
\begin{align*} M_{\eta,q}=\sum_{b\in\mathcal D_\eta}n_b^{\mathrm{tr}}x_b^{(q)}x_b^{(q)\top}. \end{align*}
To estimate all $p_q$ components of the coefficient function, the feature vectors of the observed groups must span $\mathbb R^{p_q}$. This leads to the following rank condition. Throughout the paper, assumptions restrict the data-generating distribution, whereas conditions concern the realized samples, and our results are stated conditionally on them. Condition~\ref{ass:fullrank_eta} depends only on which groups appear in the training sample, so it can be checked before the method is applied.

\begin{condition}[Training rank condition]\label{ass:fullrank_eta}
    Conditional on the observed training group labels, the feature vectors $\{x_b^{(q)}:b\in\mathcal D_\eta\}$ span $\mathbb R^{p_q}$, or equivalently, $M_{\eta,q}$ is invertible.
\end{condition}
By property (iii) in {Section}~\ref{subsec:neff} {of the Supplementary Material}, Condition~\ref{ass:fullrank_eta} does not require every intersectional group to contain training observations when $q<d$. In contrast, for $q=d$ it requires all $K$ groups to be observed.

Under this condition, the effective sample size of group $a$ is $n_{\mathrm{eff}}^\eta(a)=\{x_a^{(q)\top}M_{\eta,q}^{-1}x_a^{(q)}\}^{-1}$ (Definition~\ref{def:neff} in {Section}~\ref{subsec:neff} {of the Supplementary Material}).

If $b$ has smoothness of order $\beta>0$ (Assumption~\ref{ass:smooth} in Section~\ref{subsec:assumptions}), it admits a Taylor polynomial approximation of degree $r_\beta=\lceil\beta\rceil-1$, with an error of order $h^\beta$ within a neighborhood of radius $h$. This motivates using local polynomial regression to estimate $b(x)$ \citep{fan2018local,cai2000efficient}. Let $S_{r_\beta}=\{s\in\mathbb N_0^p:|s|\le r_\beta\}$ denote the multi-indices of degree at most $r_\beta$, where $|s|=\sum_{j=1}^ps_j$, and let $m_\beta=|S_{r_\beta}|=\binom{p+r_\beta}{r_\beta}$. For $u\in\mathbb R^p$, write $u^s=\prod_{j=1}^pu_j^{s_j}$ and $s!=\prod_{j=1}^ps_j!$, and define the local polynomial basis
\begin{align*}
\phi_{r_{\beta}}(u)=\left(\frac{u^{s}}{s!}:s\in S_{r_{\beta}}\right)^{\top}\in\mathbb{R}^{m_{\beta}}.
\end{align*}

For a target group $a$ with bandwidth $h_a>0$ and a query point $x\in\mathcal X$, we approximate each of the $p_q$ components of $b$ near $x$ by a polynomial of degree $r_\beta$ in $(x'-x)/h_a$, whose constant terms equal $b(x)$. We fit the $p_q\times m_\beta$ coefficient matrix by
\begin{align}\label{eq:lp_objective}
\widehat\Theta_a(x)\in\argmin_{\Theta\in\mathbb R^{p_q\times m_\beta}}\sum_{i\in\mathcal D_{\mathrm{tr}}}\mathcal K\!\left(\frac{X_i-x}{h_a}\right)\left\{Y_i-x_{A_i}^{(q)\top}\Theta\,\phi_{r_\beta}\!\left(\frac{X_i-x}{h_a}\right)\right\}^2,
\end{align}
where $\mathcal K:\mathbb R^p\to[0,\infty)$ is a kernel. For each training observation $i$, the group interaction features $x_{A_i}^{(q)}$ determine the relevant linear combination of these coefficients, while $\phi_{r_\beta}$ accounts for the variation in $X_i$ around $x$. The estimates are the constant terms of the fitted local polynomials, $\widehat b_a(x)=\widehat\Theta_a(x)\phi_{r_\beta}(0)$, and $\widehat\eta_a(x)=\Pi_{[0,1]}\{x_a^{(q)\top}\widehat b_a(x)\}$, where $\Pi_{[0,1]}$ denotes projection onto $[0,1]$. The criterion \eqref{eq:lp_objective} {depends on the target group only through} the bandwidth $h_a$, which is tuned to the effective sample size of {that group. Hence $\widehat b_a$ carries the subscript $a$.}

Algorithm~\ref{alg:eta} chooses the bandwidth $h_a$ to balance the local polynomial approximation error, of order $h_a^\beta$, against the stochastic error, of order $\{\Lambda_\eta(\delta_\eta)/(n_{\mathrm{eff}}^\eta(a)h_a^p)\}^{1/2}$, where $\delta_\eta\in(0,1)$ is a failure probability and $\Lambda_\eta(\delta_\eta):=p\log(en^{\mathrm{tr}})+\log\{2K(p_qm_\beta)^2/\delta_\eta\}$. Section~\ref{subsec:est-theory} explains these two orders. The resulting bandwidth shrinks as the effective sample size of the target group grows.

\begin{algorithm}
\caption{Information-Borrowing Local Polynomial Estimation}
    \begin{algorithmic}\label{alg:eta}
        \REQUIRE Training data $\mathcal D_{\mathrm{tr}}$, order-$q$ group interaction features $\left\{x_{a}^{(q)}\in\mathbb{R}^{p_q}:a\in\mathcal{A}\right\}$, smoothness parameter $\beta>0$, kernel function $\mathcal K:\mathbb R^p\to[0,\infty)$, failure probability $\delta_\eta\in(0,1)$
        \STATE Compute $M_{\eta,q}=\sum_{b\in\mathcal A}n_b^{\mathrm{tr}}x_b^{(q)}x_b^{(q)\top}$
        \FOR{each $a \in \mathcal{A}$}
        \STATE Compute $n_{\mathrm{eff}}^{\eta}(a)=\left[x_{a}^{(q)\top}M_{\eta,q}^{-1}x_{a}^{(q)}\right]^{-1}$
        \STATE Select $h_{a}\asymp\left[\frac{\Lambda_\eta(\delta_\eta)}{n_{\mathrm{eff}}^{\eta}(a)}\right]^{1/(2\beta+p)}$
        \STATE For each query point $x$, compute $\widehat\Theta_a(x)$ by solving \eqref{eq:lp_objective}
        \STATE Compute $\widehat{b}_{a}(x)=\widehat{\Theta}_{a}(x)\phi_{r_{\beta}}\!\left(0\right)$ and $\widehat{\eta}_{a}(x)=\Pi_{[0,1]}\!\left\{x_{a}^{(q)\top}\widehat{b}_{a}(x)\right\}$
        \ENDFOR
        \RETURN $\left\{\widehat{\eta}_{a},\,n_{\mathrm{eff}}^{\eta}(a),\,h_{a}:a\in\mathcal{A}\right\}$
    \end{algorithmic}

\end{algorithm}

\subsection{Synthetic True Positive Rate Estimation}\label{subsec:tpr_estimation}

Having estimated the conditional class probability functions using Algorithm~\ref{alg:eta}, we next consider group-specific true positive rates. For each target group $a\in\mathcal A$ and threshold $t\in[-1,1]$, consider the classifier that assigns label 1 when $2\widehat\eta_a(x)-1>t$. Conditional on the fitted score functions, its population true positive rate is
\begin{align}\label{eq:target_tpr_curve}
G_a^{(\widehat\eta)}(t) &= P\left(2\widehat\eta_a(X)-1>t\mid Y=1,A=a,\widehat\eta\right).
\end{align}
The curve $G_a^{(\widehat\eta)}$ depends on both the fitted target-group score and the positive-class conditional distribution $\mu_a^+$. Our objective is to estimate this curve using the independent calibration sample.

Direct empirical estimation of $G_a^{(\widehat\eta)}(t)$ requires positive calibration observations from group $a$. Its accuracy deteriorates when these observations are scarce, and the empirical TPR cannot be computed when none are observed.

\begin{assumption}[Order-$q$ structure for $\mu_a^+$]\label{ass:A2}
    For the same interaction order $q$ as in Assumption~\ref{ass:eta_ANOVA}, there exists an $\mathbb{R}^{p_q}$-valued finite signed measure $C=\left(C_{1},\ldots,C_{p_q}\right)^{\top}$ on $(\mathcal{X},\mathcal{B}(\mathcal{X}))$ such that, for every $a\in\mathcal{A}$ and every $B\in\mathcal{B}(\mathcal{X})$,
\begin{align*}
\mu_{a}^{+}(B)=x_{a}^{(q)\top}C(B),
\end{align*}
where $C(B):=\left(C_{1}(B),\ldots,C_{p_q}(B)\right)^{\top}\in\mathbb{R}^{p_q}$.
\end{assumption}
Assumption~\ref{ass:A2} imposes an order-$q$ group interaction structure on $\mu_a^+$, the conditional distribution of $X$ given $Y=1$ and $A=a$. The restriction applies to $\mu_a^+(B)$ for every measurable set $B$, rather than only to conditional means or TPRs at individual thresholds. Main effects and interactions of this kind have been defined through contrasts of group-specific distribution functions \citep{akritas1997nonparametric,brunner2001nonparametric} and directly for probability measures \citep{griffin2013comparing,groppe2025optimal}. For $q<d$, the $K$ group-specific distributions are represented through $p_q$ finite signed measures. {The component measures may take negative values, since main effects and interactions describe differences between probability measures.} Thus, Assumption~\ref{ass:A2} permits differences in the positive-class conditional distributions across groups while excluding interactions of order greater than $q$, without specifying a parametric family for these distributions.

\begin{remark}[Common Group Interaction Structure]
Assumptions~\ref{ass:eta_ANOVA} and~\ref{ass:A2} impose the same order-$q$ interaction structure on two distinct conditional quantities, $\eta_a$ and $\mu_a^+$, enabling information borrowing in score and TPR estimation. {The two restrictions are compatible, and in general neither implies the other. By Proposition~\ref{prop:conditional-compatibility} in Section~\ref{app:structure-compatibility} of the Supplementary Material, any admissible pair is realized by a joint distribution, with group-specific class prevalences and covariate distributions determined by Bayes' rule. Section~\ref{subsec:approx-structure} treats approximate structures.}
\end{remark}

Let $n_{b,1}^{\mathrm{cal}}$ denote the number of positive calibration observations in group $b$, and define the positive donor set $\mathcal D_1=\{b\in\mathcal A:n_{b,1}^{\mathrm{cal}}>0\}=\{b_1,\ldots,b_{J_1}\}$, where $J_1=|\mathcal D_1|$. We call the groups in $\mathcal D_1$ {\it donor groups}, following the donor pool of synthetic control methods \citep{abadie2010synthetic}. Unlike synthetic control weights, the weights used below may be negative. Define the feature matrix of the donor groups, the diagonal matrix of their positive calibration counts, and the corresponding group information matrix by
\begin{align*}
X_D &= \left(x_{b_1}^{(q)},\ldots,x_{b_{J_1}}^{(q)}\right),\qquad
N_1=\operatorname{diag}\left(n_{b_1,1}^{\mathrm{cal}},\ldots,n_{b_{J_1},1}^{\mathrm{cal}}\right),\\
M_{1,q} &= X_DN_1X_D^\top=\sum_{b\in\mathcal D_1}n_{b,1}^{\mathrm{cal}}x_b^{(q)}x_b^{(q)\top}.
\end{align*}

\begin{condition}[Donor rank condition]\label{ass:fullrank}
    Conditional on the observed calibration group-label pairs, the feature vectors $\{x_b^{(q)}:b\in\mathcal D_1\}$ span $\mathbb R^{p_q}$, or equivalently, $X_D$ has full row rank and $M_{1,q}$ is invertible.
\end{condition}
Under Condition~\ref{ass:fullrank}, the donor feature vectors span $\mathbb R^{p_q}$. Consequently, for each target group $a$, there exists a weight vector $\omega_a=(\omega_{a,b}:b\in\mathcal D_1)^\top$ satisfying $X_D\omega_a=x_a^{(q)}$. Under Assumption~\ref{ass:A2}, these weights express $\mu_a^+$ as a linear combination of the donor distributions $\mu_b^+$; see \eqref{eq:syn_distribution_identity} in {Section}~\ref{app:syn-deriv} {of the Supplementary Material}.

Thus, we can estimate $G_a^{(\widehat\eta)}$ by applying the target group’s fitted score $\widehat\eta_a$ to positive calibration observations from the donor groups and combining the resulting empirical proportions using these coefficients, even when group $a$ has no positive calibration observations; see \eqref{eq:syn_generic}.

As shown in {Section}~\ref{app:syn-deriv} {of the Supplementary Material}, conditional on the training data and calibration group-label pairs, every such choice of weights gives an unbiased estimate of the target TPR. The weights are not unique when $J_1>p_q$, and different choices, although all unbiased, can have different variances. We choose the weights to minimize a common upper bound on the conditional variance of the estimated TPR; see \eqref{pro:1}. The resulting bound is $1/\{4n_{\mathrm{eff}}(a)\}$ by \eqref{eq:syn_effective_size}, where $n_{\mathrm{eff}}(a)$ is the effective sample size computed from the positive calibration counts (Definition~\ref{def:neff}).

\begin{algorithm}
    \caption{Synthetic True Positive Rate Estimation}
    \begin{algorithmic}\label{alg:syntpr}
        \REQUIRE Fitted scores $\{\widehat\eta_a:a\in\mathcal A\}$, calibration data $\mathcal D_{\mathrm{cal}}$, order-$q$ group interaction features $\{x_a^{(q)}:a\in\mathcal A\}$
        \STATE Compute $M_{1,q}=\sum_{b\in\mathcal D_1}n_{b,1}^{\mathrm{cal}}x_b^{(q)}x_b^{(q)\top}$
        \FOR{each $a \in \mathcal{A}$}
        \STATE Compute $\omega_a^\star=N_1X_D^\top M_{1,q}^{-1}x_a^{(q)}$
        \STATE Compute $\widehat{G}_a^{\mathrm{syn},(\hat{\eta})}(t)=\sum_{b\in\mathcal D_1}\omega_{a,b}^\star\frac{1}{n_{b,1}^{\mathrm{cal}}}\sum_{i:A_i=b,Y_i=1}\mathbf{1}\{2\hat{\eta}_a(X_i)-1>t\}$ for every $t\in[-1,1]$
        \ENDFOR
        \RETURN $ \left\{\hat{G}_a^{\mathrm{syn},(\hat{\eta})}(t):a\in\mathcal{A},t\in[-1,1]\right\}$
    \end{algorithmic}
\end{algorithm}

The weights $\omega_a^\star$ may be negative, although they sum to one because the group interaction features include a constant component. As a result, the synthetic TPR estimate may lie outside $[0,1]$ and need not decrease as the threshold $t$ increases. {By Theorem~\ref{thm:alpha}, any such increase is at most twice the uniform estimation error of the curve.}

Both estimators in Sections~\ref{subsec:eta_estimation} and~\ref{subsec:tpr_estimation} borrow information across groups through the same order-$q$ interaction features, but use different samples and target different quantities. Algorithm~\ref{alg:eta} estimates the conditional class probabilities, while Algorithm~\ref{alg:syntpr} uses these fitted scores to estimate the group-specific TPR curves. Table~\ref{tab:estimators} summarizes their common structure and main differences.

\begin{table}[H]
\centering
\small
\renewcommand{\arraystretch}{1.15}
\begin{tabular}{>{\raggedright\arraybackslash}p{3.1cm}>{\raggedright\arraybackslash}p{5.8cm}>{\raggedright\arraybackslash}p{5.8cm}}
\toprule
 & Conditional class probability & Synthetic TPR \\
\midrule
Target & $\eta_a(x)$ & $G_a^{(\widehat\eta)}(t)$ \\
Structure & Assumption~\ref{ass:eta_ANOVA}: $\eta_a(x)=x_a^{(q)\top}b(x)$ & Assumption~\ref{ass:A2}: $\mu_a^+(B)=x_a^{(q)\top}C(B)$ \\
Sample & $\mathcal D_{\mathrm{tr}}$ & positive observations in $\mathcal D_{\mathrm{cal}}$ \\
Counts & $n_b^{\mathrm{tr}}$ & $n_{b,1}^{\mathrm{cal}}$ \\
Rank condition & Condition~\ref{ass:fullrank_eta}: $M_{\eta,q}$ invertible & Condition~\ref{ass:fullrank}: $M_{1,q}$ invertible \\
Effective sample size & $n_{\mathrm{eff}}^\eta(a)$ & $n_{\mathrm{eff}}(a)$ \\
Fit & kernel-weighted least squares, local in $x$ (Algorithm~\ref{alg:eta}) & least squares for each threshold $t$ (Algorithm~\ref{alg:syntpr}) \\
Error bound & Theorem~\ref{thm:eta_error}: $\epsilon_\eta$ & Theorem~\ref{thm:alpha}: $\epsilon_a$, of order $\{\log(K/\delta)/n_{\mathrm{eff}}(a)\}^{1/2}$ \\
Used in & excess risk (Theorem~\ref{thm:riskUB}) & fairness and excess risk (Theorems~\ref{thm:unfairness_under_control} and~\ref{thm:riskUB}) \\
\bottomrule
\end{tabular}
\caption{The two information-borrowing estimators of Section~\ref{sec:estimation}.}
\label{tab:estimators}
\end{table}

\subsection{\texorpdfstring{Fair Threshold Selection}{Fair Threshold Selection}}\label{subsec:threshold}
The estimators in Sections~\ref{subsec:eta_estimation} and~\ref{subsec:tpr_estimation} provide the conditional class probabilities and true positive rate curves needed for classification. The remaining task is to choose group-specific thresholds so that the resulting classifier satisfies Range Equity of Opportunity while maintaining low misclassification risk.

The condition $\max_{a\in\mathcal A}\mathrm{TPR}_a-\min_{a\in\mathcal A}\mathrm{TPR}_a\leq\alpha$ holds if and only if there exists an $s\in[0,1-\alpha]$ such that all group-specific true positive rates lie in the common interval $[s,s+\alpha]$.

For a fixed $s\in[0,1-\alpha]$, define
\begin{align*}
\mathcal F_s(\alpha) &= \left\{f\in\mathcal F:s\leq\mathrm{TPR}_a(f)\leq s+\alpha,\ \forall a\in\mathcal A\right\}.
\end{align*}

Write $S^{(\eta)}(x,a)=2\eta_a(x)-1$ for the true classification score, and let $G_a^{(\eta)}(t)=P(S^{(\eta)}(X,a)>t\mid Y=1,A=a)$ denote the corresponding TPR curve. The following {assumption} ensures that this curve is continuous, allowing the required true positive rates to be attained by deterministic threshold classifiers.

\begin{assumption} \label{ass:no_atom}
For every $a\in\mathcal{A}$ and $t\in[-1,1]$,
    \begin{align*} 
    P(S^{(\eta)}(X,A) = t \mid Y=1, A=a) = 0. 
    \end{align*}
\end{assumption}

\begin{proposition} \label{pro:bayes-optimal}
Suppose Assumption~\ref{ass:no_atom} holds, and let $\alpha\in[0,1]$. For each $s\in[0,1-\alpha]$, define the group-wise tuning parameters
\begin{align*} 
t_{\alpha}^*(a,s) = \begin{cases} 0, & \text{if } G_a^{(\eta)}(0) \in [s, s+\alpha], \\ \inf\left\{t \in [0,1] : G_a^{(\eta)}(t) \leq s+\alpha\right\}, & \text{if } G_a^{(\eta)}(0) > s+\alpha, \\ \sup\left\{t \in [-1,0] : G_a^{(\eta)}(t) \geq s\right\}, & \text{if } G_a^{(\eta)}(0) < s. \end{cases}
\end{align*}
Then the minimizer of $R(f)$ over $\mathcal{F}_s(\alpha)$ is
\begin{align*} 
f_s^*(x,a) = \mathbf{1}\{S^{(\eta)}(x,a) > t_{\alpha}^*(a,s)\}. \end{align*}
Moreover, if $s_\alpha^* \in \arg\min_{s \in [0,1-\alpha]} R(f_s^*)$, then $f_\alpha^* = f_{s_\alpha^*}^*$ is the Bayes-optimal classifier under the constraint $\mathcal{U}^{(\mathrm{range})}_{\mathrm{EOO}}(f) \le \alpha$.
\end{proposition}

In the following discussion, let $s^*=s_\alpha^*$ and $t_a^*=t_\alpha^*(a,s^*)$. For any fixed $s$, Proposition~\ref{pro:bayes-optimal} shows that the optimal threshold adjustments can be determined separately for each group. If the true positive rate at the unadjusted threshold $t=0$ already lies within $[s,s+\alpha]$, no adjustment is required; otherwise, the threshold is adjusted to satisfy the corresponding boundary condition. Since $t=0$ minimizes the unconstrained misclassification risk, moving the threshold farther than necessary can only increase the risk. Consequently, the original optimization over $K$ group-specific thresholds is reduced to a one-dimensional search over $s$, together with $K$ separate threshold calculations for each candidate value. This reduction is exact at the population level and preserves the original fairness constraint.

{Algorithm~\ref{alg:multi} applies this rule to the fitted scores and the synthetic TPR curves. These curves are step functions, and the fitted scores may contain ties, so a deterministic threshold can skip over the interval $[s,s+\alpha]$. We therefore randomize at the threshold. Write $S^{(\widehat\eta)}(x,a)=2\widehat\eta_a(x)-1$ for the fitted score. For $t\in[-1,1]$ and $\tau\in[0,1]$, the classifier with threshold pair $(t,\tau)$ predicts $1$ when $S^{(\widehat\eta)}(x,a)>t$, predicts $0$ when $S^{(\widehat\eta)}(x,a)<t$, and predicts $1$ with probability $\tau$ when $S^{(\widehat\eta)}(x,a)=t$. Its true positive rate for group $a$ and the corresponding synthetic estimate are
\begin{align*}
G_a^{(\widehat\eta)}(t,\tau)&=P\left(S^{(\widehat\eta)}(X,a)>t\mid Y=1,A=a,\widehat\eta\right)+\tau\,P\left(S^{(\widehat\eta)}(X,a)=t\mid Y=1,A=a,\widehat\eta\right),\\
\widehat G_a^{\mathrm{syn},(\widehat\eta)}(t,\tau)&=\sum_{b\in\mathcal D_1}\frac{\omega_{a,b}^\star}{n_{b,1}^{\mathrm{cal}}}\sum_{i\in\mathcal D_{\mathrm{cal}}:A_i=b,Y_i=1}\left[\mathbf 1\left\{S^{(\widehat\eta)}(X_i,a)>t\right\}+\tau\,\mathbf 1\left\{S^{(\widehat\eta)}(X_i,a)=t\right\}\right].
\end{align*}
Setting $\tau=0$ recovers $G_a^{(\widehat\eta)}(t)$ and $\widehat G_a^{\mathrm{syn},(\widehat\eta)}(t)$ from Section~\ref{subsec:tpr_estimation}, and setting $\tau=1$ gives the corresponding curves for the weak threshold rule $\mathbf 1\{S^{(\widehat\eta)}(x,a)\ge t\}$. If the fitted scores have a continuous distribution, ties occur with probability zero, and the classifier coincides with the deterministic rule $\mathbf 1\{S^{(\widehat\eta)}(x,a)>t\}$. Ties are common, however, when covariates are discrete or rounded, as in the HMDA data of Section~\ref{sec:realdata}, or when fitted probabilities are clipped to $[0,1]$.}

\begin{algorithm}[H]
\caption{Multi-Group Information Borrowing for Fair Classification \textbf{(MIB-Fair)}}\label{alg:multi}
\begin{algorithmic}
\REQUIRE Training data $D_{\mathrm{tr}}$, calibration data $D_{\mathrm{cal}}$, selection data $D_{\mathrm{sel}}$, fairness level $\alpha$, candidate grid $\mathcal S\subseteq[0,1-\alpha]$
\STATE Estimate $\widehat\eta_a(x)$ using Algorithm~\ref{alg:eta} on $D_{\mathrm{tr}}$
\STATE Estimate {$\widehat G_a(t,\tau)=\widehat G_a^{\mathrm{syn},(\widehat\eta)}(t,\tau)$} using Algorithm~\ref{alg:syntpr} on $D_{\mathrm{cal}}$
\STATE {Draw $U_i\sim\mathrm{Uniform}(0,1)$ independently for $i\in D_{\mathrm{sel}}$}
\FOR{each candidate $s\in\mathcal S$}
    \FOR{each $a\in\mathcal A$}
        \STATE {Select the threshold pair $\bigl(\widehat t_\alpha(a;s),\widehat\tau_\alpha(a;s)\bigr)$:
        \begin{align*}
        \widehat t_\alpha(a;s) &= \begin{cases} 0, & \widehat G_a(0,0)\in[s,s+\alpha] \\ \inf\{t\in(0,1]:\widehat G_a(t,0)\le s+\alpha\}, & \widehat G_a(0,0)>s+\alpha \\ \sup\{t\in[-1,0]:\widehat G_a(t,1)\ge s\}, & \widehat G_a(0,0)<s \end{cases}\\
        \widehat\tau_\alpha(a;s) &= \begin{cases} 0, & \widehat G_a(0,0)\in[s,s+\alpha] \\ \dfrac{r-\widehat G_a(\widehat t,0)}{\widehat G_a(\widehat t,1)-\widehat G_a(\widehat t,0)}, & \text{otherwise} \end{cases}
        \end{align*}
        where $\widehat t=\widehat t_\alpha(a;s)$ and $r=\Pi_{[s,s+\alpha]}\{\widehat G_a(0,0)\}$}
    \ENDFOR
    \STATE {Compute $\widehat{\mathrm{Acc}}(s)=\frac{1}{|D_{\mathrm{sel}}|}\sum_{i\in D_{\mathrm{sel}}}\mathbf{1}\{\widehat Y_i(s)=Y_i\}$, where $S_i=2\widehat\eta_{A_i}(X_i)-1$ and $\widehat Y_i(s)=\mathbf 1\{S_i>\widehat t_\alpha(A_i;s)\}+\mathbf 1\{S_i=\widehat t_\alpha(A_i;s),\,U_i<\widehat\tau_\alpha(A_i;s)\}$}
\ENDFOR
\STATE Select $\widehat s\in\argmax_{s\in\mathcal S}\widehat{\mathrm{Acc}}(s)$
\RETURN {$\widehat f_{\widehat s}(x,a)=\mathbf{1}\{2\widehat\eta_a(x)-1>\widehat t_\alpha(a;\widehat s)\}+\widehat\tau_\alpha(a;\widehat s)\,\mathbf 1\{2\widehat\eta_a(x)-1=\widehat t_\alpha(a;\widehat s)\}$, the probability of predicting $1$}
\end{algorithmic}
\end{algorithm}

For each candidate $s\in\mathcal S$, where $1\le |\mathcal S|<\infty$, the original interval $[s,s+\alpha]$ is applied directly to the synthetic TPR curves. The resulting candidate classifiers are evaluated using the independent selection sample, and the candidate with the highest empirical accuracy is selected. The final classifier retains separate threshold adjustments for all $K$ intersectional groups while using a common TPR interval. {The threshold pair is well defined in all three cases, and it places the synthetic TPR exactly at the projection of $\widehat G_a(0,0)$ onto $[s,s+\alpha]$. If $\widehat G_a(0,0)>s+\alpha$, the infimum is attained because $\widehat G_a(1,0)=0$ and $\widehat G_a(\cdot,0)$ is a right-continuous step function. Moreover, $\widehat G_a(\widehat t,1)>s+\alpha\ge\widehat G_a(\widehat t,0)$, so $\widehat\tau_\alpha(a;s)\in[0,1)$ and $\widehat G_a(\widehat t,\widehat\tau_\alpha(a;s))=s+\alpha$. If $\widehat G_a(0,0)<s$, the supremum is attained because $\widehat G_a(-1,1)=1$, as the synthetic weights sum to one, and $\widehat G_a(\cdot,1)$ is a left-continuous step function. Moreover, $\widehat G_a(\widehat t,1)\ge s>\widehat G_a(\widehat t,0)$, so $\widehat\tau_\alpha(a;s)\in(0,1]$ and $\widehat G_a(\widehat t,\widehat\tau_\alpha(a;s))=s$. The auxiliary variables $U_i$ realize the boundary randomization in the selection sample and are shared across all candidates $s$.}

The computational advantage of Algorithm~\ref{alg:multi} becomes particularly important as the number of intersectional groups increases. For each candidate $s\in\mathcal S$, the $K$ group-specific thresholds are determined separately, requiring $K|\mathcal S|$ threshold calculations in total. By sorting the calibration scores {and recording, along the sorted scores, the running minimum of $\widehat G_a(\cdot,0)$ over $(0,t]$ for positive thresholds and the running maximum of $\widehat G_a(\cdot,1)$ over $[t,0]$ for negative thresholds}, we can efficiently identify the thresholds that satisfy the TPR conditions in Algorithm~\ref{alg:multi} by binary search. {Both the running minimum and running maximum are nonincreasing in $t$, and they yield the same thresholds as the original synthetic TPR curves in Algorithm~\ref{alg:multi}.} {The boundary probability $\widehat\tau_\alpha(a;s)$ then requires $O(1)$ additional operations.} After this, each threshold calculation requires $O(\log(|D_{\mathrm{cal}}|+1))$ operations, giving $O(K|\mathcal S|\log(|D_{\mathrm{cal}}|+1))$ operations over all candidates. Evaluating their empirical accuracies directly requires an additional $O(|\mathcal S|n_{\mathrm{sel}})$ operations.

\section{\texorpdfstring{Theoretical Guarantees}{Theoretical Guarantees}}\label{sec:theory}
This section establishes the guarantees for MIB-Fair. Section~\ref{subsec:assumptions} collects the technical assumptions and the conditions on the realized samples, Section~\ref{subsec:est-theory} bounds the estimation errors of Algorithms~\ref{alg:eta} and~\ref{alg:syntpr}, Section~\ref{subsec:guarantees} establishes fairness and excess-risk guarantees of Algorithm \ref{alg:multi}, and Section~\ref{subsec:approx-structure} considers approximate interaction structures.

\subsection{\texorpdfstring{Assumptions and Conditions}{Assumptions and Conditions}}\label{subsec:assumptions}
In addition to Assumptions~\ref{ass:eta_ANOVA}--\ref{ass:no_atom} and the requirement that $p_{1,a}>0$ and $p_{0,a}>0$ for every $a\in\mathcal A$, we introduce further assumptions for the theoretical analysis of MIB-Fair. Our results are stated conditionally on the training and calibration data as specified in {Conditions~\ref{ass:fullrank_eta} and~\ref{ass:fullrank}}. Table~\ref{tab:conditions} summarizes the assumptions and conditions required for each theoretical result.

We first impose smoothness on the coefficient function in Assumption~\ref{ass:eta_ANOVA}, using the following function class.
\begin{definition}[Hölder class] \label{def:Holder_class}
    We define $(\beta,L)$ Hölder class as:
\begin{align*}
\mathcal{H}^{\beta}(\mathcal{X};\mathcal{V},L):=\left\{\begin{aligned}f\big|_{\mathcal{X}}:\;&f:\mathcal{U}\to\mathcal{V}\text{ is }r_{\beta}\text{-times continuously differentiable},\\&\left\|f(x')-T_{r_{\beta},x}f(x')\right\|_{\mathcal{V}}\leq L\left\|x'-x\right\|_{2}^{\beta},\\&\forall x,x'\in\mathcal{X}\end{aligned}\right\},
\end{align*}
where $\mathcal U$ is an open set containing $\mathcal X$, $r_{\beta}:=\left\lceil\beta\right\rceil-1$, and $T_{r_{\beta},x}f(x')$ denotes the degree-$r_{\beta}$ Taylor polynomial of $f$ centered at $x$, given by
\begin{align*}
T_{r_{\beta},x}f(x')=\sum_{\lvert\nu\rvert\leq r_{\beta}}\frac{D^{\nu}f(x)}{\nu!}(x'-x)^{\nu}.
\end{align*}
\end{definition}

\begin{assumption}[Smoothness]\label{ass:smooth}
For some $\beta>0$ and $L_b<\infty$, the coefficient function $b$ in Assumption~\ref{ass:eta_ANOVA} belongs to the H\"older class $\mathcal{H}^{\beta}(\mathcal{X};\mathbb{R}^{p_q},L_b)$.
\end{assumption}
Assumption~\ref{ass:smooth} is used only for score estimation. Theorem~\ref{thm:eta_error} also uses standard density, kernel, and bandwidth conditions for local polynomial estimation, listed in {Section}~\ref{app:regularity} {of the Supplementary Material}.

The excess-risk analysis further requires control of the true score distributions near the thresholds of the fair classifier, where small errors in $\widehat\eta_a$ may change classification decisions. Recall the true score $S^{(\eta)}$, its TPR curve $G_a^{(\eta)}$, and the oracle thresholds $t_a^*$ from Section~\ref{subsec:threshold}.
\begin{assumption}[Regularity near the thresholds]\label{ass:regularity}
\renewcommand{\theenumi}{\theassumption(\alph{enumi})}\renewcommand{\labelenumi}{(\alph{enumi})}
\begin{enumerate}
\item\label{ass:CDFregularity} There exist constants $C_1,\theta,r_1>0$, independent of $a$, such that, for every group $a$ and every $u\in(0,r_1]$,
    \begin{align*}
    \sup_{t \in \mathcal{N}_a(r_1)} P\left(|S^{(\eta)}(X,a) - t| \leq u \mid Y=1, A=a\right) \leq C_1 u^\theta, \end{align*}
    where $\mathcal{N}_a(r_1) = \{t : |t - t_a^*|\leq r_1 \} \cup \{t : |t| \leq r_1\}$.
\item\label{ass:inverseTPRgrowth} There exist constants $c_1, \kappa, r_2>0$ such that, for any $t \in [t_a^*-r_2,t_a^*+r_2]$,
    \begin{align*}
    \left|G_a^{(\eta)}(t) - G_a^{(\eta)}(t_a^*)\right| \geq c_1|t - t_a^*|^\kappa.
    \end{align*}
\renewcommand{\labelenumi}{{(\alph{enumi})}}
\item\label{ass:Y0} Define the oracle-boundary neighborhood:
\begin{align*}
\mathcal{B}_a(r_{\text{lr},a}) = \left\{x : \left|S^{(\eta)}(x,a) - t_a^*\right| \leq r_{\text{lr},a}\right\}.
\end{align*}
For each group $a$, there exist constants $C_{\mathrm{lr},a} < \infty$ and $r_{\text{lr},a} > 0$, such that for every measurable set $B \subseteq \mathcal{B}_a(r_{\text{lr},a})$, we have
\begin{align*}
P(X \in B, Y=0, A=a) \leq C_{\mathrm{lr},a} P(X \in B, Y=1, A=a).
\end{align*}
We assume that $C_{\mathrm{lr},a}$ is uniformly bounded over $a$.
\end{enumerate}
\end{assumption}

Assumption~\ref{ass:regularity} restricts the distribution of the true scores near the thresholds relevant to the fair classifier, rather than the smoothness of $\eta_a$. Part~(a) requires the positive-class score distribution to place limited probability mass in small neighborhoods of the thresholds $0$ and $t_a^*$, and $\theta$ describes how this mass decreases as the neighborhood shrinks. Part~(b) excludes TPR curves that are excessively flat near $t_a^*$, and $\kappa$ describes how quickly the TPR changes as the threshold moves away from $t_a^*$. For example, part~(b) holds with $\kappa=1$ if the positive-class score distribution has a density uniformly bounded away from zero near the oracle thresholds. Similar conditions arise in Neyman--Pearson classification \citep{tong2013plug} and fair classification \citep{hou2024finite}.

Part~{(c)} requires that negative-label observations do not dominate positive-label observations arbitrarily strongly near each oracle decision boundary. Equivalently, $\eta_a(x)$ is bounded away from zero there, up to null sets; if $\eta_a(x)\geq c>0$ uniformly over groups, part~{(c)} holds with $C_{\mathrm{lr},a}\leq(1-c)/c$.

\begin{table}[t]
\centering
\small
\renewcommand{\arraystretch}{1.15}
\begin{tabular}{>{\raggedright\arraybackslash}p{3.0cm}>{\raggedright\arraybackslash}p{4.4cm}>{\raggedright\arraybackslash}p{7.0cm}}
\toprule
Result & Assumptions & Conditions on the samples \\
\midrule
\multicolumn{3}{l}{\textbf{Conditional class probability estimation (Algorithm~\ref{alg:eta})}} \\
Theorem~\ref{thm:eta_error} & \ref{ass:eta_ANOVA}, \ref{ass:smooth}; {Section}~\ref{app:regularity} & Condition~\ref{ass:fullrank_eta} \\
\addlinespace[4pt]
\multicolumn{3}{l}{\textbf{Synthetic TPR estimation (Algorithm~\ref{alg:syntpr})}} \\
Theorem~\ref{thm:alpha} & \ref{ass:A2} & Condition~\ref{ass:fullrank}; $\widehat\eta$ independent of $\mathcal D_{\mathrm{cal}}$ \\
\addlinespace[4pt]
\multicolumn{3}{l}{\textbf{Fairness control (Algorithm~\ref{alg:multi})}} \\
Proposition~\ref{pro:bayes-optimal} & \ref{ass:no_atom} & none \\
Theorem~\ref{thm:unfairness_under_control} & \ref{ass:A2} & \leavevmode{Condition~\ref{ass:fullrank}} \\
\addlinespace[4pt]
\multicolumn{3}{l}{\textbf{Excess-risk analysis (Algorithms~\ref{alg:eta}--\ref{alg:multi})}} \\
Lemma~\ref{lem:selection_error} & none & independent selection sample \\
Lemma~\ref{lem:tpr_true_score} & \ref{ass:CDFregularity} & $\|\widehat\eta-\eta\|_\infty\le\epsilon_\eta$ with $2\epsilon_\eta\le r_1$ \\
Theorem~\ref{thm:riskUB} & \ref{ass:eta_ANOVA}--\ref{ass:regularity} & \leavevmode{Conditions~\ref{ass:fullrank_eta} and~\ref{ass:fullrank}}; $\|\widehat\eta-\eta\|_\infty\le\epsilon_\eta$; $s_\alpha^*\in\mathcal S$; small-error conditions \\
\bottomrule
\end{tabular}
\caption{Assumptions and sample conditions used by each result.}
\label{tab:conditions}
\end{table}

\subsection{\texorpdfstring{Estimation Guarantees}{Estimation Guarantees}}\label{subsec:est-theory}
{We first bound the estimation error of Algorithm~\ref{alg:eta}.}

\begin{theorem} \label{thm:eta_error}
Suppose $K\ge2$ and that Assumptions~\ref{ass:eta_ANOVA} and~\ref{ass:smooth}, Condition~\ref{ass:fullrank_eta}, and the conditions in {Section}~\ref{app:regularity} {of the Supplementary Material} hold. Conditional on the training group labels, the estimator in Algorithm~\ref{alg:eta} satisfies the following bound with probability at least $1-\delta_\eta$, where $C_\eta$ depends only on the fixed regularity and bandwidth parameters.
\begin{align*}
\|\widehat\eta-\eta\|_\infty &= \max_{a\in\mathcal A}\sup_{x\in\mathcal X}|\widehat\eta_a(x)-\eta_a(x)|\\ &\le C_\eta\max_{a\in\mathcal A}\left[\left\{1+L_b(\log K)^{q/2}\sqrt{\frac{n^{\mathrm{tr}}}{n_{\mathrm{eff}}^\eta(a)}}\right\}\left\{\frac{\log(2n^{\mathrm{tr}}K/\delta_\eta)}{n_{\mathrm{eff}}^\eta(a)}\right\}^{\frac{\beta}{2\beta+p}}\right]=:\epsilon_\eta.
\end{align*}
In particular, if $\min_{a\in\mathcal A}n_{\mathrm{eff}}^\eta(a)\ge c\,n^{\mathrm{tr}}/p_q$ for some fixed $c>0$, then the following bound holds with $C_\eta'$ depending additionally on $c$
\begin{align*}
\epsilon_\eta \le C_\eta'\left\{1+L_b\sqrt {p_q}\,(\log K)^{q/2}\right\}\left\{\frac{p_q\log(2n^{\mathrm{tr}}K/\delta_\eta)}{n^{\mathrm{tr}}}\right\}^{\frac{\beta}{2\beta+p}}.
\end{align*}
\end{theorem}

\emph{Proof idea.} The error $x_a^{(q)\top}\widehat b_a(x)-\eta_a(x)$ splits into a stochastic term and an approximation bias, both of which are sums over the training observations weighted by the local least-squares weights. Since the local polynomial fit exactly reproduces the polynomial terms, the bias is a weighted sum of Taylor remainders, each bounded by $L_b\|x_{A_i}^{(q)}\|_2h_a^\beta$ under the H\"older condition. To bound this sum, we use the Cauchy--Schwarz inequality to bound the $\ell_1$ norm of the weights by $C\{n^{\mathrm{tr}}/n_{\mathrm{eff}}^\eta(a)\}^{1/2}$, together with the bound $\max_b\|x_b^{(q)}\|_2\lesssim(\log K)^{q/2}$. This is the source of the factor $L_b(\log K)^{q/2}\{n^{\mathrm{tr}}/n_{\mathrm{eff}}^\eta(a)\}^{1/2}$ in $\epsilon_\eta$. The stochastic term arises from the binary responses. {Under the density and kernel conditions in Section~\ref{app:regularity} of the Supplementary Material, the local design matrix has order $h_a^p$ times $M_{\eta,q}$, so that, with high probability over the covariates,}
\begin{align*}   \operatorname{Var}\left(x_a^{(q)\top}\widehat b_a(x)\mid\{X_i,A_i\}_{i\in\mathcal D_{\mathrm{tr}}}\right)\lesssim\frac{x_a^{(q)\top}M_{\eta,q}^{-1}x_a^{(q)}}{h_a^p}=\frac{1}{n_{\mathrm{eff}}^\eta(a)h_a^p}.
\end{align*}
{A covering argument over $\mathcal X$ and a union bound over $\mathcal A$ then give a stochastic error of order $\{\Lambda_\eta(\delta_\eta)/(n_{\mathrm{eff}}^\eta(a)h_a^p)\}^{1/2}$. Balancing it against the approximation error of order $h_a^\beta$ gives the bandwidth in Algorithm~\ref{alg:eta}, and $\Lambda_\eta(\delta_\eta)\lesssim\log(2n^{\mathrm{tr}}K/\delta_\eta)$ yields the logarithmic factor in $\epsilon_\eta$.} Finally, projection onto $[0,1]$ does not increase the absolute estimation error.

By property (iv) in {Section}~\ref{subsec:neff} {of the Supplementary Material}, $\min_{a\in\mathcal A}n_{\mathrm{eff}}^\eta(a)\le n^{\mathrm{tr}}/p_q$, so the {condition of the second bound} requires the smallest effective sample size to attain this largest possible order. It holds with $c=1$ under the balanced design in the example of {Section}~\ref{subsec:neff}.

We next turn to synthetic TPR estimation.

\begin{theorem}\label{thm:alpha}
    Suppose Assumption~\ref{ass:A2} and Condition~\ref{ass:fullrank} hold, and $\widehat\eta$ is constructed independently of the calibration sample $\mathcal D_{\mathrm{cal}}$. Conditional on the fitted scores and on calibration group-label pairs satisfying Condition~\ref{ass:fullrank}, with probability at least $1-\delta$, the estimates from Algorithm~\ref{alg:syntpr} satisfy, simultaneously for all $a\in\mathcal A$,
    \begin{align}
        \sup_{{t\in[-1,1],\,\tau\in[0,1]}}\left|\widehat{G}_{a}^{\mathrm{syn},(\hat\eta)}(t{,\tau})-G^{(\hat\eta)}_{a}(t{,\tau})\right|\le\frac{2+\sqrt{\frac{1}{2}\log(2K/\delta)}}{\sqrt{n_{\mathrm{eff}}(a)}}{=:\epsilon_a}.
    \end{align}
\end{theorem}

We refer to $\epsilon_a$ as the TPR estimation error for group $a$. {With $\tau=0$, the bound controls the synthetic TPR curve in Algorithm~\ref{alg:syntpr}; the extension to $\tau\in[0,1]$ covers the boundary-randomized classifiers in Algorithm~\ref{alg:multi}.}

\emph{Proof idea.} Conditional on the fitted scores and calibration group-label pairs, the estimation error is a weighted sum of independent centered binary indicators. By the choice of $\omega_a^\star$, the sum of their squared coefficients equals $1/n_{\mathrm{eff}}(a)$. By ordering the calibration observations according to their fitted scores, we obtain a uniform error bound over all thresholds $t$. A union bound then extends this result to all $K$ intersectional groups.

{Theorem~\ref{thm:alpha} concerns $G_a^{(\widehat\eta)}$, the TPR curve of the fitted score, so the bound is free of the score estimation error $\epsilon_\eta$. It depends on $n_{\mathrm{eff}}(a)$ rather than the positive calibration count of group $a$, and therefore covers groups with no positive calibration observations.}

\subsection{Fairness and Excess-Risk Guarantees}\label{subsec:guarantees}

The fairness and classification accuracy of MIB-Fair depend on different estimation errors. The fairness constraint concerns the true positive rates of classifiers constructed from the fitted scores, which are estimated by Algorithm~\ref{alg:syntpr}. Consequently, fairness can be controlled without requiring the fitted scores to be close to the true conditional class probabilities. To bound the excess risk relative to the fair Bayes classifier, however, we must also account for errors in score estimation and threshold selection.

\begin{theorem}\label{thm:unfairness_under_control}
Suppose Assumption~\ref{ass:A2} holds. Conditional on a realization
of the training data for which the fitted scores are well-defined, and on a realization
of the calibration group-label pairs satisfying
Condition~\ref{ass:fullrank}, let $\epsilon_a$ be defined as in
Theorem~\ref{thm:alpha}. Then, with conditional probability at least
$1-\delta$, the classifier $\widehat f_{\widehat s}$ returned by
Algorithm~\ref{alg:multi} satisfies
\begin{align*}
\mathcal U_{\mathrm{EOO}}^{(\mathrm{range})}(\widehat f_{\widehat s})-\alpha &\le 2\max_{a\in\mathcal A}\epsilon_a.
\end{align*}
\end{theorem}

By Theorem~\ref{thm:alpha}, the population TPR of each candidate classifier $\widehat f_s$ lies in $[s-\epsilon_a,s+\alpha+\epsilon_a]$ for every group $a$ on the same uniform estimation event{, because the selected threshold pair places its synthetic TPR in $[s,s+\alpha]$. No condition on the distribution of the fitted scores is needed}. Consequently, the maximum pairwise TPR disparity is bounded by $\alpha+2\max_{a\in\mathcal A}\epsilon_a$. Since this event holds simultaneously over all groups and thresholds, the bound remains valid for the data-dependent choice $\widehat s$ obtained from the independent selection sample.

Although the fairness guarantee holds for every candidate $s\in\mathcal S$, the choice of $\widehat s$ affects classification risk. Algorithm~\ref{alg:multi} selects $\widehat s$ by maximizing empirical accuracy on the independent selection sample. The selected value is therefore subject to sampling variability, and for a fixed total sample size, allocating observations to $\mathcal D_{\mathrm{sel}}$ leaves fewer observations for score estimation and TPR calibration. Let {$\mathrm{Acc}(s)=1-R(\widehat f_s)$, computed conditionally on $\mathcal D_{\mathrm{tr}}$ and $\mathcal D_{\mathrm{cal}}$,} denote the population accuracy of the candidate classifier $\widehat f_s$. The following lemma controls the difference between this accuracy and its empirical estimate, uniformly over the candidate values of $s$.

\begin{lemma}\label{lem:selection_error}
Under Algorithm~\ref{alg:multi}, let $n_{\mathrm{sel}}=|\mathcal D_{\mathrm{sel}}|$ and define
\begin{align*}
\epsilon_{\mathrm{sel}} &= \sup_{s\in\mathcal S}\left|\widehat{\mathrm{Acc}}(s)-\mathrm{Acc}(s)\right|.
\end{align*}
Then, conditional on the training and calibration samples, with probability at least $1-\delta$,
\begin{align*}
\epsilon_{\mathrm{sel}} &\leq 3\sqrt{\frac{\log(6/\delta)}{2n_{\mathrm{sel}}}}.
\end{align*}
\end{lemma}

An important feature of Lemma~\ref{lem:selection_error} is that the bound does not involve the number of candidate values $|\mathcal S|$. {For each $(x,a)$, the probability $\widehat f_s(x,a)$ of predicting $1$ is non-decreasing in $s$. Consequently, given $U_i$, the prediction $\widehat Y_i(s)$ for each selection observation can change from $0$ to $1$ at most once as $s$ increases.} This ordering allows the empirical accuracies to be controlled uniformly using the Dvoretzky--Kiefer--Wolfowitz inequality, without applying a separate concentration bound to every candidate classifier. The proof is given in {Section}~\ref{proof:lem3} {of the Supplementary Material}.

To compare the risk of MIB-Fair with that of the fair Bayes classifier, we need to examine how estimation errors affect the group-specific thresholds. Theorem~\ref{thm:alpha} controls the synthetic TPR curves associated with the fitted scores, whereas Proposition~\ref{pro:bayes-optimal} characterizes the oracle thresholds using the true scores. A small error in $\widehat\eta_a$ may change the classification decisions near a threshold, even when the threshold itself is fixed. Lemma~\ref{lem:tpr_true_score} combines the two sources of error using Assumption~\ref{ass:CDFregularity}.
\begin{lemma}\label{lem:tpr_true_score}
Suppose Assumption~\ref{ass:CDFregularity} holds and $\|\widehat\eta-\eta\|_\infty\le\epsilon_\eta$ with $2\epsilon_\eta\le r_1$. On the event in Theorem~\ref{thm:alpha}, for every $a\in\mathcal A$,
\begin{align*}
\sup_{t\in\mathcal N_a(r_1){,\,\tau\in[0,1]}}\left|\widehat G_a^{\mathrm{syn},(\widehat\eta)}(t{,\tau})-G_a^{(\eta)}(t)\right| &\leq \epsilon_a+C_1(2\epsilon_\eta)^\theta.
\end{align*}
\end{lemma}
{The proof is given in Section~\ref{proof:lem4} of the Supplementary Material.}

For each group $a$, define
\begin{align}
\rho_a &= 4\left[\epsilon_\eta+\left\{\frac{3\epsilon_a+C_1(2\epsilon_\eta)^\theta}{c_1}\right\}^{1/\kappa}\right]. \label{eq:rho}
\end{align}
The first term accounts for the difference between the fitted and true scores. The second term reflects how the TPR estimation errors affect the selected threshold under Assumption~\ref{ass:inverseTPRgrowth}. As established in the proof of Theorem~\ref{thm:riskUB}, when the error bounds and the stated regularity conditions hold, the threshold selected at the oracle value $s_\alpha^*$ satisfies
\begin{align*}
\left|\widehat t_\alpha(a;s_\alpha^*)-t_a^*\right| &\leq \rho_a.
\end{align*}

\begin{theorem} \label{thm:riskUB}

Suppose Assumptions~\ref{ass:eta_ANOVA}, \ref{ass:A2}, \ref{ass:no_atom}, \ref{ass:smooth} and~\ref{ass:regularity} and {Conditions~\ref{ass:fullrank_eta} and~\ref{ass:fullrank}} hold and $s_\alpha^*\in\mathcal S$. Conditional on a realization of the training data
for which Algorithm~\ref{alg:eta} is well-defined and
$\|\widehat\eta-\eta\|_\infty\leq\epsilon_\eta$,
and on a realization of the calibration group-label
pairs satisfying Condition~\ref{ass:fullrank},
let $\rho_a$ be defined as in Equation~\eqref{eq:rho}. Assume that, for every $a\in\mathcal A$,
\begin{align*}
2\epsilon_\eta &\le r_1,\qquad \rho_a\le r_1\wedge r_2,\qquad 2\epsilon_\eta+\rho_a\le {r_{\mathrm{lr},a}}.
\end{align*}
Then, with conditional probability at least $1-\delta$, the classifier $\hat f_{\hat s}$ returned by Algorithm~\ref{alg:multi} satisfies
\begin{align*}
R(\hat f_{\hat s})-R(f_\alpha^*) &\lesssim \epsilon_{\mathrm{sel}}+{\max_{a\in\mathcal A}\epsilon_a+\epsilon_\eta^\theta}.
\end{align*}
\end{theorem}

{The bound involves the errors of the three estimation steps}: score estimation through $\epsilon_\eta$, synthetic TPR estimation through $\epsilon_a$, and selection of the common interval through $\epsilon_{\mathrm{sel}}$. The convergence rate also depends on the behavior of the score distributions near the oracle thresholds. The exponent $\theta$ describes the probability mass near the thresholds relevant to TPR estimation, while $\kappa$ describes how the true TPR changes as the threshold moves away from its oracle value. Together, they determine how errors in the fitted scores and synthetic TPR estimates affect the selected thresholds. {The exponent $\kappa$ enters the locality conditions through $\rho_a$.}

\subsection{Robustness to Approximate Interaction Structures}\label{subsec:approx-structure}

The exact order-$q$ representations in Assumptions~\ref{ass:eta_ANOVA} and~\ref{ass:A2} can be relaxed to
\begin{align}\label{eq:approx-structure}
\sup_{a\in\mathcal A}\sup_{x\in\mathcal X}\left|\eta_a(x)-x_a^{(q)\top}b(x)\right| &\le\Delta_\eta,\qquad \sup_{a\in\mathcal A}\sup_{B\in\mathcal B(\mathcal X)}\left|\mu_a^+(B)-x_a^{(q)\top}C(B)\right|\le\Delta_\mu,
\end{align}
where $b$ satisfies Assumption~\ref{ass:smooth} and $0\le x_a^{(q)\top}b(x)\le1$ for all $a\in\mathcal A$ and $x\in\mathcal X$, $C$ is an $\mathbb R^{p_q}$-valued finite signed measure as in Assumption~\ref{ass:A2}, and $\Delta_\eta,\Delta_\mu\ge0$. The approximation residuals capture group-dependent information omitted by the order-$q$ representations, including higher-order interactions.

Let $C_w \asymp \max_{b\in\mathcal A}\sqrt{\frac{n^{\mathrm{tr}}}{n_{\mathrm{eff}}^\eta(b)}}$ denote the bound on the $\ell_1$ norm of the local least-squares weights in Algorithm~\ref{alg:eta}, described after Theorem~\ref{thm:eta_error}. Define the total errors
\begin{align}\label{eq:approx-total-errors}
\bar\epsilon_\eta:=\epsilon_\eta+(1+C_w)\Delta_\eta,\qquad \bar\epsilon_a:=\epsilon_a+\left(1+\sum_{b\in\mathcal D_1}|\omega_{a,b}^\star|\right)\Delta_\mu.
\end{align}
The second term accounts for bias amplification by signed borrowing weights. Define the corresponding threshold radius
\begin{align}\label{eq:approx-rho}
\bar\rho_a:=4\left[\bar\epsilon_\eta+\left\{\frac{3\bar\epsilon_a+C_1(2\bar\epsilon_\eta)^\theta}{c_1}\right\}^{1/\kappa}\right].
\end{align}

{Under the approximate structures, the guarantees keep their forms with these total errors in place of the estimation errors. The unfairness exceeds $\alpha$ by at most $2\max_a\bar\epsilon_a$, and the excess-risk bound of Theorem~\ref{thm:riskUB} holds with $\bar\epsilon_\eta$ and $\bar\epsilon_a$ in place of $\epsilon_\eta$ and $\epsilon_a$, under its conditions with $\epsilon_\eta$ and $\rho_a$ replaced by $\bar\epsilon_\eta$ and $\bar\rho_a$. The formal statements are} Propositions~\ref{prop:approx-score} and~\ref{prop:approx-tpr} and Corollaries~\ref{cor:approx-fairness} and~\ref{cor:approx-risk} in {Section}~\ref{app:approx-structure} {of the Supplementary Material}. For fixed positive $\Delta_\eta$ and $\Delta_\mu$, the approximation terms in $\bar\epsilon_\eta$ and $\bar\epsilon_a$ stay positive as the sample sizes grow. Their coefficients, $1+C_w$ and $1+\sum_{b\in\mathcal D_1}|\omega_{a,b}^\star|$, can also grow with $K$.

\section{Simulation Studies}\label{sec:simulation}
We study how MIB-Fair performs as the number of intersectional groups increases while sample sizes remain fixed, with particular attention to the contributions of information borrowing to score estimation and fairness calibration. In the baseline design, $d$ binary sensitive attributes define $K=2^d$ groups with unequal probabilities, and a univariate covariate $X$ is generated independently of $A$. Both the smooth conditional class probabilities $\eta_a(x)$ and the conditional distributions of $X$ given $Y=1$ and $A=a$ satisfy the order-$1$ group interaction structure. Each setting is repeated $100$ times. {Section}~\ref{app:numerical-detail} {of the Supplementary Material} provides the data-generating process and implementation details.

We compare MIB-Fair with PerGroup, MIB-Fair (Direct TPR), LinearPost (MIB Score), and Unconstrained. PerGroup estimates $\eta_a$ separately within each group and uses direct empirical TPR curves for threshold selection. MIB-Fair (Direct TPR) uses the scores from Algorithm~\ref{alg:eta} and estimates empirical TPRs separately within each group. MIB-Fair uses the same scores and estimates TPRs with Algorithm~\ref{alg:syntpr}. LinearPost (MIB Score) applies the linear program of \citet{xian2024unified} to the same fitted scores estimated by Algorithm \ref{alg:eta}. Unconstrained thresholds the PerGroup scores at $1/2$ without a fairness constraint.

\begin{figure}[!htbp]
  \centering
  \begin{minipage}[t]{0.32\textwidth}
    \centering
    \includegraphics[width=\linewidth]{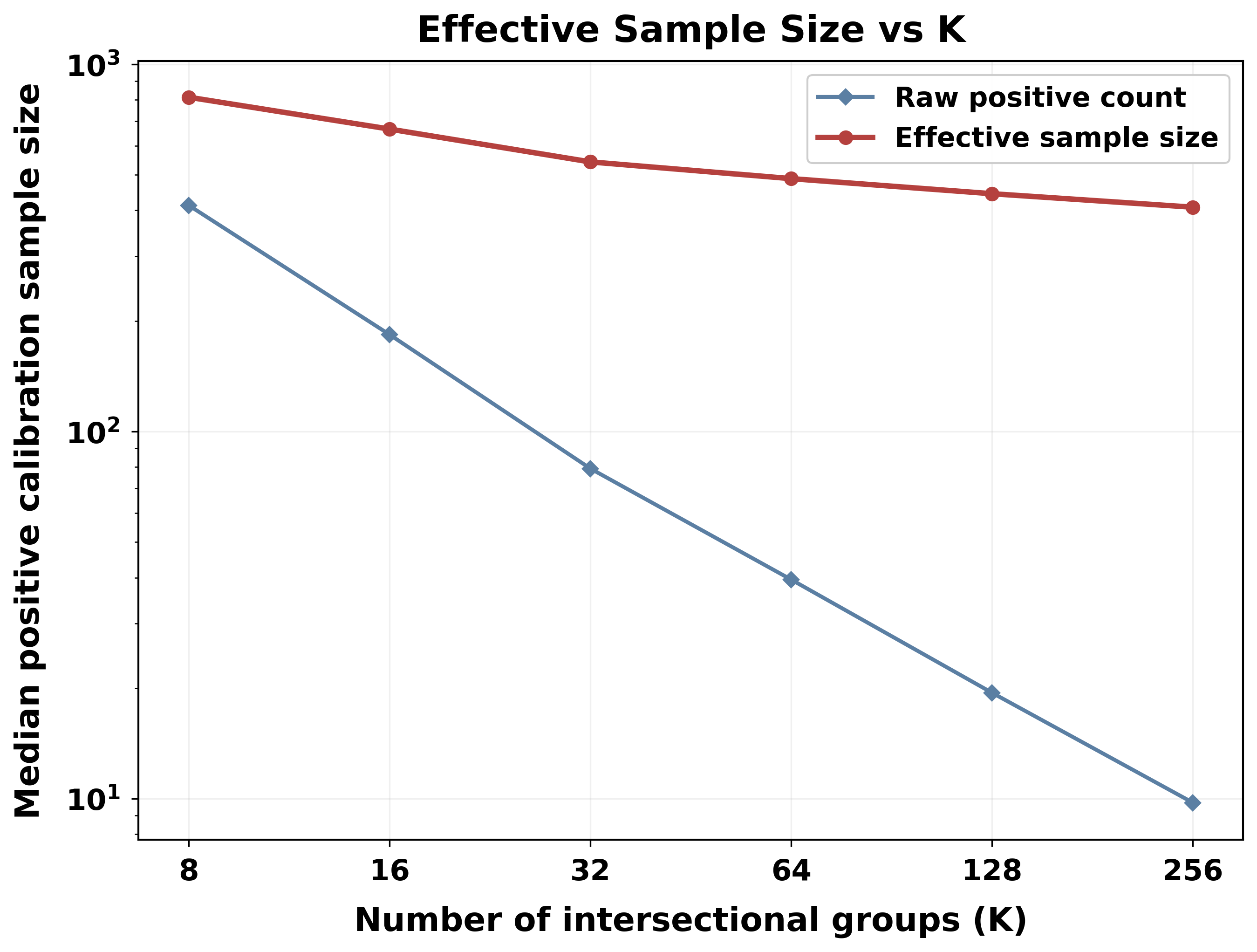}
    \par\smallskip
    {\small (a) Effective sample size}
  \end{minipage}\hfill
  \begin{minipage}[t]{0.32\textwidth}
    \centering
    \includegraphics[width=\linewidth]{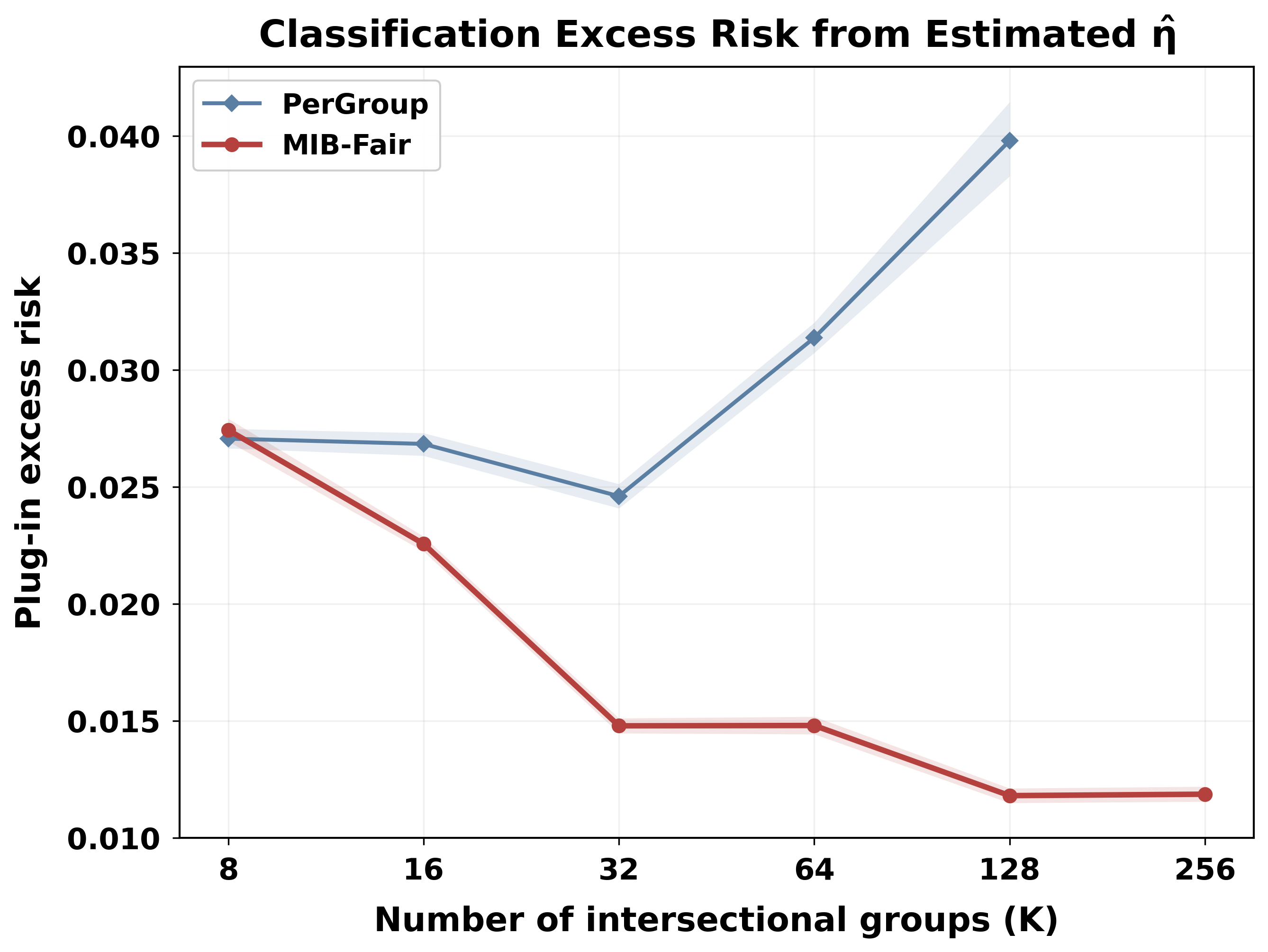}
    \par\smallskip
    {\small (b) Classification excess risk}
  \end{minipage}\hfill
  \begin{minipage}[t]{0.32\textwidth}
    \centering
    \includegraphics[width=\linewidth]{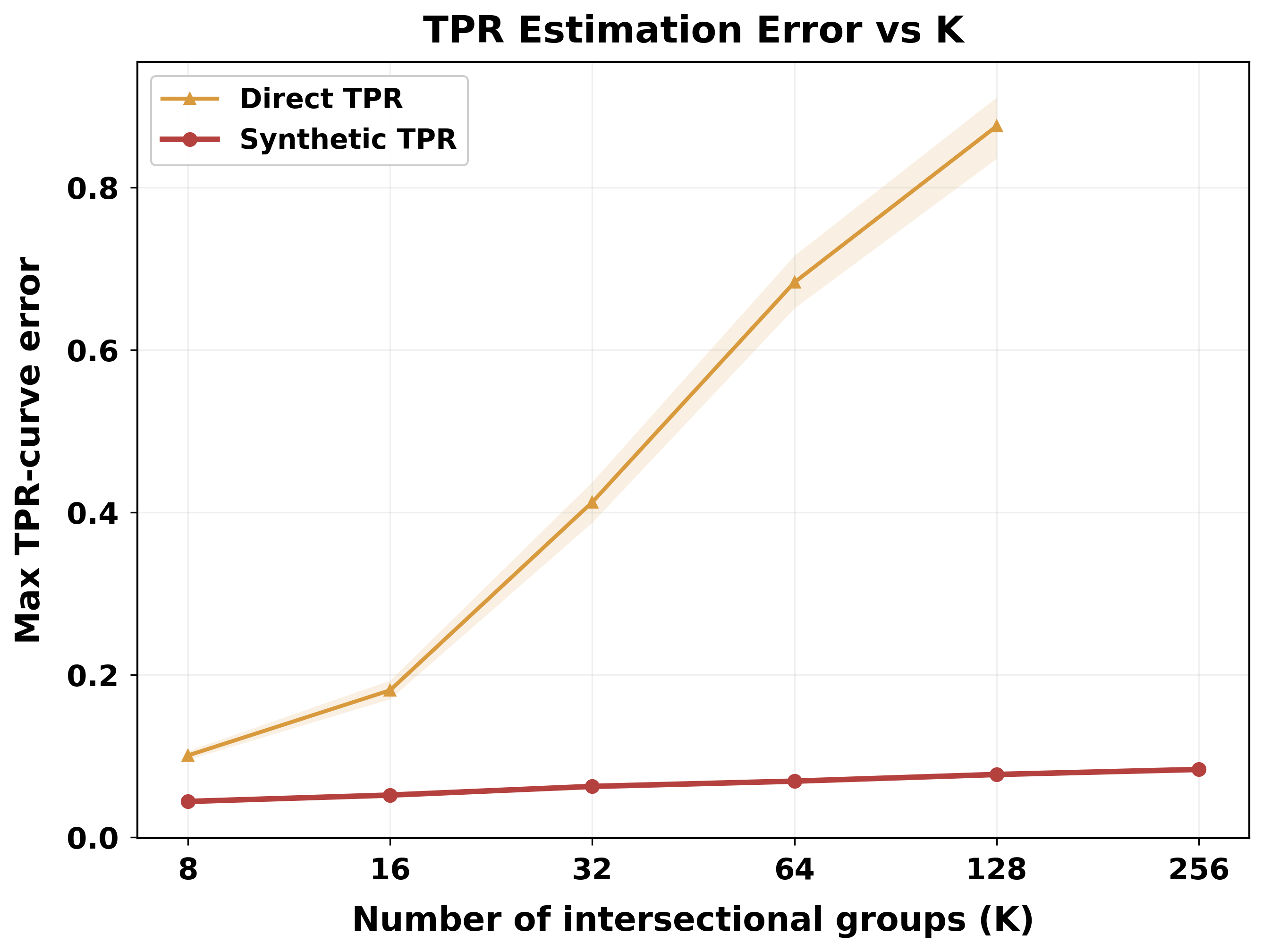}
    \par\smallskip
    {\small (c) TPR estimation error}
  \end{minipage}

  \caption{Information borrowing and estimation accuracy as $K$ increases.
  Panel (a) compares the group-median positive calibration count and effective sample size, averaged across repetitions.
  Panel (b) compares the PerGroup and MIB estimates of $\eta_a$. Both classifiers predict 1 when $\widehat\eta_a(x)>1/2$, and excess risk is measured relative to the unconstrained Bayes classifier.
  Panel (c) reports the maximum TPR estimation error across groups and evaluated thresholds, using the true scores.}
  \label{fig:sim_estimation}
\end{figure}

Unless otherwise specified, we generate independent training and calibration samples of $10{,}000$ observations each. Comparisons of the resulting classification rules additionally use an independent selection sample of $10{,}000$ observations and a test sample of $200{,}000$ to evaluate classification error and Range Equity of Opportunity unfairness. MIB-Fair uses the calibration sample to estimate TPR curves and construct candidate classifiers for intervals $[s,s+\alpha]$, then selects the candidate with the highest accuracy on the selection sample. LinearPost pools the calibration and selection samples, giving it $20{,}000$ observations for calibration. Both methods use $30{,}000$ observations in total before testing. Figure~\ref{fig:sim_estimation} examines score and TPR estimation separately to establish how information borrowing affects the two components of MIB-Fair. In the figures, Range EOpp is the difference between the largest and smallest group TPRs on the test set. {Throughout Sections~\ref{sec:simulation} and~\ref{sec:realdata}, a run is successful if the procedure returns an evaluable classifier. Risk and unfairness are averaged over successful runs and displayed only when the success rate is at least $80\%$, and shaded regions indicate pointwise $95\%$ bootstrap confidence intervals.}

Figure~\ref{fig:sim_estimation} demonstrates the benefits of information borrowing for both estimation steps. As $K$ increases, the effective sample size decreases much more slowly than the positive calibration count within each group. Correspondingly, the synthetic TPR error grows only gradually, whereas the direct TPR error increases sharply. Since both estimators use the true scores $S^{(\eta)}(X,a)$, this difference isolates the benefit of borrowing positive observations across groups in TPR estimation. The score comparison shows a similar advantage: the two estimators have comparable classification excess risk at the smallest $K$, but the MIB score estimator achieves substantially lower excess risk as the groups become sparse.

\begin{figure}[!htbp]
  \centering
  \begin{minipage}[t]{0.32\textwidth}
    \centering
    \includegraphics[width=\linewidth]{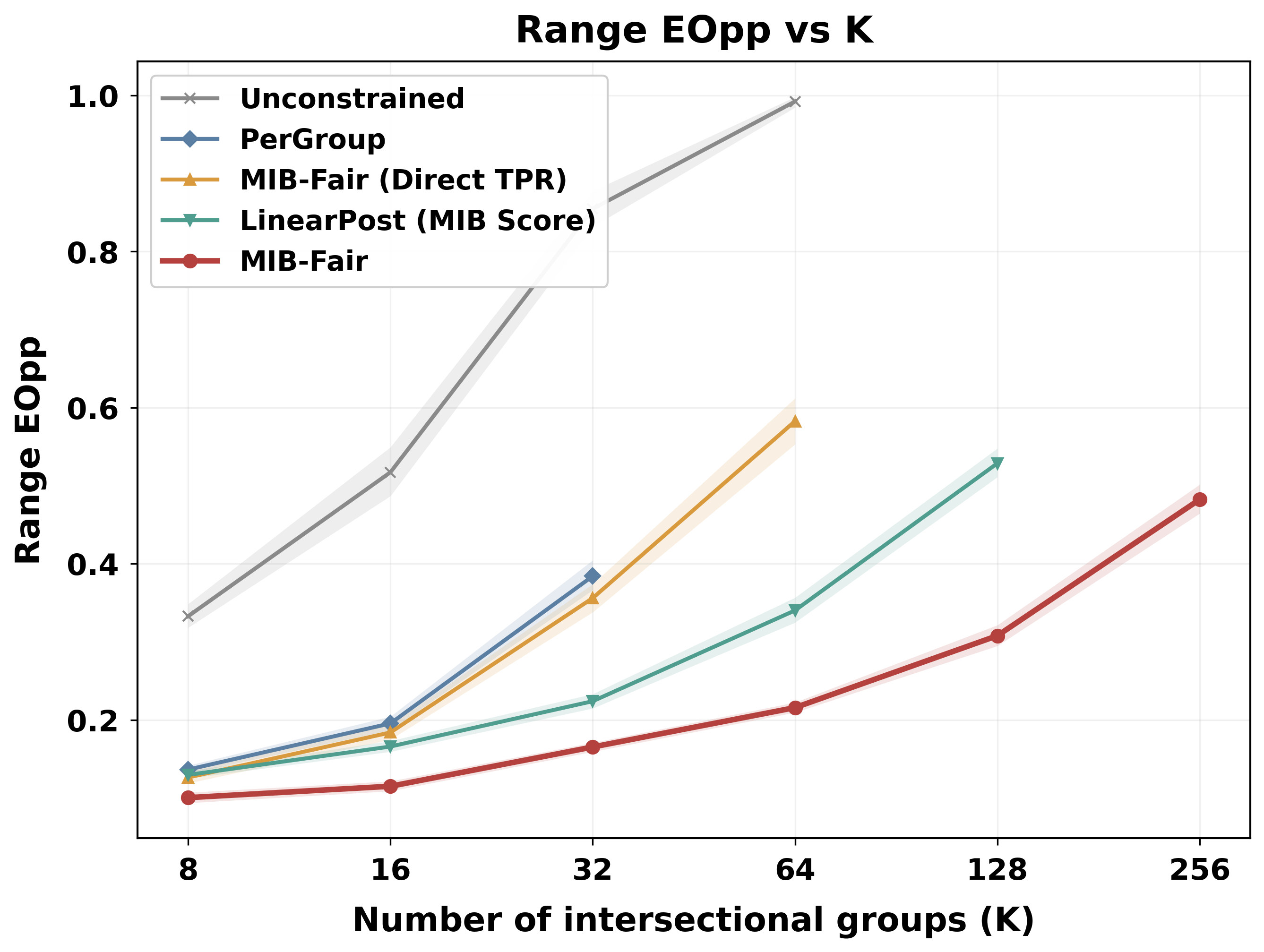}
    \par\smallskip
    {\small (a) Range Equity of Opportunity}
  \end{minipage}\hfill
  \begin{minipage}[t]{0.32\textwidth}
    \centering
    \includegraphics[width=\linewidth]{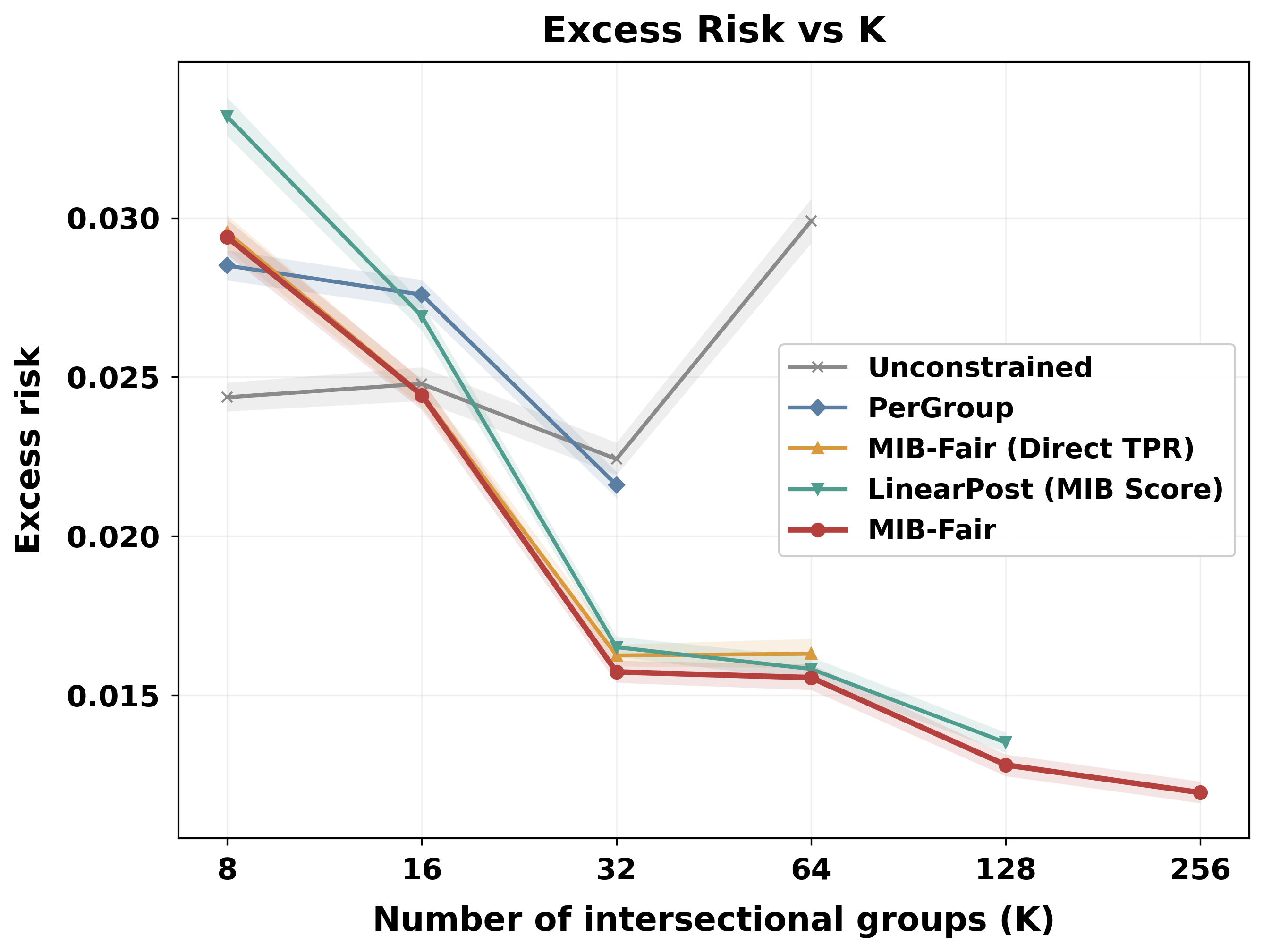}
    \par\smallskip
    {\small (b) Excess risk}
  \end{minipage}\hfill
  \begin{minipage}[t]{0.32\textwidth}
    \centering
    \includegraphics[width=\linewidth]{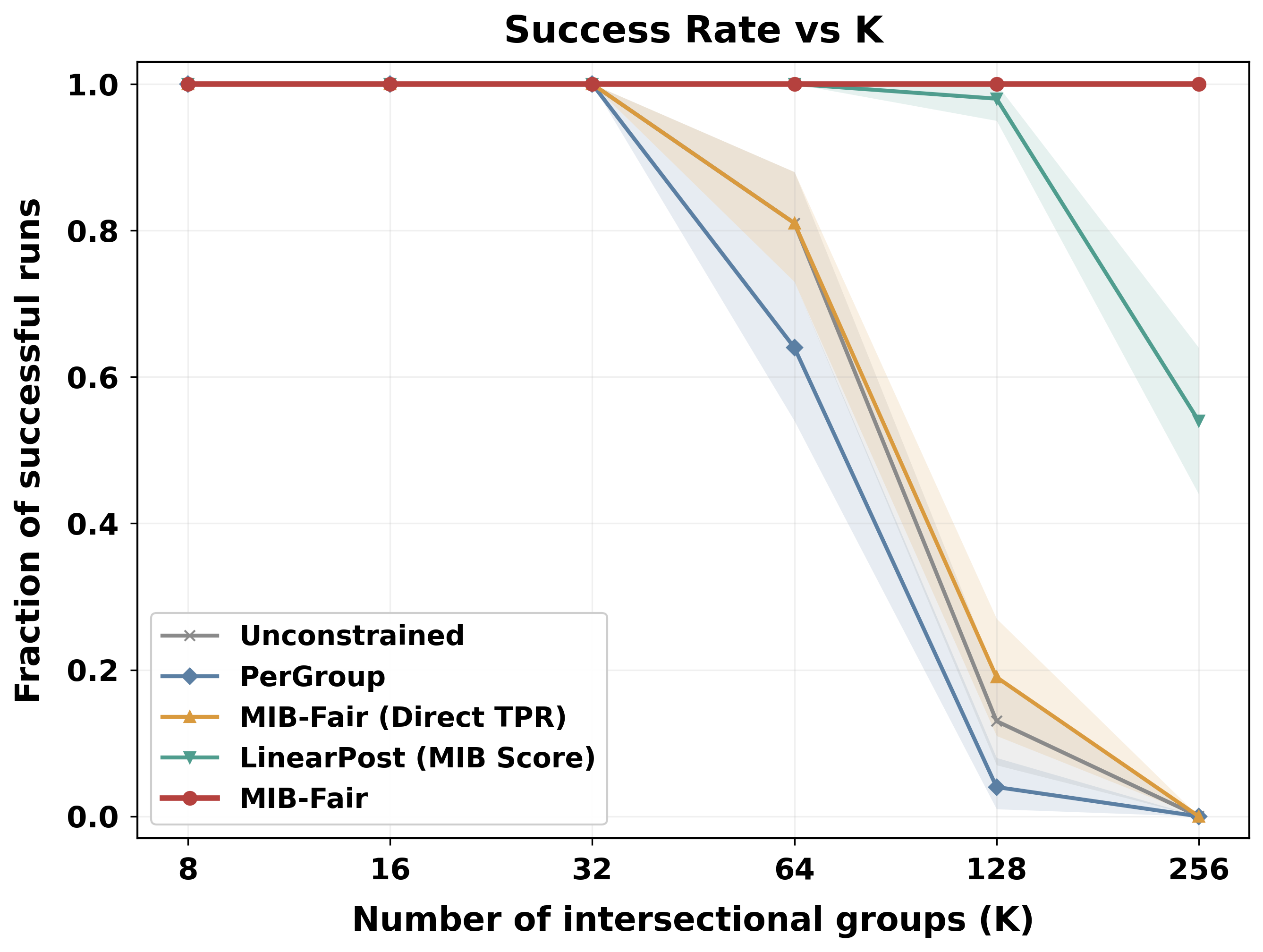}
    \par\smallskip
    {\small (c) Success rate}
  \end{minipage}

  \caption{Classification performance as $K$ increases, with $\alpha=0.10$.
  Panels (a)--(c) report test-set Range Equity of Opportunity unfairness, excess risk relative to the numerical fair oracle, and the fraction of successful runs, respectively.}
  \label{fig:sim_groups}
\end{figure}

Figure~\ref{fig:sim_groups} shows that MIB-Fair achieves the smallest TPR range across the displayed group configurations while maintaining competitive excess risk. The ablation separates the contributions of the two estimation steps, {Algorithms~\ref{alg:eta} and~\ref{alg:syntpr}}. Compared with PerGroup, MIB-Fair (Direct TPR) reduces excess risk as $K$ increases, but its unfairness still grows rapidly because direct TPR estimation relies on increasingly few positive observations within each group. Synthetic TPR estimation substantially reduces this unfairness with little change in excess risk. LinearPost (MIB Score) also exhibits greater unfairness despite using the same fitted scores, showing that the advantage of MIB-Fair extends beyond score estimation.

Figure~\ref{fig:sim_groups}(c) further shows that MIB-Fair returns evaluable results in every repetition throughout the displayed range of $K$, whereas the competing methods increasingly fail as groups become sparse. The improvement from PerGroup to MIB-Fair (Direct TPR) does not prevent the eventual failure of direct calibration, which requires positive observations in every group; LinearPost (MIB Score) similarly requires every group to be represented in its calibration sample. MIB-Fair avoids this requirement by using positive donor groups to estimate each target TPR curve. {At larger $K$, its attained unfairness exceeds $\alpha$. Theorem~\ref{thm:unfairness_under_control} bounds this excess by $2\max_a\epsilon_a$, which grows as the effective sample sizes shrink.}

\begin{figure}[!htbp]
  \centering
  \begin{minipage}[t]{0.32\textwidth}
    \centering
    \includegraphics[width=\linewidth]{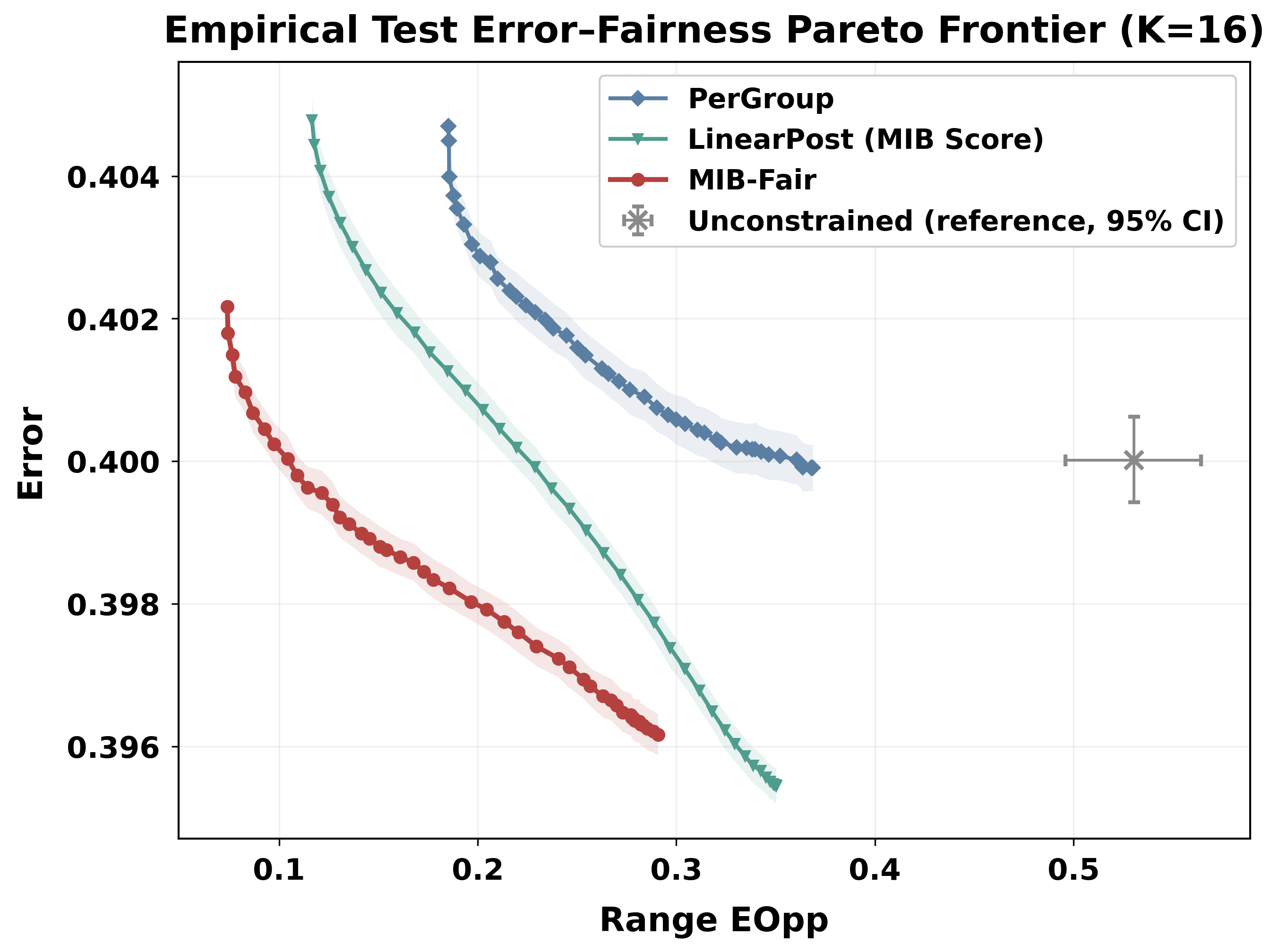}
    \par\smallskip
    {\small (a) $K=16$}
  \end{minipage}\hfill
  \begin{minipage}[t]{0.32\textwidth}
    \centering
    \includegraphics[width=\linewidth]{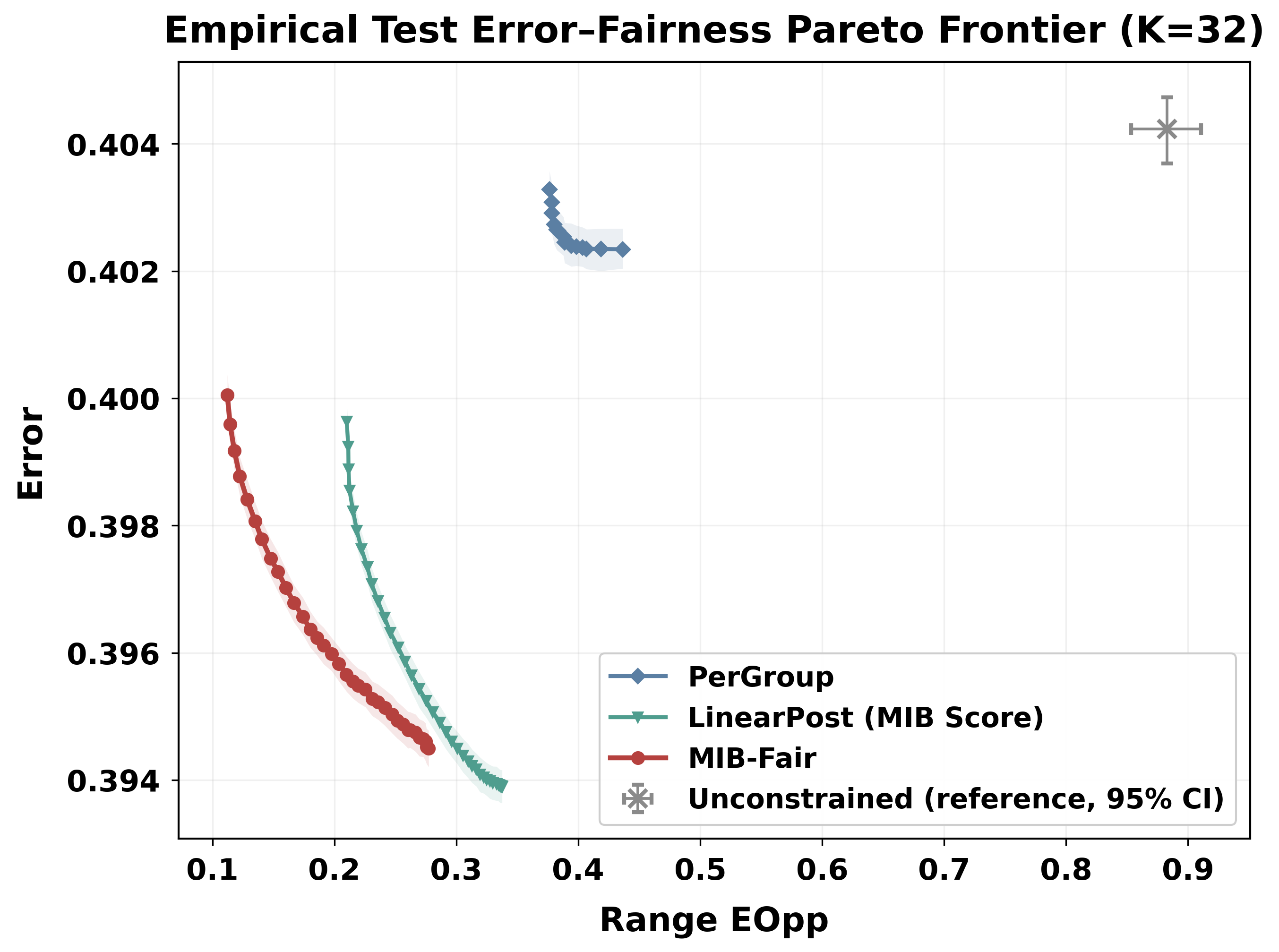}
    \par\smallskip
    {\small (b) $K=32$}
  \end{minipage}\hfill
  \begin{minipage}[t]{0.32\textwidth}
    \centering
    \includegraphics[width=\linewidth]{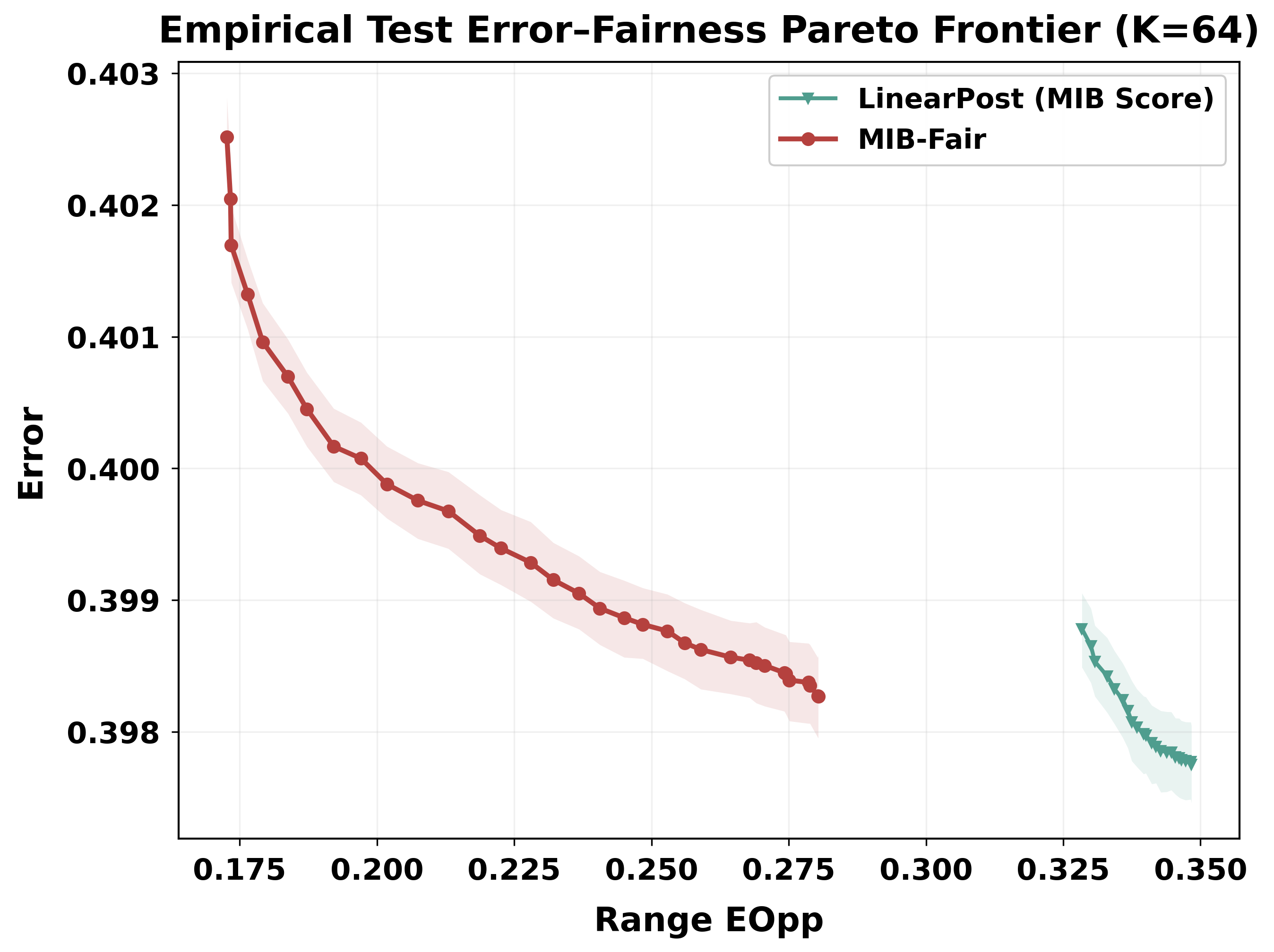}
    \par\smallskip
    {\small (c) $K=64$}
  \end{minipage}

  \caption{Empirical error--fairness frontiers for $K\in\{16,32,64\}$.
  The horizontal and vertical axes show attained test-set Range Equity of Opportunity unfairness and classification error, respectively.
  Each frontier retains the nondominated mean operating points obtained by varying $\alpha$ over $\{0,0.01,\ldots,0.50\}$.
  Unconstrained is included as a separate reference where available.
  Shaded regions indicate pointwise $95\%$ bootstrap confidence intervals for mean classification error.}
  \label{fig:sim_frontier}
\end{figure}

Figure~\ref{fig:sim_frontier} shows the limitations of separate group estimation as $K$ increases. At $K=16$ and $K=32$, every displayed PerGroup point is dominated by MIB-Fair. PerGroup is absent at $K=64$ because its success rate falls below the reporting threshold, reflecting its dependence on sufficient training and positive calibration observations within every group. MIB-Fair retains an error--fairness frontier at all three group resolutions by borrowing information in both estimation stages. Compared with LinearPost (MIB Score), MIB-Fair achieves lower error at comparable unfairness for $K=16$ and $K=32$. At $K=64$, their displayed unfairness ranges no longer overlap: MIB-Fair maintains substantially smaller TPR differences, whereas LinearPost attains slightly lower error only at much greater unfairness.

\begin{figure}[!htbp]
  \centering
  \begin{minipage}[t]{0.48\textwidth}
    \centering
    \includegraphics[width=\linewidth]{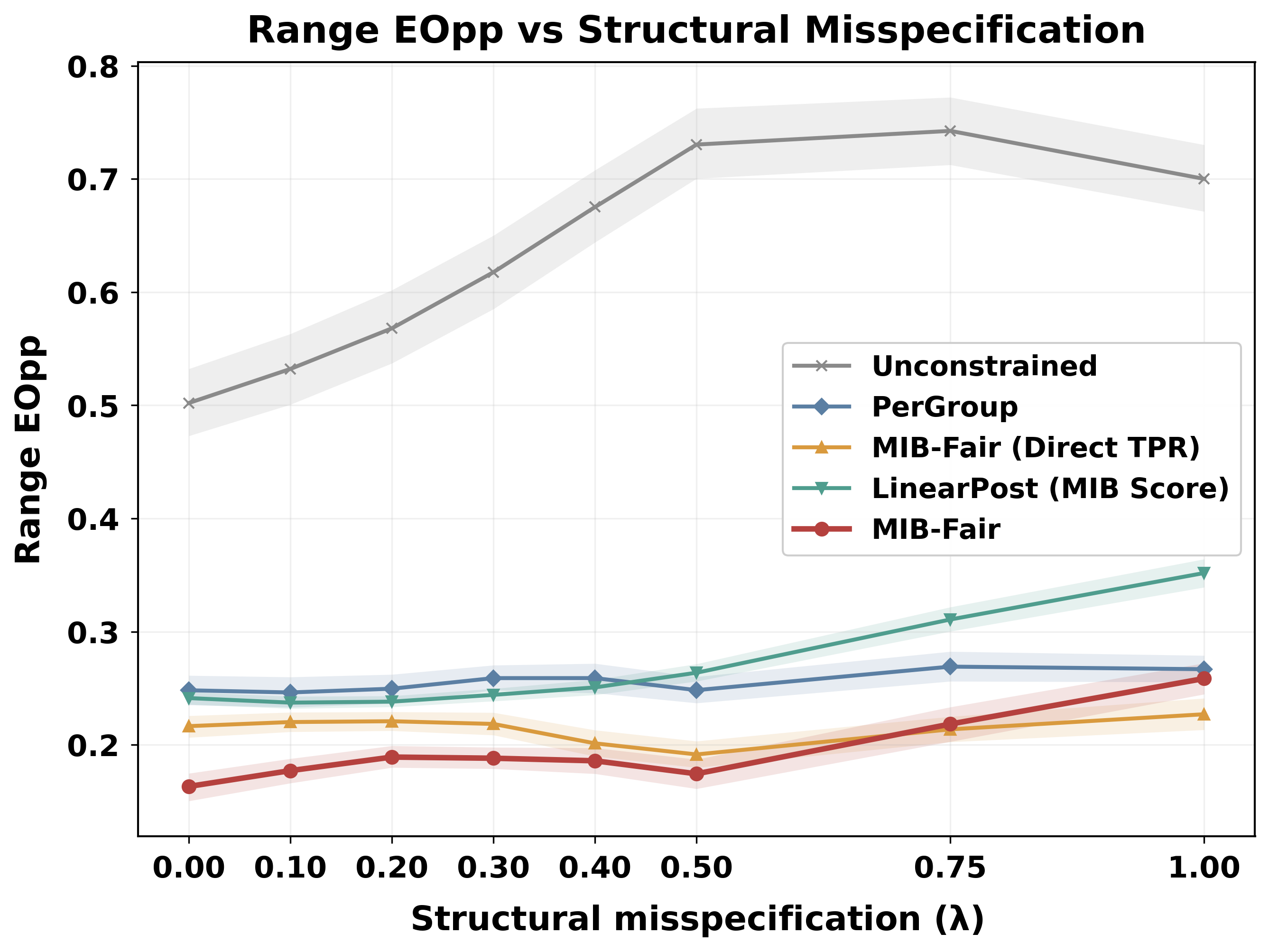}
    \par\smallskip
    {\small (a) Range Equity of Opportunity}
  \end{minipage}\hfill
  \begin{minipage}[t]{0.48\textwidth}
    \centering
    \includegraphics[width=\linewidth]{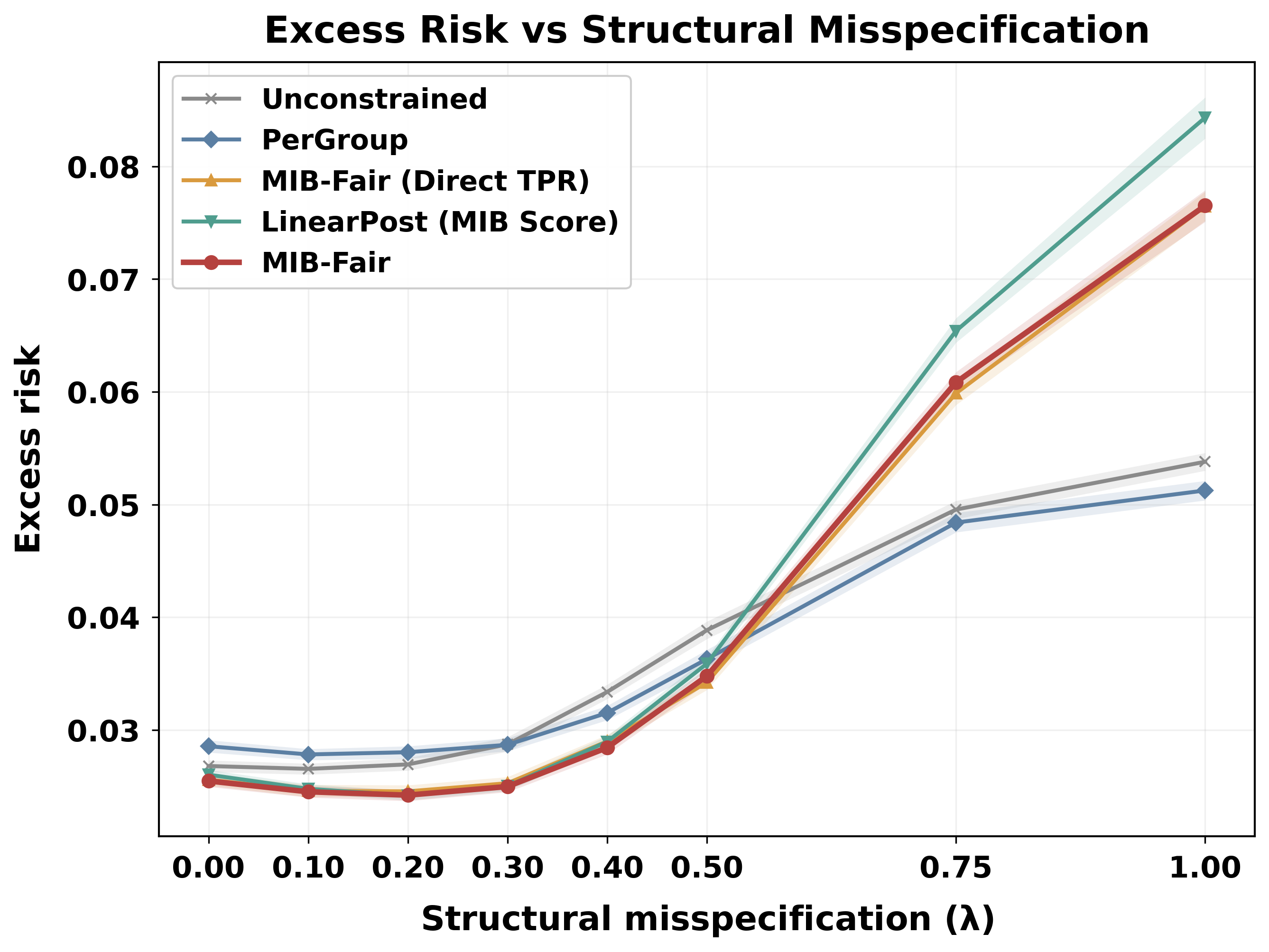}
    \par\smallskip
    {\small (b) Excess risk}
  \end{minipage}

  \caption{Sensitivity to departures from the order-$1$ group interaction structure, with $K=16$ and $\alpha=0.20$.
  The conditional class probability is $\eta_a^{(\lambda)}=(1-\lambda)\eta_a^{(0)}+\lambda\eta_a^{(1)}$, where $\eta_a^{(0)}$ satisfies the assumed structure in Assumption~\ref{ass:eta_ANOVA} and $\eta_a^{(1)}$ has separate smooth coefficients for each group{, which violates Assumption~\ref{ass:eta_ANOVA}}.
  Panels (a) and (b) report test-set unfairness and excess risk relative to the numerical fair oracle for the corresponding $\lambda$.}
  \label{fig:sim_misspecification}
\end{figure}

Figure \ref{fig:sim_misspecification} examines sensitivity to departures from the order-1 group interaction structure. The data-generating process combines the baseline regression functions with alternative smooth regression functions whose coefficients are generated independently for each intersectional group, while MIB-Fair continues to use $q=1$. For $\lambda\leq 0.50$, MIB-Fair achieves the smallest mean TPR range and lower excess risk than PerGroup, indicating that information borrowing remains beneficial under moderate departures from the assumed structure. As $\lambda$ increases further, PerGroup achieves lower excess risk, consistent with the cost of imposing an incorrect structure on score estimation. At $\lambda=1$, MIB-Fair (Direct TPR) also achieves slightly smaller unfairness than MIB-Fair, indicating that synthetic TPR estimation may lose its advantage under substantial misspecification. Since the positive-class conditional distributions also change under this construction, the experiment assesses departures from the structures underlying both score estimation and TPR estimation.

\begin{figure}[!htbp]
  \centering
  \begin{minipage}[t]{0.32\textwidth}
    \centering
    \includegraphics[width=\linewidth]{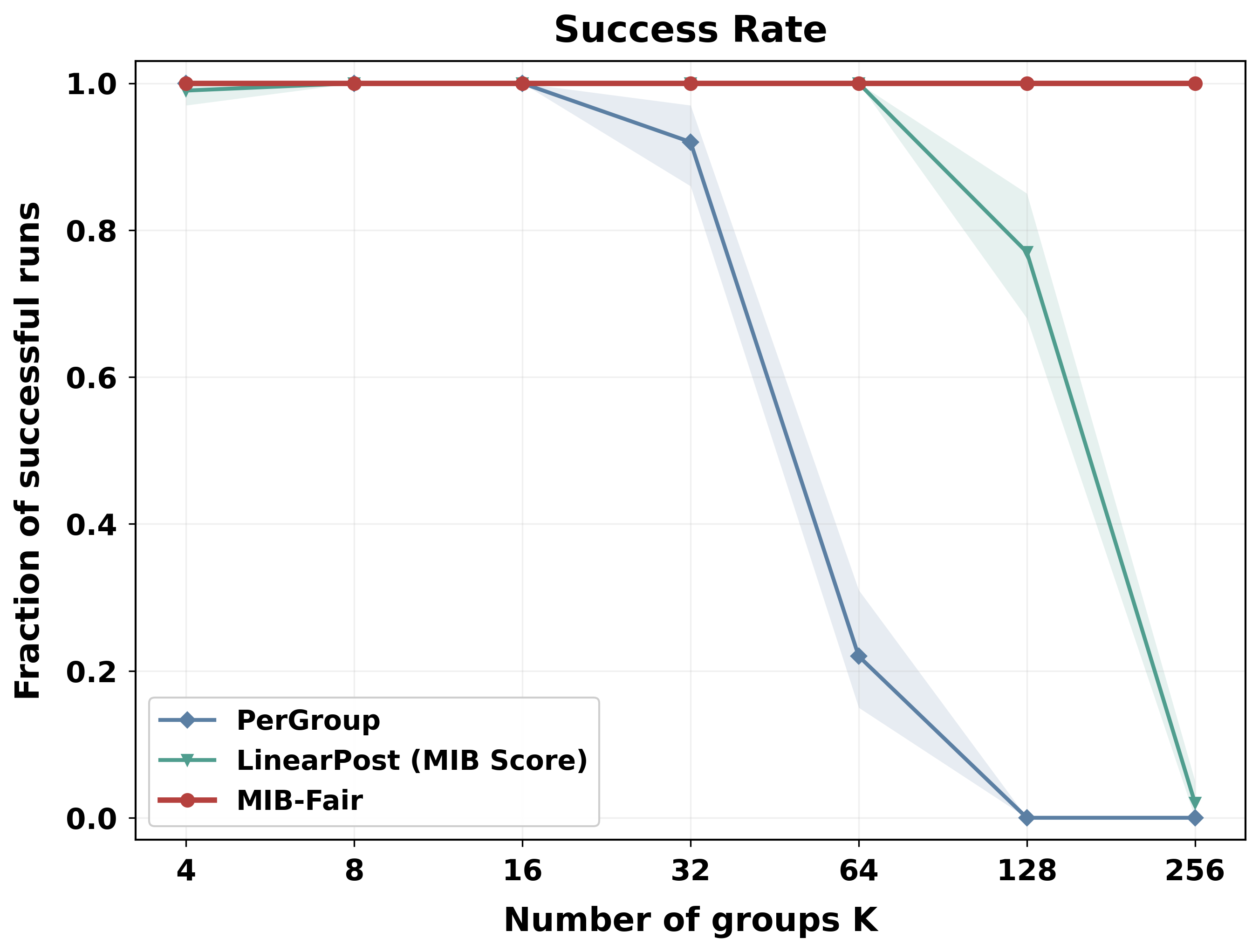}
    \par\smallskip
    {\small (a) Success Rate}
  \end{minipage}\hfill
  \begin{minipage}[t]{0.32\textwidth}
    \centering
    \includegraphics[width=\linewidth]{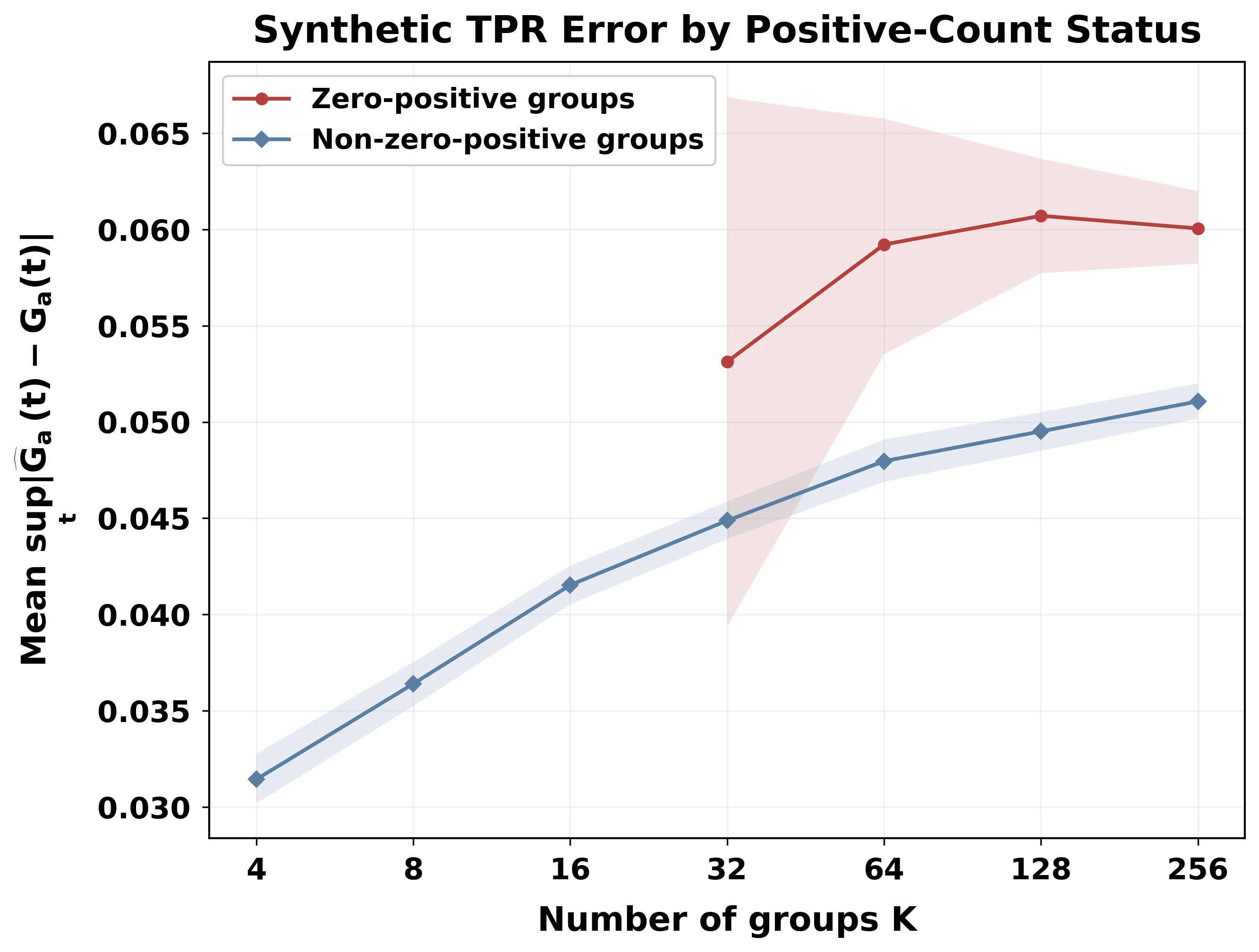}
    \par\smallskip
    {\small (b) Synthetic TPR error}
  \end{minipage}\hfill
  \begin{minipage}[t]{0.32\textwidth}
    \centering
    \includegraphics[width=\linewidth]{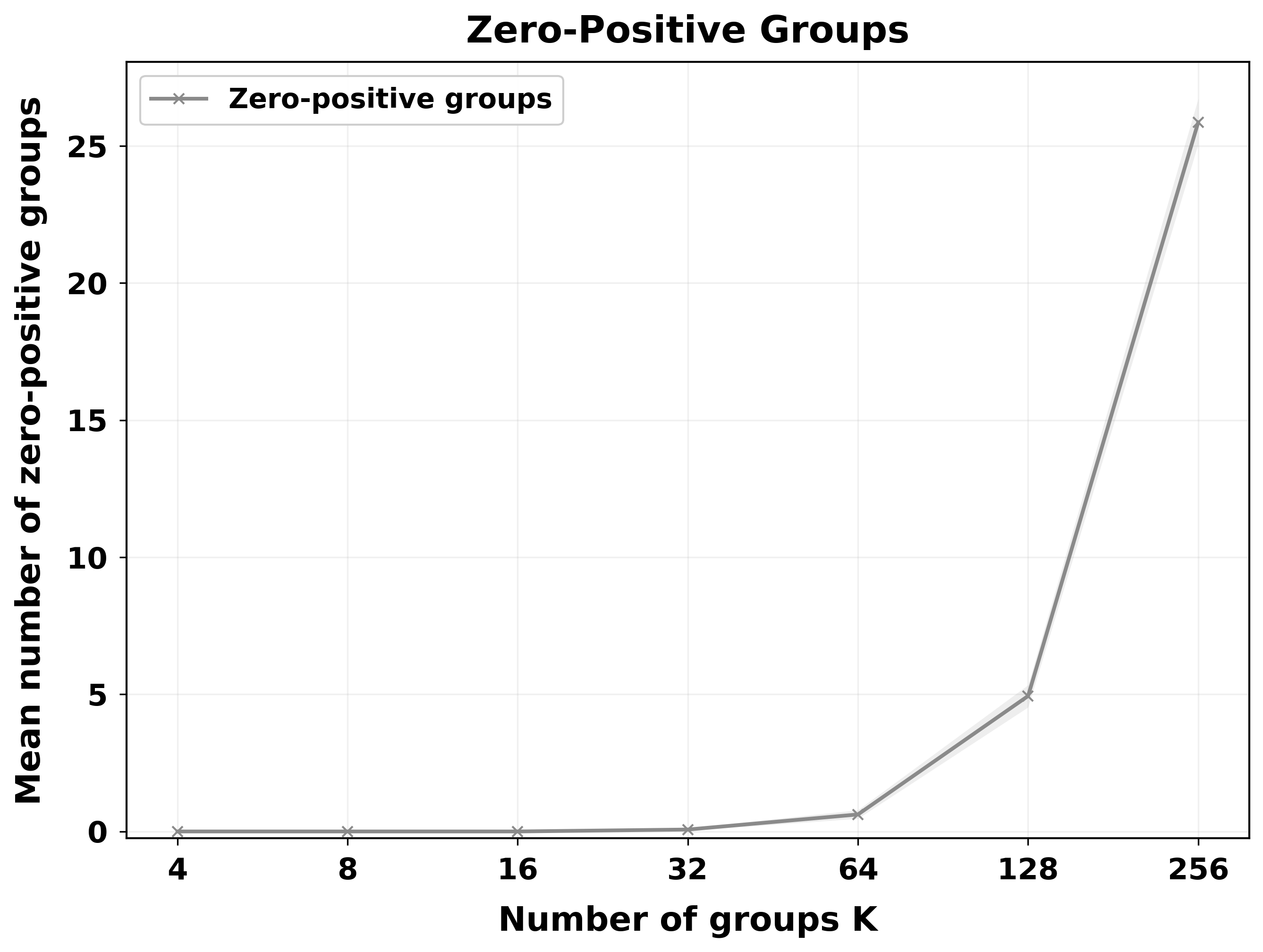}
    \par\smallskip
    {\small (c) Groups without positive observations}
  \end{minipage}

  \caption{Success rates and synthetic TPR estimation with a calibration sample of size $5{,}000$.
Panel (a) reports the fraction of repetitions in which the complete procedure returns finite test error and unfairness, using estimated scores.
Panel (b) uses the true scores and reports the mean across groups of the maximum absolute TPR estimation error over evaluated thresholds, separately for groups with and without positive calibration observations.
Panel (c) reports the mean number of groups without positive calibration observations.}
  \label{fig:sim_zero_positive}
\end{figure}

Figure~\ref{fig:sim_zero_positive}(c) shows that the number of groups without positive calibration observations increases markedly as $K$ grows. Nevertheless, MIB-Fair succeeds in every repetition {(panel (a)), whereas the competing methods fail increasingly often, as in Figure~\ref{fig:sim_groups}(c).} Panel (b) examines synthetic TPR estimation using the true scores to exclude score estimation error. Although errors are somewhat larger for groups without positive observations, they remain close to those for groups with positive observations, showing that borrowing across groups provides useful TPR estimates even without target-group positives.

\section{Real Data Analysis}\label{sec:realdata}
We analyze the nationwide $2025$ Home Mortgage Disclosure Act (HMDA) data \citep{ffiec_hmda2025}. We retain home-purchase applications for principal residences with first liens and one to four units, yielding approximately $1{,}743{,}130$ applications after filtering. We set $Y=1$ for originated or approved but not accepted applications and $Y=0$ for denials. The covariates are loan amount, applicant income, property value, and loan term. We successively incorporate six binary sensitive attributes, yielding $K\in\{2,4,8,16,32,64\}$ intersectional groups; their definitions are given in {Section}~\ref{app:realdata-detail} {of the Supplementary Material}.

{The size of the HMDA data allows us to make classifier construction sparse while keeping enough positive test observations in every intersectional group, including the sparsest ones, to evaluate Range Equity of Opportunity reliably.} We therefore reserve $97\%$ of the observations for testing and divide the remainder equally among training, calibration, and selection. We examine increasing $K$ at $\alpha=0.015$ and the error--fairness tradeoff at $K=8$.

For computational efficiency, we use B-spline regression for score estimation in place of the local polynomial estimator in Algorithm~\ref{alg:eta}. The MIB score estimator incorporates order-$1$ group effects directly on the probability scale, as in Assumption~\ref{ass:eta_ANOVA}, whereas PerGroup fits a separate regression model within each group. MIB-Fair, MIB-Fair (Direct TPR), and LinearPost (MIB Score) share the same fitted scores. Results are based on $100$ random partitions, with three cyclic assignments of the training, calibration, and selection samples per partition. Further details are provided in {Section}~\ref{app:realdata-detail}.

\begin{figure*}[!htbp]
  \centering
  \begin{minipage}[t]{0.48\textwidth}
    \centering
    \includegraphics[width=\linewidth]{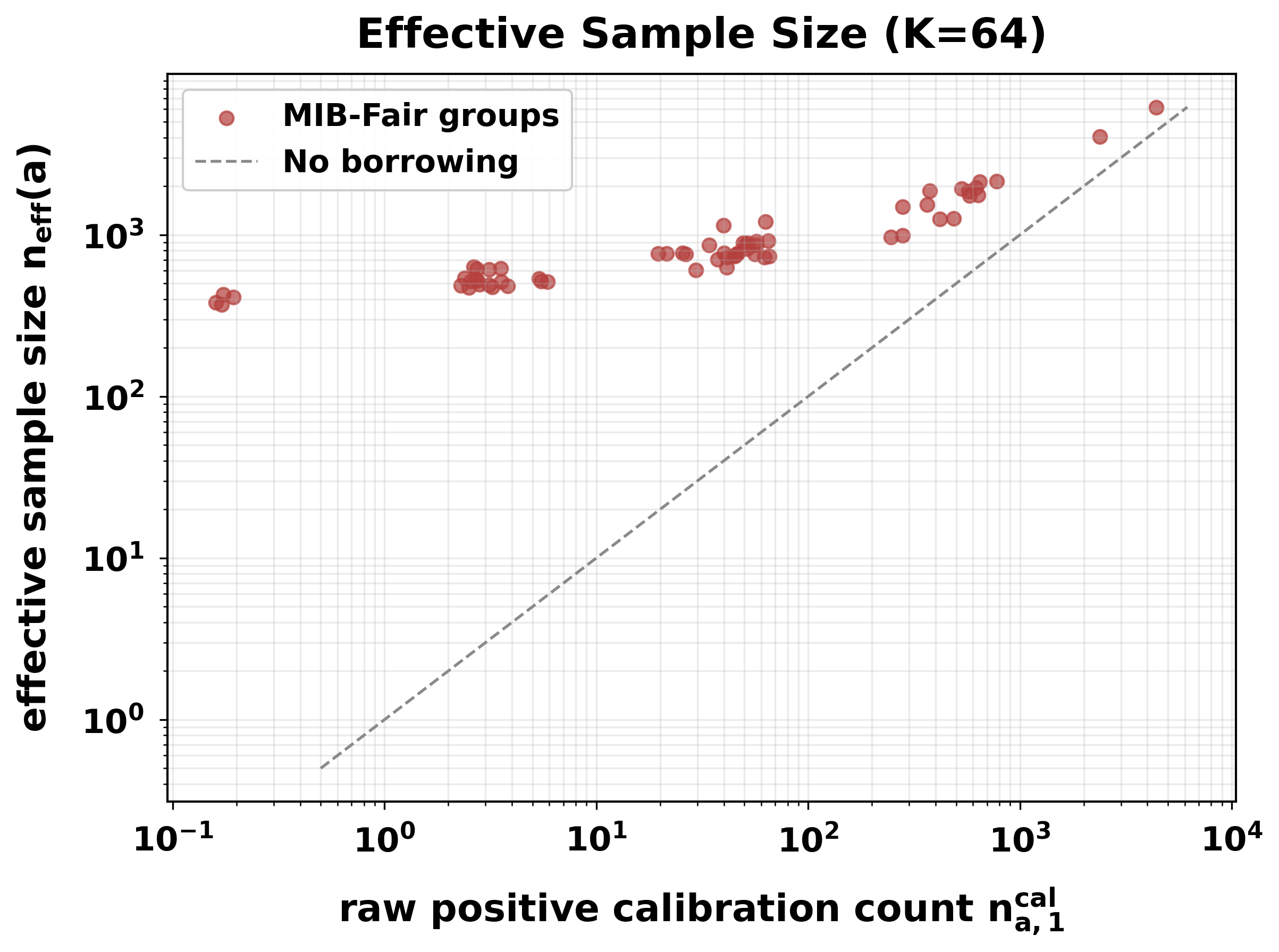}
    \caption{Positive calibration counts and effective sample sizes for the $64$ HMDA intersectional groups. Each point represents one group, averaged over role assignments and random partitions. The dashed line indicates equality. Both axes use logarithmic scales.}
    \label{fig:hmda_neff}
  \end{minipage}\hfill
  \begin{minipage}[t]{0.48\textwidth}
    \centering
    \includegraphics[width=\linewidth]{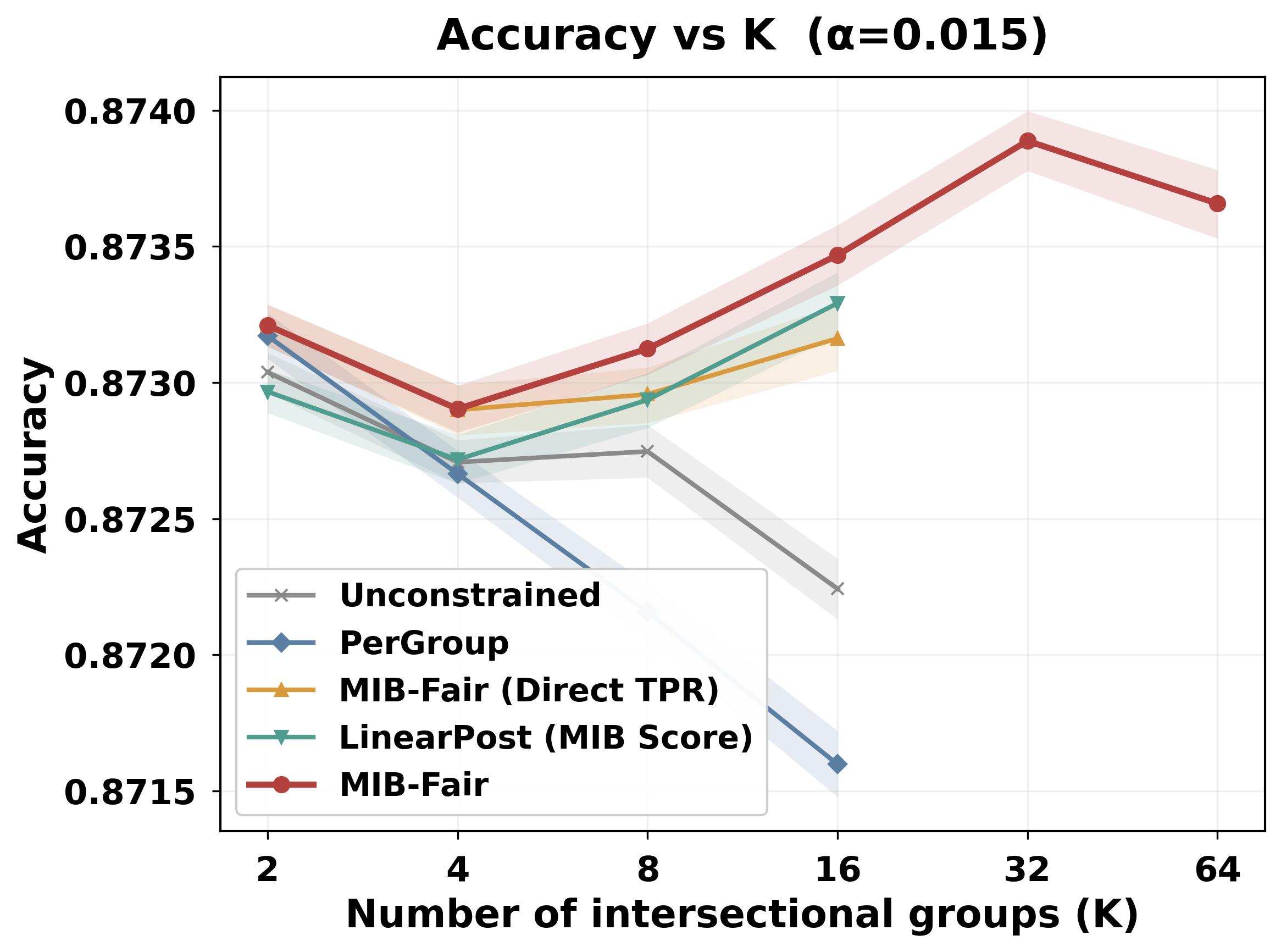}
    \caption{HMDA test accuracy as $K$ increases, with unfairness constraint $\alpha=0.015$.}
    \label{fig:hmda_accuracy}
  \end{minipage}
\end{figure*}

Figure~\ref{fig:hmda_neff} shows substantial variation in positive calibration counts across the $64$ intersectional groups. Effective sample sizes exceed the corresponding raw counts, with the largest relative gains occurring among the sparsest groups. 

\begin{figure*}[!htbp]
  \centering
  \begin{minipage}[t]{0.48\textwidth}
    \centering
    \includegraphics[width=\linewidth]{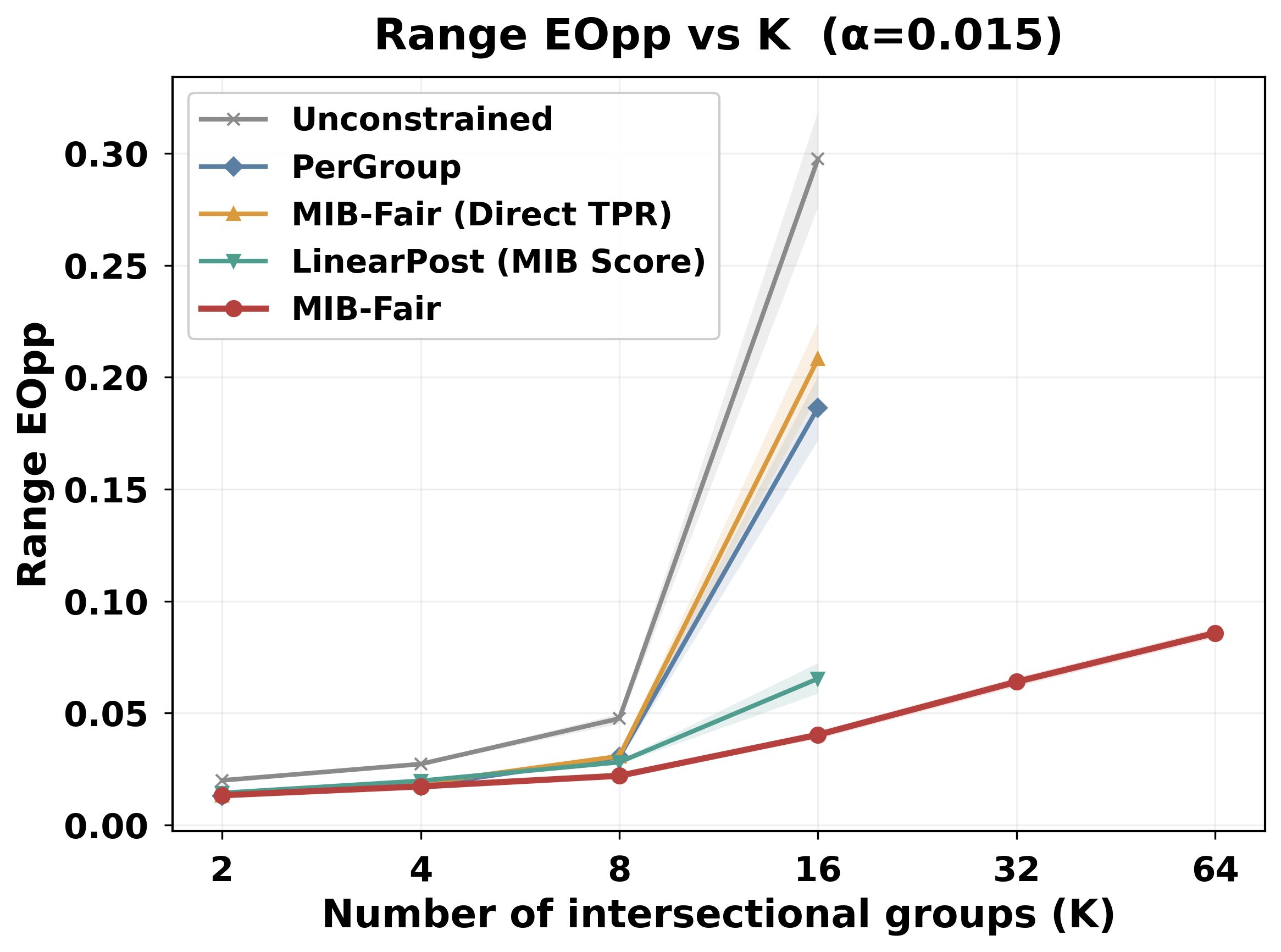}
    \caption{HMDA test-set Range Equity of Opportunity unfairness as $K$ increases, with fairness tolerance $\alpha=0.015$.}
    \label{fig:hmda_unfairness}
  \end{minipage}\hfill
  \begin{minipage}[t]{0.48\textwidth}
    \centering
    \includegraphics[width=\linewidth]{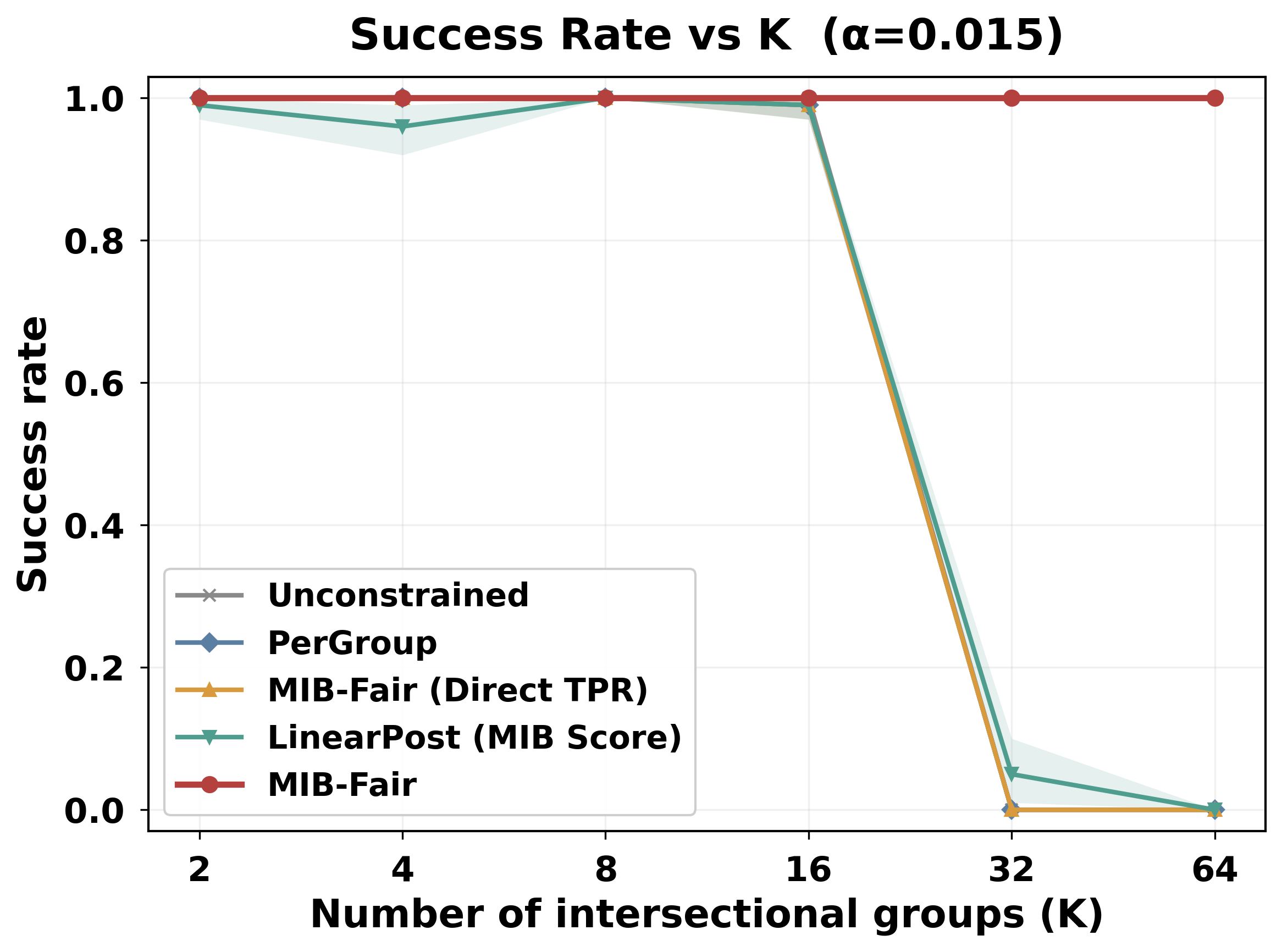}
    \caption{Fraction of successful HMDA repetitions as $K$ increases, with fairness tolerance $\alpha=0.015$. All three role assignments must return evaluable classifiers for a repetition to be successful.}
    \label{fig:hmda_success}
  \end{minipage}
\end{figure*}

Figures~\ref{fig:hmda_accuracy} and~\ref{fig:hmda_unfairness} show that MIB-Fair maintains higher accuracy and achieves smaller TPR disparities than the competing methods under finer groupings. {Its attained unfairness increases with $K$ and exceeds $\alpha=0.015$ under the finest groupings, but more slowly than that of the competing methods.} MIB-Fair (Direct TPR) improves accuracy over PerGroup under finer groupings, but borrowing information for score estimation alone does not yield comparable improvements in fairness.

Figure~\ref{fig:hmda_success} shows that MIB-Fair returns evaluable classifiers in every repetition, whereas the competing methods increasingly fail as $K$ grows, for the reasons discussed in Section~\ref{sec:simulation}. At $K=2$, the order-$1$ representation is saturated and synthetic TPR estimation reduces to direct estimation.

\begin{figure*}[!htbp]
  \centering
  \includegraphics[width=0.55\textwidth]{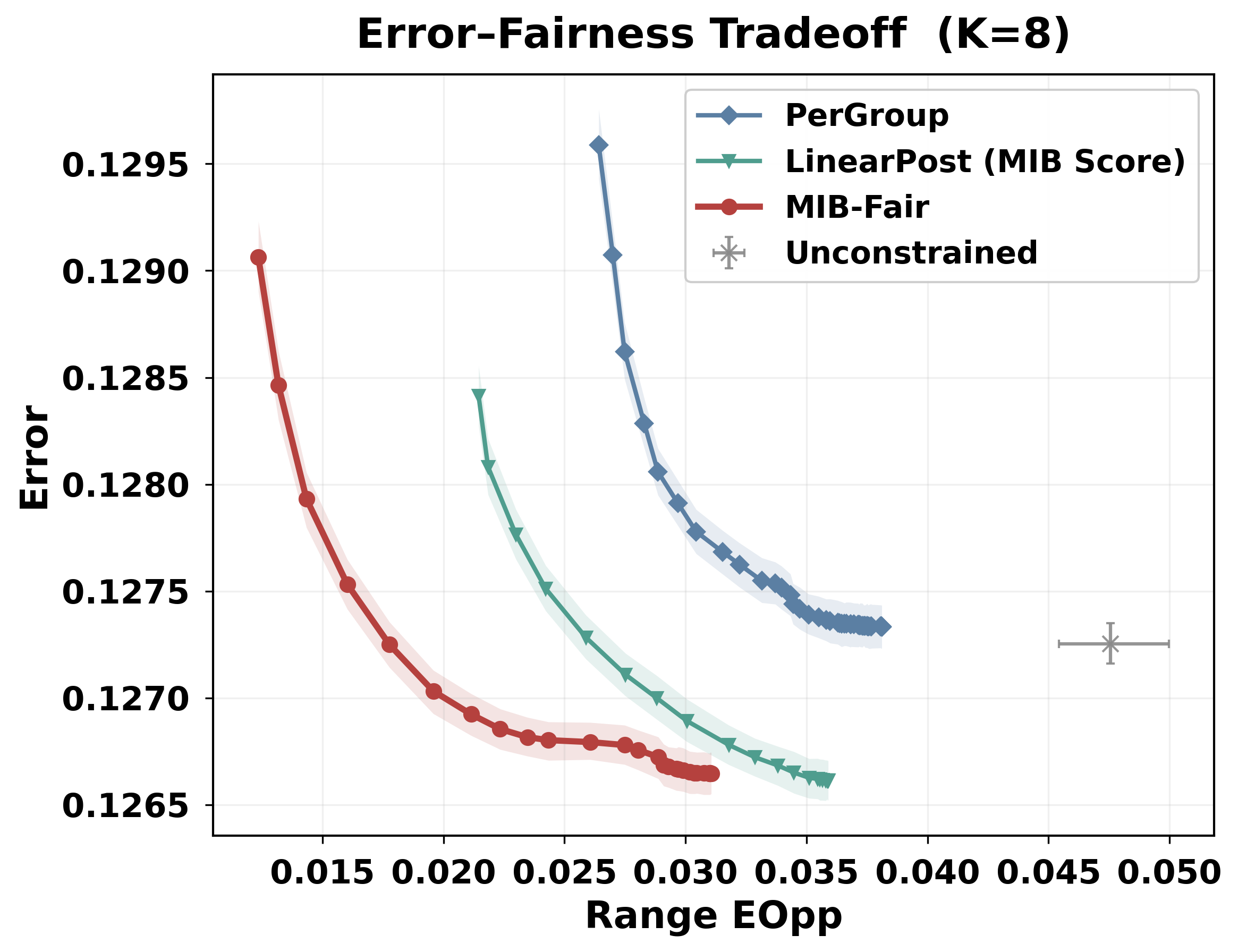}
  \caption{Empirical error--fairness frontiers for the HMDA data with $K=8$. The axes show attained test-set Range Equity of Opportunity unfairness and classification error. Candidate procedures use $61$ equally spaced values of $\alpha$ in $[0,0.15]$, with selection and Pareto filtering described in {Section}~\ref{app:realdata-detail}. Unconstrained is shown as a separate reference. Shaded regions indicate pointwise $95\%$ bootstrap confidence intervals for mean error; error bars for Unconstrained indicate the corresponding intervals for both metrics.}
  \label{fig:hmda_frontier}
\end{figure*}

Figure~\ref{fig:hmda_frontier} shows that MIB-Fair achieves a better error--fairness tradeoff than PerGroup and LinearPost (MIB Score) at $K=8$. At comparable levels of classification error, MIB-Fair achieves substantially smaller TPR disparities. It also achieves both lower error and smaller disparities than Unconstrained. Since MIB-Fair and LinearPost (MIB Score) use the same fitted scores, their difference highlights the benefits of synthetic TPR estimation and the proposed threshold selection procedure.

\section{Discussion}\label{sec:discussion}

This paper develops an information-borrowing approach to fair classification across many sparsely observed intersectional groups. Under low-order group interaction models, we jointly estimate conditional class probabilities and construct TPR curves through information borrowing. We further exploit the common-interval representation of Range Equity of Opportunity to reduce joint threshold optimization to a one-dimensional search. {With} high probability, the population disparity exceeds the tolerance $\alpha$ by at most twice the largest group-specific TPR estimation error. In simulations and the HMDA analysis, MIB-Fair attained smaller TPR disparities than the competing methods at comparable accuracy.

The benefits of information borrowing depend on the relationships assumed among intersectional groups. In particular, our distributional assumption requires higher-order interactions to vanish in the entire positive-class conditional distribution, rather than only in TPRs at particular thresholds. This restriction allows the same donor weights to recover a target group's TPR curve across thresholds, but may introduce bias when important higher-order interactions are present. The sensitivity analysis suggests that information borrowing can remain useful under moderate departures from the assumed structure, while its advantages diminish under more severe misspecification. Moreover, borrowing information requires sufficient diversity among the observed donor groups; even when the rank condition holds, small effective sample sizes may limit the precision of TPR estimation. Thus, the choice of interaction order involves a trade-off between the amount of information that can be shared and the risk of misspecifying group differences.

There are several directions for further investigation. Although the analysis in Section~\ref{subsec:approx-structure} allows nonzero higher-order interactions and quantifies their effects on estimation, fairness, and excess risk, assessing the magnitude of the approximation errors $\Delta_\eta$ and $\Delta_\mu$ in Equation~\eqref{eq:approx-structure} from observed data remains an important practical problem. Another direction is to select the interaction order adaptively from data, balancing the estimation gains from information borrowing against the bias introduced by excluding higher-order interactions. {It would also be useful to quantify the error that arises when the finite search grid $\mathcal S$ does not contain $s_\alpha^*$, which Theorem~\ref{thm:riskUB} excludes.} Finally, developing sharper, data-dependent error bounds for synthetic TPR estimation could provide tighter fairness guarantees across all intersectional groups.

\section*{Data Availability Statement}
The 2025 Home Mortgage Disclosure Act (HMDA) data analyzed in Section~\ref{sec:realdata} are publicly available at \url{https://ffiec.cfpb.gov/data-publication/}. Sections~\ref{app:simulation-detail} and~\ref{app:realdata-detail} of the Supplementary Material describe the simulation design and the preprocessing of the HMDA data, respectively.

\bigskip
\begin{center}
{\large\bfseries {SUPPLEMENTARY MATERIAL}}
\end{center}

\begin{description}
\item[{Supplement:}] {Section~\ref{app:est-details} details the order-$q$ group interaction features, the effective sample size, and the derivation of the synthetic TPR estimator. Section~\ref{app:numerical-detail} describes the simulation design and the processing of the HMDA data, with implementation details for both. Section~\ref{app:proofs} states the regularity conditions for score estimation and proves Proposition~\ref{pro:bayes-optimal}, Theorems~\ref{thm:eta_error}--\ref{thm:riskUB}, and Lemmas~\ref{lem:selection_error} and~\ref{lem:tpr_true_score}. Section~\ref{app:structure-compatibility} shows that the two conditional interaction structures are compatible. Section~\ref{app:approx-structure} gives the results under approximate interaction structures summarized in Section~\ref{subsec:approx-structure}. (PDF)}
\end{description}

\bibliography{ref}
\bibliographystyle{plainnat}

\clearpage
\setcounter{section}{0}
\expandafter\def\csname theHsection\endcsname{supp.\arabic{section}}
\setcounter{subsection}{0}
\expandafter\def\csname theHsubsection\endcsname{\theHsection.\arabic{subsection}}
\setcounter{subsubsection}{0}
\expandafter\def\csname theHsubsubsection\endcsname{\theHsubsection.\arabic{subsubsection}}
\setcounter{equation}{0}
\expandafter\def\csname theHequation\endcsname{supp.\arabic{equation}}
\setcounter{figure}{0}
\expandafter\def\csname theHfigure\endcsname{supp.\arabic{figure}}
\setcounter{table}{0}
\expandafter\def\csname theHtable\endcsname{supp.\arabic{table}}
\setcounter{algorithm}{0}
\expandafter\def\csname theHalgorithm\endcsname{supp.\arabic{algorithm}}
\setcounter{theorem}{0}
\expandafter\def\csname theHtheorem\endcsname{supp.\arabic{theorem}}
\setcounter{lemma}{0}
\expandafter\def\csname theHlemma\endcsname{supp.\arabic{lemma}}
\setcounter{proposition}{0}
\expandafter\def\csname theHproposition\endcsname{supp.\arabic{proposition}}
\setcounter{corollary}{0}
\expandafter\def\csname theHcorollary\endcsname{supp.\arabic{corollary}}
\setcounter{assumption}{0}
\expandafter\def\csname theHassumption\endcsname{supp.\arabic{assumption}}
\setcounter{condition}{0}
\expandafter\def\csname theHcondition\endcsname{supp.\arabic{condition}}
\setcounter{definition}{0}
\expandafter\def\csname theHdefinition\endcsname{supp.\arabic{definition}}
\setcounter{remark}{0}
\expandafter\def\csname theHremark\endcsname{supp.\arabic{remark}}
\renewcommand{\thesection}{S\arabic{section}}
\renewcommand{\theequation}{S\arabic{equation}}
\renewcommand{\thefigure}{S\arabic{figure}}
\renewcommand{\thetable}{S\arabic{table}}
\renewcommand{\thealgorithm}{S\arabic{algorithm}}
\renewcommand{\thetheorem}{S\arabic{theorem}}
\renewcommand{\thelemma}{S\arabic{lemma}}
\renewcommand{\theproposition}{S\arabic{proposition}}
\renewcommand{\thecorollary}{S\arabic{corollary}}
\renewcommand{\theassumption}{S\arabic{assumption}}
\renewcommand{\thecondition}{S\arabic{condition}}
\renewcommand{\thedefinition}{S\arabic{definition}}
\renewcommand{\theremark}{S\arabic{remark}}

\begin{center}\Large Supplementary Material for ``Information Borrowing for Multi-Group Fair Classification with Sparse Intersectional Groups''\end{center}

\section{Group Interaction Features and Estimator Details}\label{app:est-details}
\subsection{Order-$q$ Group Interaction Features}\label{app:features}
For each sensitive attribute $j\in[d]$, take its first level as the reference level and define
\begin{align*}
\phi_j(a_j)=\left(\mathbf{1}\{a_j=2\},\ldots,\mathbf{1}\{a_j=K_j\}\right)^\top\in\{0, 1\}^{K_j-1}.
\end{align*}
The vector $\phi_j(a_j)$ records the level of attribute $j$ relative to its reference level.

For $q\in[d]$, we construct the order-$q$ group interaction feature vector by concatenating all interaction terms involving at most $q$ sensitive attributes. Specifically, define
\begin{align*}
x_a^{(q)}=\bigoplus_{\substack{S\subseteq[d]\\|S|\leq q}}\bigotimes_{j\in S}\phi_j(a_j),
\end{align*}
where $\bigoplus$ denotes concatenation of the components in a fixed order, $\bigotimes$ denotes the Kronecker product, and the empty-set component is defined as $\bigotimes_{j\in\varnothing}\phi_j(a_j)=1$. The dimension of the resulting vector is
\begin{align*}
p_q=\dim\left(x_a^{(q)}\right)=\sum_{\substack{S\subseteq[d]\\|S|\leq q}}\prod_{j\in S}(K_j-1).
\end{align*}

The feature vector $x_a^{(q)}$ contains the constant term, the main effects of individual sensitive attributes, and their interactions of order at most $q$. For $q=1$, only the constant term and main effects are included. Increasing $q$ adds higher-order interactions to the existing feature vector, while $q=d$ gives a saturated representation with $p_d=K$.

For illustration, consider $d=3$ binary sensitive attributes. In this case, $\phi_j(a_j)=\mathbf{1}\{a_j=2\}$ is a scalar for each $j\in[3]$. Writing $\phi_j=\phi_j(a_j)$ for simplicity, the interaction terms are
\begin{align*}
\underbrace{1}_{\text{Constant}},\qquad \underbrace{(\phi_1,\phi_2,\phi_3)}_{\text{Main effects}},\qquad \underbrace{(\phi_1\phi_2,\phi_1\phi_3,\phi_2\phi_3)}_{\text{Pairwise interactions}},\qquad \underbrace{\phi_1\phi_2\phi_3}_{\text{Three-way interaction}}.
\end{align*}
The order-$q$ feature vector is obtained by concatenating the constant term and all interaction terms up to order $q$, giving $p_1=4$, $p_2=7$, and $p_3=8$.

For example, for $a=(2,1,2)$, we have $(\phi_1,\phi_2,\phi_3)=(1,0,1)$. The corresponding order-$2$ feature vector is
\begin{align*}
x_{(2,1,2)}^{(2)}=(1,1,0,1,0,1,0)^\top.
\end{align*}
Thus, each group $a$ is associated with a single $p_q$-dimensional vector formed by concatenating the included interaction terms.

The preceding example considers binary sensitive attributes. More generally, when attribute $j$ has $K_j$ levels, each interaction involving a subset $S\subseteq[d]$ contributes $\prod_{j\in S}(K_j-1)$ components to the feature vector. In particular, the dimensions of the first-order, second-order, and saturated representations are
\begin{align*}
p_1&=1+\sum_{j=1}^d(K_j-1),\\ p_2&=1+\sum_{j=1}^d(K_j-1)+\sum_{1\leq j<k\leq d}(K_j-1)(K_k-1),\\ p_d&=\prod_{j=1}^dK_j=K.
\end{align*}
For example, with $d=3$ and $(K_1,K_2,K_3)=(3,2,3)$, we have $K=18$, whereas $p_1=6$, $p_2=14$, and $p_3=18$. Thus, the dimension of $x_a^{(q)}$ depends on both the interaction order $q$ and the numbers of levels of the sensitive attributes.

Throughout, we consider a fixed interaction order $1\leq q<d$, so that $p_q<K$. The saturated case $q=d$, for which $p_q=K$, serves as a reference for comparison. {Section}~\ref{subsec:neff} shows how the shared interaction components allow information to be borrowed across groups.

\subsection{\texorpdfstring{Effective Sample Size under Order-$q$ Group Interactions}{Effective Sample Size under Order-q Group Interactions}}\label{subsec:neff}
For a vector of nonnegative counts $m=(m_b)_{b\in\mathcal A}$, define the set of observed groups $\mathcal D(m)=\{b\in\mathcal A:m_b>0\}$ and the group information matrix
\begin{align*}
M_q(m)=\sum_{b\in\mathcal A}m_b\,x_b^{(q)}x_b^{(q)\top}.
\end{align*}
Groups with $m_b=0$ do not contribute to $M_q(m)$, and $M_q(m)$ is invertible if and only if the feature vectors $\{x_b^{(q)}:b\in\mathcal D(m)\}$ span $\mathbb R^{p_q}$.

\begin{definition}[Effective sample size]\label{def:neff}
If $M_q(m)$ is invertible, the effective sample size of group $a\in\mathcal A$ under the counts $m$ is
\begin{align*}
n_{\mathrm{eff}}(a;m)=\left\{x_a^{(q)\top}M_q(m)^{-1}x_a^{(q)}\right\}^{-1}.
\end{align*}
\end{definition}

The effective sample size has a variational characterization that explains its role in both estimators. Suppose a quantity for group $a$ is estimated by a combination $\sum_{b\in\mathcal D(m)}\omega_b\widehat\theta_b$, where each $\widehat\theta_b$ averages $m_b$ independent observations from group $b$, each with variance at most $\sigma^2$. The variance of the combination is at most $\sigma^2\sum_{b\in\mathcal D(m)}\omega_b^2/m_b$, and under an order-$q$ structure it targets the group-$a$ quantity whenever $\sum_{b\in\mathcal D(m)}\omega_bx_b^{(q)}=x_a^{(q)}$. For every such $\omega$, substituting the constraint and applying the Cauchy--Schwarz inequality gives
\begin{align*}
x_a^{(q)\top}M_q(m)^{-1}x_a^{(q)}
&=\sum_{b\in\mathcal D(m)}\frac{\omega_b}{\sqrt{m_b}}\left\{\sqrt{m_b}\,x_b^{(q)\top}M_q(m)^{-1}x_a^{(q)}\right\}\\
&\le\left(\sum_{b\in\mathcal D(m)}\frac{\omega_b^2}{m_b}\right)^{1/2}\left\{\sum_{b\in\mathcal D(m)}m_b\bigl(x_b^{(q)\top}M_q(m)^{-1}x_a^{(q)}\bigr)^2\right\}^{1/2}\\
&=\left(\sum_{b\in\mathcal D(m)}\frac{\omega_b^2}{m_b}\right)^{1/2}\left\{x_a^{(q)\top}M_q(m)^{-1}x_a^{(q)}\right\}^{1/2},
\end{align*}
where the last step uses $\sum_{b\in\mathcal D(m)}m_bx_b^{(q)}x_b^{(q)\top}=M_q(m)$. Since $x_a^{(q)\top}M_q(m)^{-1}x_a^{(q)}>0$, dividing by its square root and squaring gives $\sum_{b\in\mathcal D(m)}\omega_b^2/m_b\ge 1/n_{\mathrm{eff}}(a;m)$. The weights $\omega_b^\star=m_b\,x_b^{(q)\top}M_q(m)^{-1}x_a^{(q)}$ are feasible, since $\sum_{b\in\mathcal D(m)}\omega_b^\star x_b^{(q)}=M_q(m)M_q(m)^{-1}x_a^{(q)}=x_a^{(q)}$, and they attain equality. Equality in the Cauchy--Schwarz inequality requires $\omega=c\,\omega^\star$, and the constraint forces $c=1$, so $\omega^\star$ is the unique minimizer. Hence
\begin{align}\label{eq:neff_variational}
\frac{1}{n_{\mathrm{eff}}(a;m)}=\min_{\omega}\left\{\sum_{b\in\mathcal D(m)}\frac{\omega_b^2}{m_b}:\ \sum_{b\in\mathcal D(m)}\omega_bx_b^{(q)}=x_a^{(q)}\right\}.
\end{align}
Thus, $n_{\mathrm{eff}}(a;m)$ is the number of observations from group $a$ alone that would give the same variance bound as the best combination of all observed groups. The following properties are immediate.
\begin{enumerate}
\item[(i)] If $m_a>0$, the weights $\omega_b=\mathbf 1(b=a)$ are feasible in \eqref{eq:neff_variational}, so $n_{\mathrm{eff}}(a;m)\ge m_a$. Borrowing never reduces the effective sample size relative to using group $a$ alone.
\item[(ii)] Under the saturated representation $q=d$, the vectors $\{x_b^{(d)}:b\in\mathcal A\}$ form a basis of $\mathbb R^K$. Invertibility then requires $m_b>0$ for every group, the only feasible weights are $\omega_b=\mathbf 1(b=a)$, and $n_{\mathrm{eff}}(a;m)=m_a$.
\item[(iii)] If $q<d$, $M_q(m)$ can be invertible even when $m_a=0$. The effective sample size of such a group is still positive, so the group can be represented through the observed groups.
\item[(iv)] Since $\sum_{b\in\mathcal A}m_b\,x_b^{(q)\top}M_q(m)^{-1}x_b^{(q)}=\operatorname{tr}(I_{p_q})$,
\begin{align*}
\sum_{b\in\mathcal D(m)}\frac{m_b}{n_{\mathrm{eff}}(b;m)}=p_q.
\end{align*}
Consequently, $\min_{b\in\mathcal D(m)}n_{\mathrm{eff}}(b;m)\le\|m\|_1/p_q$, with equality when all observed groups have the same effective sample size.
\end{enumerate}
For example, consider $d$ binary sensitive attributes with $q=1$ and counts equally distributed across the $K=2^d$ intersectional groups, so that $m_b=\|m\|_1/2^d$. Then $p_q=d+1$, and direct calculation gives $n_{\mathrm{eff}}(a;m)=\|m\|_1/(d+1)$ for every group, compared with $m_a=\|m\|_1/2^d$. Thus, the low-order interaction structure increases the effective sample size by a factor of $2^d/(d+1)$.

The two estimators use different counts: the training counts $n_{\cdot}^{\mathrm{tr}}=(n_b^{\mathrm{tr}})_{b\in\mathcal A}$ for the conditional class probabilities, and the positive calibration counts $n_{\cdot,1}^{\mathrm{cal}}=(n_{b,1}^{\mathrm{cal}})_{b\in\mathcal A}$ for the TPR curves. We write
\begin{align*}
n_{\mathrm{eff}}^\eta(a)=n_{\mathrm{eff}}(a;n_{\cdot}^{\mathrm{tr}}),\qquad n_{\mathrm{eff}}(a)=n_{\mathrm{eff}}(a;n_{\cdot,1}^{\mathrm{cal}}).
\end{align*}

\subsection{Derivation of the Synthetic TPR Estimator}\label{app:syn-deriv}
Under Condition~\ref{ass:fullrank}, the donor feature vectors span $\mathbb R^{p_q}$. Consequently, for each target group $a$, there exists a weight vector $\omega_a=(\omega_{a,b}:b\in\mathcal D_1)^\top$ satisfying $X_D\omega_a=x_a^{(q)}$. Combining this condition with Assumption~\ref{ass:A2} gives
\begin{align}
\mu_a^+(B) &= \sum_{b\in\mathcal D_1}\omega_{a,b}\mu_b^+(B),\qquad B\in\mathcal B(\mathcal X). \label{eq:syn_distribution_identity}
\end{align}
Thus, any weights satisfying the balancing condition provide an exact representation of the target positive-class conditional distribution through the donor distributions. This identity holds for every measurable set and does not require the target group itself to belong to $\mathcal D_1$. Although Assumption~\ref{ass:A2} introduces the unknown signed measures $C_1,\ldots,C_{p_q}$, these measures do not need to be estimated.

For a fixed target group $a$ and threshold $t$, Equation \eqref{eq:syn_distribution_identity} can be applied to the set $\{x:2\widehat\eta_a(x)-1>t\}$. This gives
\begin{align*}
G_a^{(\widehat\eta)}(t)=\sum_{b\in\mathcal D_1}\omega_{a,b}F_{a,b}(t),\qquad F_{a,b}(t)=P\left(2\widehat\eta_a(X)-1>t\mid Y=1,A=b,\widehat\eta\right).
\end{align*}
Since the weights do not depend on the measurable set $B$, the same weights can be used for all thresholds $t$. Every probability $F_{a,b}(t)$ involves the target-group score $\widehat\eta_a$. Evaluating the donor group's own score $\widehat\eta_b$ would generally define a different event and would not yield this identity.

Replacing each $F_{a,b}(t)$ by its empirical counterpart gives, for any weights satisfying $X_D\omega_a=x_a^{(q)}$,
\begin{align}\label{eq:syn_generic}
\widehat G_a(t;\omega_a)=\sum_{b\in\mathcal D_1}\omega_{a,b}\widehat F_{a,b}(t),\qquad \widehat F_{a,b}(t)=\frac{1}{n_{b,1}^{\mathrm{cal}}}\sum_{i\in\mathcal D_{\mathrm{cal}}:A_i=b,Y_i=1}\mathbf 1\{2\widehat\eta_a(X_i)-1>t\}.
\end{align}
Since $\widehat\eta$ is independent of $\mathcal D_{\mathrm{cal}}$, each $\widehat F_{a,b}(t)$ is unbiased for $F_{a,b}(t)$, so $\widehat G_a(t;\omega_a)$ is unbiased for $G_a^{(\widehat\eta)}(t)$ for every such choice of weights.

The weights are not unique when $J_1>p_q$, and different choices, although all unbiased, can have different variances. For a fixed threshold $t$, each indicator $\mathbf 1\{2\widehat\eta_a(X_i)-1>t\}$ has conditional variance at most $1/4$. Since the calibration observations are independent, the variance of $\widehat G_a(t;\omega_a)$ is bounded by $\frac14\sum_{b\in\mathcal D_1}\omega_{a,b}^2/n_{b,1}^{\mathrm{cal}}$. We therefore choose the weights to minimize this upper bound by solving
\begin{align}
\omega_a^\star &= \underset{\omega_a\in\mathbb R^{J_1}}{\arg\min}\sum_{b\in\mathcal D_1}\frac{\omega_{a,b}^2}{n_{b,1}^{\mathrm{cal}}}\quad\text{subject to}\quad\sum_{b\in\mathcal D_1}\omega_{a,b}x_b^{(q)}=x_a^{(q)}. \label{pro:1}
\end{align}
This is the problem in \eqref{eq:neff_variational} with counts $m=n_{\cdot,1}^{\mathrm{cal}}$. Under Condition~\ref{ass:fullrank}, its unique solution is $\omega_a^\star=N_1X_D^\top M_{1,q}^{-1}x_a^{(q)}$, and its optimal value is
\begin{align}
\sum_{b\in\mathcal D_1}\frac{(\omega_{a,b}^\star)^2}{n_{b,1}^{\mathrm{cal}}} &= x_a^{(q)\top}M_{1,q}^{-1}x_a^{(q)}=\frac{1}{n_{\mathrm{eff}}(a)}. \label{eq:syn_effective_size}
\end{align}
By property (i) in {Section}~\ref{subsec:neff}, $n_{\mathrm{eff}}(a)\ge n_{a,1}^{\mathrm{cal}}$ whenever $n_{a,1}^{\mathrm{cal}}>0$.

The optimal weights also admit a regression interpretation that parallels Algorithm~\ref{alg:eta}. Since $\omega_{a,b}^\star/n_{b,1}^{\mathrm{cal}}=x_b^{(q)\top}M_{1,q}^{-1}x_a^{(q)}$, the synthetic estimate is a single weighted sum over the positive calibration observations,
\begin{align*}
\widehat G_a(t;\omega_a^\star)=\sum_{i\in\mathcal D_{\mathrm{cal}}:Y_i=1}x_{A_i}^{(q)\top}M_{1,q}^{-1}x_a^{(q)}\,\mathbf 1\{2\widehat\eta_a(X_i)-1>t\}=x_a^{(q)\top}\widehat\gamma_a(t),
\end{align*}
where $\widehat\gamma_a(t)$ is the ordinary least-squares coefficient from regressing $\mathbf 1\{2\widehat\eta_a(X_i)-1>t\}$ on $x_{A_i}^{(q)}$ over the positive calibration observations. Under Assumption~\ref{ass:A2}, this linear model is correctly specified, because the conditional mean of the response for an observation in group $b$ is $x_b^{(q)\top}C(\{x:2\widehat\eta_a(x)-1>t\})$. Algorithm~\ref{alg:syntpr} computes $\widehat G_a^{\mathrm{syn},(\widehat\eta)}(t):=\widehat G_a(t;\omega_a^\star)$ for all groups and thresholds.

\section{Data Generation and Implementation Details}\label{app:numerical-detail}
\subsection{Simulation Design and Implementation}\label{app:simulation-detail}
The sensitive attributes $A_1,\ldots,A_d$ are independent and binary, giving $K=2^d$ intersectional groups. The probabilities $\mathbb P(A_j=2)$ are the first $d$ entries of $(0.20,0.25,0.30,0.70,0.75,0.45,0.55,0.50)$. Independently of $A$, we generate $X\sim\operatorname{Unif}[-1,1]$ and then $Y\mid(X,A=a)\sim\operatorname{Bernoulli}\{\eta_a(X)\}$. The baseline regression function is
\begin{align*}
h_0(x)&=\sin(\pi x), \qquad h_1(x)=\cos(2\pi x),\qquad
h_2(x)=\sin(3\pi x), \qquad h_3(x)=\cos(4\pi x),\\
\eta_a(x)
&=\frac12+\frac12\left\{
0.30h_0(x)+\frac{0.70}{d}
\sum_{j=1}^d
\bigl(2\mathbf 1\{a_j=2\}-1\bigr)
h_{1+((j-1)\bmod 3)}(x)
\right\}.
\end{align*}
This construction satisfies Assumptions~\ref{ass:eta_ANOVA} and~\ref{ass:A2} with $q=1$: the regression function contains only main effects of the sensitive attributes, and $\mathbb P(Y=1\mid A=a)=1/2$, so the density of $X\mid(Y=1,A=a)$ equals $\eta_a(x)$ on $[-1,1]$.

Figure~\ref{fig:sim_estimation} uses the training and calibration samples and varies $K$ over $\{8,16,32,64,128,256\}$. Classification excess risk is evaluated relative to the unconstrained Bayes rule by numerical integration over a fine covariate grid of $2{,}001$ points, using the exact group probabilities. TPR estimation error is measured by the maximum absolute error across all groups and $161$ thresholds, with population TPRs approximated on a finer covariate grid of $4{,}001$ points. For the effective sample size comparison, we first take the median across groups within each repetition and then average across repetitions.

For Figure~\ref{fig:sim_groups}, we set $\alpha=0.10$ and approximate the fair Bayes classifier $f_\alpha^*$ using the true regression functions and exact group probabilities, with population risks evaluated by numerical integration and the optimal $s$ selected over a fine grid. Figure~\ref{fig:sim_frontier} uses $K\in\{16,32,64\}$ and $\alpha\in\{0,0.01,\ldots,0.50\}$. For each repetition, we cyclically assign the three samples to training, calibration, and selection, and average the test results over the three assignments when all succeed. Samples and fitted scores are reused across $\alpha$. The displayed curves retain nondominated points in mean test error and mean test unfairness separately for each method.

Figure~\ref{fig:sim_misspecification} uses $K=16$ and $\alpha=0.20$. To introduce departures from the order-$1$ structure, we independently draw four coefficients $\zeta_{a,0},\ldots,\zeta_{a,3}\sim N(0,1)$ for each group and define
\begin{align*}
\eta_{a,1}(x)
&=\frac12+\frac{c}{2}\sum_{\ell=0}^{3}\zeta_{a,\ell}h_\ell(x),\qquad
\eta_{a,\lambda}(x)
=(1-\lambda)\eta_{a,0}(x)+\lambda\eta_{a,1}(x),
\end{align*}
where $\eta_{a,0}$ is the baseline regression function and $h_0,\ldots,h_3$ are the basis functions defined above. The coefficients are held fixed throughout the experiment, and $c\approx0.233$ scales the alternative function to keep its probabilities within $[10^{-4},1-10^{-4}]$ on a $4{,}001$-point grid in $[-1,1]$. The independently generated group coefficients do not have the additive structure of the baseline, so $\lambda>0$ introduces higher-order group interactions. Moreover, the basis functions integrate to zero, so $\mathbb P(Y=1\mid A=a)=1/2$ and the positive-class conditional density equals $\eta_{a,\lambda}(x)$. Thus, both Assumptions~\ref{ass:eta_ANOVA} and~\ref{ass:A2} with $q=1$ are violated. We use $\lambda\in\{0,0.10,0.20,0.30,0.40,0.50,0.75,1\}$, retaining the same attributes, covariates, and uniform random variables for label generation across $\lambda$ within each repetition. The fair oracle is recomputed for each $\lambda$.

Figure~\ref{fig:sim_zero_positive} uses $K\in\{4,8,16,32,64,128,256\}$, with training, calibration, and selection samples of $5{,}000$ observations each and an independent test sample of $200{,}000$. Panel (a) reports success rates at $\alpha=0.10$ using estimated scores: a repetition is successful when the complete procedure returns finite test error and unfairness. Panel (b) uses the true scores $\eta_a(x)$ to compare synthetic TPR estimation errors between groups with and without positive calibration observations. For each group, we compute the maximum absolute TPR estimation error over $81$ thresholds, then average these errors separately over groups with and without positive calibration observations. Population TPRs are approximated by numerical integration on $4{,}001$ equally spaced points in $[-1,1]$; a repetition contributes no error value for a category containing no groups. Panel (c) reports the average number of groups without positive calibration observations over the $100$ repetitions.

In the simulations, regression functions are estimated by local linear smoothing with the Epanechnikov kernel on $101$ equally spaced points, followed by clipping to $[0,1]$. Scores between adjacent grid points are obtained by linear interpolation. MIB estimation uses $q=1$ and the common bandwidth
\begin{align*}
\min\left\{
1.20,\;
\max\left[
0.08,\;
1.20\left\{
\frac{\log(n_{\mathrm{tr}}K)}
{\max\{\operatorname{median}_a n_{\mathrm{eff}}^\eta(a),\,2\}}
\right\}^{1/5}
\right]
\right\}.
\end{align*}
The exponent $1/5$ follows the bandwidth rate in Algorithm~\ref{alg:eta} with $\beta=2$ and $p=1$. In the implementation, we use the median effective sample size to obtain a common bandwidth across groups. The multiplier and bounds are fixed numerical choices, rather than quantities specified by the theory. Separate group estimation uses the same formula with the effective sample size replaced by the group training count. LinearPost (MIB Score) solves its linear program using SciPy.

\subsection{HMDA Data Processing and Implementation}\label{app:realdata-detail}

Section~\ref{sec:realdata} describes the sample, outcome, and predictors. The successive binary sensitive attributes are applicant sex, Hispanic ethnicity, White versus non-White race, co-applicant presence, the recorded age-above-$62$ indicator, and tract minority population percentage at most $50\%$ versus above $50\%$. Thus, the first $d$ attributes define $K=2^d$ groups. Records with missing required attributes are removed; the preprocessing also requires the auxiliary age and tract-income indicators to be observed.

We use B-spline regression because, unlike local polynomial regression, which requires a separate weighted regression at each evaluation point, it estimates the coefficient functions in a single global fit. This is particularly useful when evaluating the fitted scores on a large test sample and when applying Algorithm~\ref{alg:syntpr} to positive calibration observations from other groups.

For each predictor, we construct linear B-splines with knots at its empirical minimum, one-third quantile, two-thirds quantile, and maximum in the training sample. We use constant extrapolation outside the training range. Let $B_j(x_j)\in\mathbb R^4$ denote the four basis functions for predictor $j$. We use the tensor-product basis
\begin{align*}
B(x)=B_1(x_1)\otimes B_2(x_2)\otimes B_3(x_3)\otimes B_4(x_4)\in\mathbb R^M,\qquad M=4^4=256.
\end{align*}
The basis functions satisfy $B_m(x)\geq 0$ and $\sum_{m=1}^M B_m(x)=1$. The tensor-product basis allows the regression function to depend jointly on all four predictors.

To estimate the conditional class probabilities jointly across groups, we model each coefficient function in Assumption~\ref{ass:eta_ANOVA} using the spline basis. For convenience, we use the group feature vector $\widetilde x_a^{(1)}=(1,z_1(a_1),\ldots,z_d(a_d))^\top$, where $z_j(a_j)=2\mathbf{1}\{a_j=2\}-1$. This is a linear reparameterization of $x_a^{(1)}$ for binary sensitive attributes. The resulting regression model is
\begin{align*}
\eta_{a,\Theta}(x)=\widetilde x_a^{(1)\top}\Theta B(x),\qquad \Theta\in\mathbb R^{(d+1)\times M}.
\end{align*}
Since the spline basis functions are nonnegative and sum to one, we can ensure that the predicted probabilities lie in $[0,1]$ by imposing the following constraints on the coefficients:
\begin{align*}
0\leq\widetilde x_a^{(1)\top}\Theta_{\cdot m}\leq1,\qquad a\in\mathcal A,\quad m=1,\ldots,M.
\end{align*}
Let $\theta_{jm}$ denote the entry in row $j$ and column $m$ of $\Theta$, with rows indexed by $j=0,\ldots,d$. Since all sensitive attributes are binary, the above constraints are equivalent to
\begin{align*}
\left|\theta_{0m}-\frac12\right|+\sum_{j=1}^d|\theta_{jm}|\leq\frac12,\qquad m=1,\ldots,M.
\end{align*}
Let $\mathcal C$ denote the set of coefficient matrices satisfying these constraints. We estimate $\Theta$ by solving
\begin{align*}
\widehat\Theta=\underset{\Theta\in\mathcal C}{\argmin}\left\{\frac{1}{2n^{\mathrm{tr}}}\sum_{i\in\mathcal D_{\mathrm{tr}}}\left[Y_i-\widetilde x_{A_i}^{(1)\top}\Theta B(X_i)\right]^2+\frac{\lambda}{2}\|\Theta\|_F^2\right\}.
\end{align*}
We use $\lambda=10^{-4}$ and set $\widehat\eta_a(x)=\widetilde x_a^{(1)\top}\widehat\Theta B(x)$ for each $a\in\mathcal A$.

For PerGroup, we use the same spline basis but fit a separate regression model within each intersectional group. For a group $a$ with both response classes in the training sample, we solve
\begin{align*}
\widehat\theta_a=\underset{\theta\in[0,1]^M}{\argmin}\left\{\frac{1}{2n_a^{\mathrm{tr}}}\sum_{\substack{i\in\mathcal D_{\mathrm{tr}}\\A_i=a}}\left[Y_i-\theta^\top B(X_i)\right]^2+\frac{\lambda}{2}\|\theta\|_2^2\right\}.
\end{align*}
We use the same penalty parameter $\lambda=10^{-4}$ and set $\widehat\eta_a(x)=\widehat\theta_a^\top B(x)$. If all training responses in a nonempty group belong to the same class, we use the smoothed sample proportion $(\sum_{i\in\mathcal D_{\mathrm{tr}}:A_i=a}Y_i+0.5)/(n_a^{\mathrm{tr}}+1)$ as a constant probability estimate. If any group has no training observations, PerGroup cannot be fitted for all groups.

We solve both constrained least-squares problems using accelerated projected gradient descent with adaptive restart. The step size is determined using an estimate of the largest eigenvalue of the Hessian. We stop when the coefficient change satisfies a relative tolerance of $10^{-10}$ or the number of iterations reaches $20{,}000$.

With the split described in Section~\ref{sec:realdata}, each non-test sample contains $17{,}431$ observations. Figure~\ref{fig:hmda_neff} uses $K=64$ and reports the group-specific positive calibration counts and effective sample sizes averaged across repetitions and sample assignments, excluding undefined effective sample sizes from the corresponding averages. Figures~\ref{fig:hmda_accuracy}--\ref{fig:hmda_success} use $K\in\{2,4,8,16,32,64\}$ and $\alpha=0.015$.

The $100$ random partitions are stratified by $Y$ whenever possible. Within each repetition, we use the same data partition for all values of $K$. Within each partition, we keep the test sample fixed and cyclically assign the three remaining samples to training, calibration, and selection. Preprocessing, score estimation, and classifier construction are repeated for each assignment. For each method, we average the results over the three assignments only when all three succeed.

Figure~\ref{fig:hmda_frontier} uses $K=8$ and $61$ equally spaced values of $\alpha$ in $[0,0.15]$. Within each repetition, we first average the selection error and test performance over the three sample assignments at each tolerance. For a given $\alpha$, we select the candidate with the smallest average selection error among those successfully constructed at tolerances no greater than $\alpha$. We then average the test error and unfairness over successful repetitions.

For each method, we retain only the points for which no other point has both lower or equal mean test error and lower or equal mean test unfairness, with at least one strict inequality (Pareto Optimal). Unconstrained is shown separately. For LinearPost (MIB Score), the selection observations are also used to fit the linear program. No method uses the test sample for fitting or selection. Fairness is evaluated on the test sample by the Range Equity of Opportunity unfairness in Definition~\ref{def:range_eoo}.
A repetition is successful for a given method if all three sample assignments return classifiers with finite evaluation metrics. In particular, if any group has no positive test observations, its TPR cannot be evaluated and the repetition is unsuccessful. Classification and fairness summaries are reported only when the success rate is at least $80\%$ and are conditional on success. This reporting restriction does not apply to the estimation summaries in Figures~\ref{fig:sim_estimation} and~\ref{fig:sim_zero_positive}, which use all the available estimates.

Where shown, uncertainty intervals are pointwise $95\%$ percentile bootstrap intervals based on $2{,}000$ resamples of the repetition-level summaries. When cyclic sample assignments are used, their results are averaged before bootstrapping rather than treated as independent repetitions. Since unsuccessful repetitions are excluded separately for each method, the corresponding means can be based on different subsets of repetitions and should be interpreted together with the success rates. For HMDA, the confidence intervals describe variation across random partitions of the observed dataset.

\section{Technical Conditions and Proofs}\label{app:proofs}
\subsection{Regularity Conditions for Tensor-Pooled Local-Polynomial Estimation}
\label{app:regularity}

(i) The conditional distributions of $X$ given $A=b$, for $b\in\mathcal{D}_{\eta}$, have a common compact support $\mathcal{X}\subset\mathbb{R}^p$. Moreover, there exist constants $c_{\mathcal{X}}\in(0,1]$ and $r_{\mathcal{X}}>0$ such that
\begin{align*}
\operatorname{Leb}\{\mathcal{X}\cap B(x,r)\}\geq c_{\mathcal{X}}\operatorname{Leb}\{B(x,r)\}
\end{align*}
for every $x\in\mathcal{X}$ and $0<r\leq r_{\mathcal{X}}$, where $B(x,r)$ denotes the closed Euclidean ball centered at $x$ with radius $r$, and $\operatorname{Leb}$ denotes Lebesgue measure.

\noindent(ii) For every $b\in\mathcal{D}_{\eta}$, the conditional distribution of $X\mid A=b$ admits a density on $\mathcal{X}$ that is uniformly bounded above and away from zero.

\noindent(iii) The kernel $\mathcal{K}$ is bounded, Lipschitz continuous, supported on the unit Euclidean ball, and bounded away from zero on a neighborhood of the origin.

\noindent(iv) Conditional on the training group labels and for a fixed confidence level $\delta_\eta\in(0,1)$, the bandwidths in Algorithm~\ref{alg:eta} are fixed. For a sufficiently large constant $C>0$ depending only on the fixed regularity parameters, the training design satisfies
\begin{align*}
\left(\min_{b\in\mathcal D_\eta}n_{\mathrm{eff}}^\eta(b)\right)\left(\min_{a\in\mathcal A}h_a\right)^p\ge C\Lambda_\eta(\delta_\eta).
\end{align*}

\noindent(v) The bandwidths satisfy $\max_{a\in\mathcal A}h_a\le\min\{1,r_{\mathcal X}\}$.

\subsection{\texorpdfstring{Proof of Theorem~\ref{thm:eta_error}}{Proof of Theorem 1}}\label{proof:lemma1}
\begin{proof}[Proof of Theorem~\ref{thm:eta_error}]
Condition on the observed group labels in $\mathcal{D}_{\mathrm{tr}}$, so that the group counts and $M_{\eta,q}$ are fixed. Fix $a\in\mathcal{A}$ and $x\in\mathcal{X}$. Define, only within this proof,
\begin{align*}
Z_i(a,x)=x_{A_i}^{(q)}\otimes\phi_{r_\beta}\left(\frac{X_i-x}{h_a}\right)
\end{align*}
and
\begin{align*}
\Gamma_a(x)=\sum_{i\in\mathcal{D}_{\mathrm{tr}}}\mathcal{K}\left(\frac{X_i-x}{h_a}\right)Z_i(a,x)Z_i(a,x)^\top.
\end{align*}
For an observation with $A_i=b$, conditioning on the full vector of training labels gives
\begin{align*}
&\mathbb E\left[\mathcal K\left(\frac{X_i-x}{h_a}\right)Z_i(a,x)Z_i(a,x)^\top\ \middle|\ \{A_j\}\right]\\ &\quad=x_b^{(q)}x_b^{(q)\top}\otimes\mathbb E\left[\mathcal K\left(\frac{X_i-x}{h_a}\right)\phi_{r_\beta}\left(\frac{X_i-x}{h_a}\right)\phi_{r_\beta}\left(\frac{X_i-x}{h_a}\right)^\top\ \middle|\ \{A_j\}\right].
\end{align*}
If $f_b$ denotes the conditional density of $X\mid A=b$, then make the change of variables by $v=\frac{X_i-x}{h_a}$ and the second factor equals
\begin{align*}
h_a^p\int_{\{v:x+h_av\in\mathcal X\}}K(v)\phi_{r_\beta}(v)\phi_{r_\beta}(v)^\top f_b(x+h_av)\,dv.
\end{align*}

Now we need to prove that, for every vector $u$ satisfying $\|u\|_2=1$,
\begin{align*}
c h_a^p\leq h_a^p\int_{\{v:x+h_av\in\mathcal{X}\}}K(v)\{u^\top\phi_{r_\beta}(v)\}^2f_b(x+h_av)\,dv\leq C h_a^p.
\end{align*}
We first establish the upper bound. By the Cauchy--Schwarz inequality,
\begin{align*}
|u^\top\phi_{r_\beta}(v)|^2\leq\|u\|_2^2\|\phi_{r_\beta}(v)\|_2^2=\|\phi_{r_\beta}(v)\|_2^2.
\end{align*}
Since the kernel is supported on the unit ball, the polynomial feature vector $\phi_{r_\beta}(v)$ is uniformly bounded over this compact region. Moreover, both the kernel $K$ and the density $f_b$ are uniformly bounded. Hence, the integral is bounded above by a constant uniformly in the relevant arguments, and multiplication by $h_a^p$ yields the desired upper bound.

Fix $0<\rho\le1$ so that $\inf_{v\in B(0,\rho)}\mathcal K(v)>0$ by (iii) and the nonnegativity of the kernel in Algorithm~\ref{alg:eta}. We establish a uniform lower bound for every unit vector $u\in\mathbb R^{m_\beta}$ and every measurable set $E$ satisfying
\begin{align*}
\|u\|_2=1,\qquad E\subseteq B(0,\rho),\qquad \operatorname{Leb}(E)\geq c_{\mathcal{X}}\operatorname{Leb}(B(0,\rho)),
\end{align*}
there exists a common constant $c>0$ such that
\begin{align*}
\int_E\{u^\top\phi_{r_\beta}(v)\}^2\,dv\geq c,
\end{align*}
where $c$ must be uniform over both $u$ and $E$. First, suppose, to the contrary, that no such uniform lower bound exists. Then, for every positive integer $j$, there exist a unit vector $u_j$ and a measurable set $E_j$ satisfying the preceding volume condition such that
\begin{align}\label{eq:lem1_0.1}
0\leq\int_{E_j}\{u_j^\top\phi_{r_\beta}(v)\}^2\,dv<\frac{1}{j}.
\end{align}
In particular, these integrals converge to $0$.

Since $\{u_j\}$ consists of unit vectors in a finite-dimensional space, compactness of the unit sphere allows us to extract a subsequence, still indexed by $j$, such that
\begin{align*}
u_j\longrightarrow u_*,\qquad \|u_*\|_2=1.
\end{align*}
On the fixed ball $B(0,\rho)$, the polynomial feature vector $\phi_{r_\beta}(v)$ is uniformly bounded. Hence, by the Cauchy--Schwarz inequality,
\begin{align}\label{eq:lem1_0.2}
\sup_{v\in B(0,\rho)}\left|(u_j-u_*)^\top\phi_{r_\beta}(v)\right|\leq\|u_j-u_*\|_2\sup_{v\in B(0,\rho)}\|\phi_{r_\beta}(v)\|_2\longrightarrow 0.
\end{align}
We know that
\begin{align*}
u_*^\top\phi_{r_\beta}(v)=u_j^\top\phi_{r_\beta}(v)+(u_*-u_j)^\top\phi_{r_\beta}(v).
\end{align*}
Using $(a+b)^2\leq 2a^2+2b^2$, \eqref{eq:lem1_0.1} and \eqref{eq:lem1_0.2}, we obtain
\begin{align*}
\int_{E_j}\{u_*^\top\phi_{r_\beta}(v)\}^2\,dv\leq 2\int_{E_j}\{u_j^\top\phi_{r_\beta}(v)\}^2\,dv+2\operatorname{Leb}(B(0,\rho))\sup_{v\in B(0,\rho)}\left|(u_*-u_j)^\top\phi_{r_\beta}(v)\right|^2\longrightarrow 0.
\end{align*}
We now use the elementary fact that the zero set of a nonzero polynomial has Lebesgue measure zero. In one dimension, this follows from the fact that a nonzero polynomial has only finitely many roots; in higher dimensions, the result follows by induction on the dimension together with Fubini's theorem. Since $\|u_*\|_2=1$, the function $u_*^\top\phi_{r_\beta}$ is a nonzero polynomial, and hence its zero set has Lebesgue measure zero. By continuity from above of Lebesgue measure and the finite volume of $B(0,\rho)$,
\begin{align*}
\lim_{t\downarrow 0}\operatorname{Leb}\left\{v\in B(0,\rho):\left|u_*^\top\phi_{r_\beta}(v)\right|\leq t\right\}=\operatorname{Leb}\left\{v\in B(0,\rho):u_*^\top\phi_{r_\beta}(v)=0\right\}=0.
\end{align*}
Therefore, there exists a fixed $t>0$, independent of $j$, such that
\begin{align*}
\operatorname{Leb}\left\{v\in B(0,\rho):\left|u_*^\top\phi_{r_\beta}(v)\right|\leq t\right\}<\frac{c_{\mathcal{X}}}{2}\operatorname{Leb}(B(0,\rho)).
\end{align*}
On the other hand, each $E_j$ satisfies
\begin{align*}
\operatorname{Leb}(E_j)\geq c_{\mathcal{X}}\operatorname{Leb}(B(0,\rho)),
\end{align*}
whereas the subset of $B(0,\rho)$ on which $\left|u_*^\top\phi_{r_\beta}(v)\right|\leq t$ has Lebesgue measure strictly less than one half of this lower bound. Consequently, each $E_j$ contains a subset of Lebesgue measure at least $\frac{c_{\mathcal{X}}}{2}\operatorname{Leb}(B(0,\rho))$ on which $\left|u_*^\top\phi_{r_\beta}(v)\right|>t$. It follows that
\begin{align*}
\int_{E_j}\{u_*^\top\phi_{r_\beta}(v)\}^2\,dv\geq t^2\frac{c_{\mathcal{X}}}{2}\operatorname{Leb}(B(0,\rho))>0.
\end{align*}
The right-hand side is a strictly positive constant independent of $j$, contradicting the preceding conclusion that the integral converges to zero. Therefore, we proved the lower bound.

Apply the preceding polynomial bound to $E=\{v\in B(0,\rho):x+h_av\in\mathcal X\}$. Since $\rho h_a\le r_{\mathcal X}$ by (v), condition (i) gives
\begin{align*}
\operatorname{Leb}(E)&=h_a^{-p}\operatorname{Leb}\{\mathcal X\cap B(x,\rho h_a)\}\ge c_{\mathcal X}h_a^{-p}\operatorname{Leb}\{B(x,\rho h_a)\}=c_{\mathcal X}\operatorname{Leb}\{B(0,\rho)\}.
\end{align*}
On $E$, the kernel and the density are bounded below by positive constants almost everywhere. The integral over $E$ therefore gives a lower bound of $ch_a^p$ for the conditional quadratic form in every unit direction. Together with the upper bound, this places the conditional polynomial moment matrix between $ch_a^p I_{m_\beta}$ and $Ch_a^p I_{m_\beta}$. Taking its Kronecker product with $x_b^{(q)}x_b^{(q)\top}\succeq0$ preserves both inequalities. Summing over the training observations gives
\begin{align}\label{eq:lem1_0.3}
c h_a^p\left(M_{\eta,q}\otimes I_{m_\beta}\right)\preceq \mathbb{E}\left[\Gamma_a(x)\mid\{A_i\}\right]\preceq C h_a^p\left(M_{\eta,q}\otimes I_{m_\beta}\right)
\end{align}
uniformly over $a\in\mathcal A$ and $x\in\mathcal X$.

For this proof, write $\underline{n}_{\mathrm{eff}}^\eta=\min_{b\in\mathcal D_\eta}n_{\mathrm{eff}}^\eta(b)$ and $v_b=M_{\eta,q}^{-1/2}x_b^{(q)}$ for $b\in\mathcal A$. The definition of $M_{\eta,q}$ and the full-rank assumption give
\begin{align*}
\sum_{i\in\mathcal D_{\mathrm{tr}}}v_{A_i}v_{A_i}^{\top}&=M_{\eta,q}^{-1/2}M_{\eta,q}M_{\eta,q}^{-1/2}=I_{p_q},\qquad \|v_b\|_2^2=\frac{1}{n_{\mathrm{eff}}^\eta(b)},\\ \max_{i\in\mathcal D_{\mathrm{tr}}}\|v_{A_i}\|_2^2&=\frac{1}{\underline{n}_{\mathrm{eff}}^\eta},\qquad p_q=\sum_{i\in\mathcal D_{\mathrm{tr}}}\|v_{A_i}\|_2^2\le\frac{n^{\mathrm{tr}}}{\underline{n}_{\mathrm{eff}}^\eta}.
\end{align*}
The last inequality follows by taking traces in $\sum_i v_{A_i}v_{A_i}^\top=I_{p_q}$ and using $\|v_{A_i}\|_2^2\le1/\underline{n}_{\mathrm{eff}}^\eta$. To apply matrix concentration in these coordinates, set
\begin{gather*}
\widetilde Z_i=(M_{\eta,q}^{-1/2}\otimes I_{m_\beta})Z_i(a,x)=v_{A_i}\otimes\phi_{r_\beta}\!\left(\frac{X_i-x}{h_a}\right),\\ \widetilde\Gamma_a(x)=(M_{\eta,q}^{-1/2}\otimes I_{m_\beta})\Gamma_a(x)(M_{\eta,q}^{-1/2}\otimes I_{m_\beta}).
\end{gather*}
Conditional on the training labels, the standardizing matrix is fixed. This congruence sends $M_{\eta,q}\otimes I_{m_\beta}$ to $I_{p_qm_\beta}$. Applying it to Equation~\eqref{eq:lem1_0.3} therefore gives constants $c_0,C_0>0$ such that
\begin{align*}
c_0h_a^p I_{p_qm_\beta}\preceq\mathbb E[\widetilde\Gamma_a(x)\mid\{A_i\}]\preceq C_0h_a^p I_{p_qm_\beta}.
\end{align*}
Write $k_i=\mathcal K((X_i-x)/h_a)$ and $B_i=k_i\widetilde Z_i\widetilde Z_i^\top$, so that $\widetilde\Gamma_a(x)=\sum_i B_i$. The kernel is nonnegative. On its support the polynomial basis is bounded, and hence
\begin{gather*}
u^\top B_i u=k_i(\widetilde Z_i^\top u)^2\ge0,\qquad\|B_i\|_{\mathrm{op}}=k_i\|\widetilde Z_i\|_2^2\le C\|v_{A_i}\|_2^2\le C/\underline{n}_{\mathrm{eff}}^\eta,\\ B_i^2=k_i^2\widetilde Z_i\widetilde Z_i^\top\widetilde Z_i\widetilde Z_i^\top=k_i\|\widetilde Z_i\|_2^2B_i\preceq (C/\underline{n}_{\mathrm{eff}}^\eta)B_i.
\end{gather*}
Conditionally on the labels, the summands are independent, and the centered summands have operator norm at most $2C/\underline{n}_{\mathrm{eff}}^\eta$. Their conditional variance satisfies
\begin{align*}
\mathbb E[(B_i-\mathbb E[B_i\mid\{A_i\}])^2\mid\{A_i\}]&=\mathbb E[B_i^2\mid\{A_i\}]-(\mathbb E[B_i\mid\{A_i\}])^2\\ &\preceq \mathbb E[B_i^2\mid\{A_i\}]\preceq (C/\underline{n}_{\mathrm{eff}}^\eta)\mathbb E[B_i\mid\{A_i\}],
\end{align*}
\begin{align*}
\left\|\sum_i\mathbb E[(B_i-\mathbb E[B_i\mid\{A_i\}])^2\mid\{A_i\}]\right\|_{\mathrm{op}}&\le \frac{C}{\underline{n}_{\mathrm{eff}}^\eta}\left\|\mathbb E[\widetilde\Gamma_a(x)\mid\{A_i\}]\right\|_{\mathrm{op}}\le\frac{C h_a^p}{\underline{n}_{\mathrm{eff}}^\eta}.
\end{align*}
Apply the one-sided matrix Bernstein inequality to the centered sum and to its negative, conditionally on the labels. Its dimension is $p_qm_\beta$. Substituting the bounds $2C/\underline{n}_{\mathrm{eff}}^\eta$ for each centered summand and $Ch_a^p/\underline{n}_{\mathrm{eff}}^\eta$ for the total variance gives, for $t>0$,
\begin{align*}
\mathbb P\!\left(\left.\|\widetilde\Gamma_a(x)-\mathbb E[\widetilde\Gamma_a(x)\mid\{A_i\}]\|_{\mathrm{op}}>t\,\right|\,\{A_i\}\right)\le 2p_qm_\beta\exp\!\left\{-\frac{\underline{n}_{\mathrm{eff}}^\eta t^2}{C(h_a^p+t)}\right\}.
\end{align*}
For $t=c_0h_a^p/4$, we have $t^2/(h_a^p+t)=c_0^2h_a^p/\{16(1+c_0/4)\}$. With this threshold the grid extension may contribute another $c_0h_a^p/4$ while preserving half of the population lower bound. Thus
\begin{align}\label{eq:lem1_0.4}
\mathbb P\!\left(\left.\|\widetilde\Gamma_a(x)-\mathbb E[\widetilde\Gamma_a(x)\mid\{A_i\}]\|_{\mathrm{op}}>c_0h_a^p/4\,\right|\,\{A_i\}\right)\le 2p_qm_\beta\exp(-c_1 \underline{n}_{\mathrm{eff}}^\eta h_a^p).
\end{align}
Condition (iv), the trace bound $\underline{n}_{\mathrm{eff}}^\eta\le n^{\mathrm{tr}}/p_q$, and $\Lambda_\eta(\delta_\eta)\ge p\log(e n^{\mathrm{tr}})\ge1$ give
\begin{align*}
\min_{a\in\mathcal A}h_a^p\ge\frac{C\Lambda_\eta(\delta_\eta)}{\underline{n}_{\mathrm{eff}}^\eta}\ge\frac{Cp_q\Lambda_\eta(\delta_\eta)}{n^{\mathrm{tr}}}\ge\frac{c}{n^{\mathrm{tr}}}.
\end{align*}
Conditional on the labels, choose $\mathcal N\subset\mathcal X$ to be a maximal separated set at the radius on the right-hand side of Equation~\eqref{eq:lem1_grid_construction}. Maximality ensures that each $x\in\mathcal X$ has a point $x'\in\mathcal N$ satisfying
\begin{align}\label{eq:lem1_grid_construction}
\|x-x'\|_2\leq c\frac{(\min_b h_b)^{p+1}}{n^{\mathrm{tr}}}.
\end{align}
The open balls centered at these net points with half the separation radius are disjoint and lie in a fixed bounded ball. Comparing their volumes gives
\begin{align*}
|\mathcal{N}|\leq\left[\frac{Cn^{\mathrm{tr}}}{(\min_b h_b)^{p+1}}\right]^p.
\end{align*}
Taking logarithms and using the bandwidth lower bound just established gives
\begin{align}\label{eq:lem1_0.5}
\log|\mathcal{N}|\leq p\log\left[Cn^{\mathrm{tr}}(Cn^{\mathrm{tr}})^{(p+1)/p}\right]\leq Cp+(2p+1)\log n^{\mathrm{tr}}\leq Cp\log(en^{\mathrm{tr}}).
\end{align}
The kernel $K$ is itself Lipschitz. Each component of $\phi_{r_\beta}$ is a polynomial, and hence both the function and its first-order derivatives are uniformly bounded on the unit ball. Since the line segment connecting $v$ and $v'$ remains in the unit ball, the mean value theorem implies
\begin{align*}
\|\phi_{r_\beta}(v)-\phi_{r_\beta}(v')\|_2\leq C\|v-v'\|_2, \quad \|\phi_{r_\beta}(v)\|_2\leq C.
\end{align*}
When both $v$ and $v'$ lie in the unit ball,
\begin{align*}
K(v)\phi_{r_\beta}(v)\phi_{r_\beta}(v)^\top&-K(v')\phi_{r_\beta}(v')\phi_{r_\beta}(v')^\top
=[K(v)-K(v')]\phi_{r_\beta}(v)\phi_{r_\beta}(v)^\top\\&+K(v')[\phi_{r_\beta}(v)-\phi_{r_\beta}(v')]\phi_{r_\beta}(v)^\top+K(v')\phi_{r_\beta}(v')[\phi_{r_\beta}(v)-\phi_{r_\beta}(v')]^\top.
\end{align*}
Using the Lipschitz continuity of $K$ and $\phi_{r_\beta}$ together with their uniform boundedness on the unit ball, we obtain
\begin{align*}
\left\|K(v)\phi_{r_\beta}(v)\phi_{r_\beta}(v)^\top-K(v')\phi_{r_\beta}(v')\phi_{r_\beta}(v')^\top\right\|_{\mathrm{op}}\leq C\|v-v'\|_2.
\end{align*}
Now suppose that $v$ lies inside the unit ball whereas $v'$ lies outside it. Since $K(v')=0$ by the support condition on the kernel, the second kernel-weighted outer product vanishes. Therefore,
\begin{align*}
\left\|K(v)\phi_{r_\beta}(v)\phi_{r_\beta}(v)^\top-K(v')\phi_{r_\beta}(v')\phi_{r_\beta}(v')^\top\right\|_{\mathrm{op}}&=|K(v)|\|\phi_{r_\beta}(v)\|_2^2\\&=|K(v)-K(v')|\|\phi_{r_\beta}(v)\|_2^2\leq C\|v-v'\|_2.
\end{align*}

When both points lie outside the unit ball, both kernel-weighted products vanish. At the two arguments $(X_i-x)/h_a$ and $(X_i-x')/h_a$, the preceding Lipschitz bound places the difference of the polynomial outer products weighted by the kernel between $-C\|x-x'\|_2 I_{m_\beta}/h_a$ and $C\|x-x'\|_2 I_{m_\beta}/h_a$. Taking the Kronecker product with $v_{A_i}v_{A_i}^\top\succeq0$ preserves the order. Summing gives
\begin{align*}
-\frac{C\|x-x'\|_2}{h_a}\left[\left(\sum_i v_{A_i}v_{A_i}^\top\right)\otimes I_{m_\beta}\right] &\preceq \widetilde\Gamma_a(x)-\widetilde\Gamma_a(x')\\ &\preceq \frac{C\|x-x'\|_2}{h_a}\left[\left(\sum_i v_{A_i}v_{A_i}^\top\right)\otimes I_{m_\beta}\right].
\end{align*}
The matrix in brackets is $I_{p_qm_\beta}$. Bounding the quadratic form in every unit direction yields
\begin{align}\label{eq:lem1_0.51}
\|\widetilde\Gamma_a(x)-\widetilde\Gamma_a(x')\|_{\mathrm{op}}\le C\frac{\|x-x'\|_2}{h_a}.
\end{align}
Conditional expectation satisfies the same bound by Jensen's inequality. For a nearest net point $x'$, the triangle inequality and Equation~\eqref{eq:lem1_grid_construction} give
\begin{align*}
\|\widetilde\Gamma_a(x)-\mathbb E[\widetilde\Gamma_a(x)\mid\{A_i\}]\|_{\mathrm{op}}&\le \|\widetilde\Gamma_a(x')-\mathbb E[\widetilde\Gamma_a(x')\mid\{A_i\}]\|_{\mathrm{op}}+2C\|x-x'\|_2/h_a\\ &\le \|\widetilde\Gamma_a(x')-\mathbb E[\widetilde\Gamma_a(x')\mid\{A_i\}]\|_{\mathrm{op}}+c_0h_a^p/4.
\end{align*}
Here the net constant is chosen sufficiently small, since $(\min_b h_b)^{p+1}/(n^{\mathrm{tr}}h_a)\le h_a^p$. The union bound in Equation~\eqref{eq:lem1_0.4} over all $K|\mathcal N|$ group--net pairs has failure probability at most
\begin{align*}
2Kp_qm_\beta|\mathcal N|\exp\{-c_1 \underline{n}_{\mathrm{eff}}^\eta\min_{a\in\mathcal A}h_a^p\}.
\end{align*}
To ensure that this probability is at most $\delta_\eta/2$, it suffices, after taking logarithms and rearranging, that
\begin{align}\label{eq:lem1_0.6}
c_1 \underline{n}_{\mathrm{eff}}^\eta\min_{a\in\mathcal A}h_a^p\ge\log|\mathcal N|+\log\frac{4Kp_qm_\beta}{\delta_\eta}.
\end{align}
by \eqref{eq:lem1_0.5}, the right-hand side of \eqref{eq:lem1_0.6} satisfies
\begin{align*}
\log|\mathcal{N}|+\log\frac{4Kp_qm_\beta}{\delta_\eta}\leq Cp\log(en^{\mathrm{tr}})+\log\frac{4Kp_qm_\beta}{\delta_\eta} \leq C\Lambda_\eta(\delta_\eta).
\end{align*}
Thus (iv) ensures that Equation~\eqref{eq:lem1_0.6} holds. Except on a conditional event of probability at most $\delta_\eta/2$, the net-point error and its extension together are at most $c_0h_a^p/2$, simultaneously for all $a,x$. Combining this bound with the conditional expectation bounds gives
\begin{align*}
(c_0/2)h_a^p I_{p_qm_\beta}\preceq \widetilde\Gamma_a(x)\preceq (C_0+c_0/2)h_a^p I_{p_qm_\beta}.
\end{align*}
Congruence by $M_{\eta,q}^{1/2}\otimes I_{m_\beta}$ now yields
\begin{align}\label{eq:lem1_1}
c h_a^p\left(M_{\eta,q}\otimes I_{m_\beta}\right)\preceq \Gamma_a(x)\preceq C h_a^p\left(M_{\eta,q}\otimes I_{m_\beta}\right)
\end{align}
simultaneously for every $a$ and $x$. In particular, $\Gamma_a(x)$ is invertible on this event, and Equation~\eqref{eq:lem1_1} gives
\begin{align*}
\Gamma_a(x)^{-1}\preceq \frac{C}{h_a^p}\left(M_{\eta,q}^{-1}\otimes I_{m_\beta}\right).
\end{align*}
At the origin, only the constant component of the polynomial basis is nonzero, so $\|\phi_{r_\beta}(0)\|_2^2=1$. Evaluating the preceding inverse-matrix bound at $x_a^{(q)}\otimes\phi_{r_\beta}(0)$ and using the definition of $n_{\mathrm{eff}}^\eta(a)$ gives
\begin{align}\label{eq:lem1_2}
\left(x_a^{(q)}\otimes\phi_{r_\beta}(0)\right)^\top\Gamma_a(x)^{-1}\left(x_a^{(q)}\otimes\phi_{r_\beta}(0)\right)\leq\frac{C}{h_a^p}\left(x_a^{(q)\top}M_{\eta,q}^{-1}x_a^{(q)}\right)\|\phi_{r_\beta}(0)\|_2^2=\frac{C}{n_{\mathrm{eff}}^\eta(a)h_a^p}.
\end{align}
To minimize $\sum_i K\left(\frac{X_i-x}{h_a}\right)\left[Y_i-x_{A_i}^{(q)\top}\Theta\phi_{r_\beta}\left(\frac{X_i-x}{h_a}\right)\right]^2$, we flatten the $\Theta$ in the following way:
\begin{align*}
x_{A_i}^{(q)\top}\Theta\phi_{r_\beta}\left(\frac{X_i-x}{h_a}\right)=Z_i(a,x)^\top\operatorname{vec}\left(\Theta^\top\right).
\end{align*}
Now we minimize $\sum_i K\left(\frac{X_i-x}{h_a}\right)\left[Y_i-Z_i(a,x)^\top\operatorname{vec}\left(\Theta^\top\right)\right]^2$. We now consider the first-order condition
\begin{align*}
\operatorname{vec}\left(\widehat{\Theta}_a(x)^\top\right)=\Gamma_a(x)^{-1}\sum_i K\left(\frac{X_i-x}{h_a}\right)Z_i(a,x)Y_i.
\end{align*}
By $\widehat{b}_a(x)=\widehat{\Theta}_a(x)\phi_{r_\beta}(0)$, we denote the weights $w_i(a,x)=\mathcal{K}\left(\frac{X_i-x}{h_a}\right)\left(x_a^{(q)}\otimes\phi_{r_\beta}(0)\right)^\top\Gamma_a(x)^{-1}Z_i(a,x)$, then we have
\begin{align*}
x_a^{(q)\top}\widehat{b}_a(x)&=\left(x_a^{(q)}\otimes\phi_{r_\beta}(0)\right)^\top\operatorname{vec}\left(\widehat{\Theta}_a(x)^\top\right)\\&=\sum_i K\left(\frac{X_i-x}{h_a}\right)\left(x_a^{(q)}\otimes\phi_{r_\beta}(0)\right)^\top\Gamma_a(x)^{-1}Z_i(a,x)Y_i=\sum_i w_i(a,x)Y_i.
\end{align*}
By the definition of $w_i(a,x)$, we obtain
\begin{align*}
\sum_i w_i(a,x)Z_i(a,x)=\left[\sum_i K\left(\frac{X_i-x}{h_a}\right)Z_i(a,x)Z_i(a,x)^\top\right]\Gamma_a(x)^{-1}\left(x_a^{(q)}\otimes\phi_{r_\beta}(0)\right)=x_a^{(q)}\otimes\phi_{r_\beta}(0).
\end{align*}
For each multi-index $s$, extracting from the preceding vector identity the coordinates corresponding to the group features and the associated polynomial term yields
\begin{align*}
\sum_i w_i(a,x)x_{A_i}^{(q)}\frac{\{(X_i-x)/h_a\}^s}{s!}=\begin{cases}x_a^{(q)},&|s|=0,\\0,&1\leq |s|\leq r_\beta\end{cases}.
\end{align*}
At the origin the constant basis function equals one and every positive-degree monomial vanishes. Multiplying the preceding moment identity by $s!\,h_a^{|s|}$ gives the unscaled moments in powers of $X_i-x$ used below. Here, $D^s b(x)$ denotes the vector obtained by taking, componentwise, the partial derivative of $b$ associated with the multi-index $s$. Therefore,
\begin{equation}
\begin{aligned}\label{eq:lem1_2.1}
\sum_i w_i(a,x)x_{A_i}^{(q)\top}&T_{r_\beta,x}b(X_i)=\sum_i w_i(a,x)x_{A_i}^{(q)\top}\left[b(x)+\sum_{\substack{s\in S_{r_\beta}\\|s|\geq 1}}\frac{D^s b(x)}{s!}(X_i-x)^s\right]\\&=\left[\sum_i w_i(a,x)x_{A_i}^{(q)}\right]^\top b(x)+\sum_{\substack{s\in S_{r_\beta}\\|s|\geq 1}}\frac{1}{s!}\left[\sum_i w_i(a,x)x_{A_i}^{(q)}(X_i-x)^s\right]^\top D^s b(x)\\&=x_a^{(q)\top}b(x)+0=\eta_a(x).
\end{aligned}
\end{equation}
Therefore, from the equation \eqref{eq:lem1_2.1}
\begin{equation}
\begin{aligned}\label{eq:lem1_3}
x_a^{(q)\top}\hat b_a(x)-\eta_a(x)
&=\sum_{i\in\mathcal{D}_{\mathrm{tr}}}w_i(a,x)\{Y_i-\eta_{A_i}(X_i)\}\\
&\quad+\sum_{i\in\mathcal{D}_{\mathrm{tr}}}w_i(a,x)\left\{\eta_{A_i}(X_i)-x_{A_i}^{(q)\top}T_{r_\beta,x}b(X_i)\right\}.
\end{aligned}
\end{equation}
The first term is the stochastic error, and the second term is the approximation bias.

Whenever the kernel weight is nonzero,
\begin{align*}
\|X_i-x\|_2\le h_a.
\end{align*}
Each tensor block for a fixed subset of attributes has at most one nonzero indicator. Thus $\|x_b^{(q)}\|_2^2\le\sum_{j=0}^q\binom{d}{j}$ for every group $b$, regardless of the numbers of attribute levels. Assumptions~\ref{ass:eta_ANOVA} and~\ref{ass:smooth} give
\begin{equation}\label{eq:lem1_4}
\begin{aligned}\left|\eta_{A_i}(X_i)-x_{A_i}^{(q)\top}T_{r_\beta,x}b(X_i)\right|&\le \|x_{A_i}^{(q)}\|_2\,\|b(X_i)-T_{r_\beta,x}b(X_i)\|_2\\ &\le L_b\|x_{A_i}^{(q)}\|_2\|X_i-x\|_2^\beta\le L_b h_a^\beta\sqrt{\sum_{j=0}^q\binom{d}{j}}.\end{aligned}
\end{equation}
The intercept and the constant polynomial term give $(Z_i(a,x))_1=1$ and $(M_{\eta,q})_{11}=n^{\mathrm{tr}}$. Taking the first diagonal entry of the upper bound in Equation~\eqref{eq:lem1_1} gives
\begin{align}\label{eq:lem1_2.2}
\sum_i K\left(\frac{X_i-x}{h_a}\right)\leq C h_a^p\left(M_{\eta,q}\right)_{11}=C n^{\mathrm{tr}}h_a^p.
\end{align}
Moreover, using \eqref{eq:lem1_2} and $\mathcal{K}^2\leq \|\mathcal{K}\|_\infty\mathcal{K}$,
\begin{equation}
\begin{aligned}\label{eq:lem1_2.4}
&\sum_i w_i(a,x)^2
\\&\leq \|\mathcal{K}\|_\infty\left(x_a^{(q)}\otimes\phi_{r_\beta}(0)\right)^\top\Gamma_a(x)^{-1}\left\{\sum_i K\left(\frac{X_i-x}{h_a}\right)Z_i(a,x)Z_i(a,x)^\top\right\}\Gamma_a(x)^{-1}\left(x_a^{(q)}\otimes\phi_{r_\beta}(0)\right)
\\&=\|\mathcal{K}\|_\infty\left(x_a^{(q)}\otimes\phi_{r_\beta}(0)\right)^\top\Gamma_a(x)^{-1}\left(x_a^{(q)}\otimes\phi_{r_\beta}(0)\right)\leq\frac{C}{n_{\mathrm{eff}}^\eta(a)h_a^p}.
\end{aligned}
\end{equation}
Applying weighted Cauchy--Schwarz inequality, we have
\begin{align*}
    \left(\sum_i |w_i(a,x)|\right)^2 & \le \left[\sum_i K\left(\frac{X_i-x}{h_a}\right)\right]\sum_i K\left(\frac{X_i-x}{h_a}\right) \left\{\left(x_a^{(q)}\otimes\phi_{r_\beta}(0)\right)^\top\Gamma_a(x)^{-1} Z_i(a,x) \right\}^2
    \\&=\left[\sum_i K\left(\frac{X_i-x}{h_a}\right)\right]\left(x_a^{(q)}\otimes\phi_{r_\beta}(0)\right)^\top\Gamma_a(x)^{-1}\left(x_a^{(q)}\otimes\phi_{r_\beta}(0)\right)
    \\& \le C n^{\mathrm{tr}}h_a^p \frac{C}{n_{\mathrm{eff}}^\eta(a)h_a^p}
     = \frac{Cn^{\mathrm{tr}}}{n_{\mathrm{eff}}^\eta(a)}, 
\end{align*}
where the second inequality follows from Equations~\eqref{eq:lem1_2} and~\eqref{eq:lem1_2.2}. Taking square roots yields
\begin{align}\label{eq:lem1_2.3}
\sum_i|w_i(a,x)|\le C\sqrt{\frac{n^{\mathrm{tr}}}{n_{\mathrm{eff}}^\eta(a)}}\le C\max_{b\in\mathcal A}\sqrt{\frac{n^{\mathrm{tr}}}{n_{\mathrm{eff}}^\eta(b)}}=:C_w.
\end{align}

Combining \eqref{eq:lem1_4} and \eqref{eq:lem1_2.3}, the second term in \eqref{eq:lem1_3} is upper bounded:
\begin{equation}\label{eq:lem1_8}
\begin{aligned}&\left|\sum_{i\in\mathcal D_{\mathrm{tr}}}w_i(a,x)\{\eta_{A_i}(X_i)-x_{A_i}^{(q)\top}T_{r_\beta,x}b(X_i)\}\right|\\ &\quad\le L_bh_a^\beta\sqrt{\sum_{j=0}^q\binom{d}{j}}\sum_{i\in\mathcal D_{\mathrm{tr}}}|w_i(a,x)|\le C L_b h_a^\beta\sqrt{\frac{n^{\mathrm{tr}}}{n_{\mathrm{eff}}^\eta(a)}\sum_{j=0}^q\binom{d}{j}}.\end{aligned}
\end{equation}
Fix training covariates and labels for which Equation~\eqref{eq:lem1_1} holds. The weights are then fixed and the centered responses are conditionally independent. Each summand $w_i(a,x)\{Y_i-\eta_{A_i}(X_i)\}$ has conditional mean zero and lies in an interval of length $|w_i(a,x)|$, since $Y_i\in\{0,1\}$. Hoeffding's inequality and Equation~\eqref{eq:lem1_2.4} therefore give, for every $u>0$,
\begin{equation}
\begin{aligned}\label{eq:lem1_9}
&\mathbb{P}\left(\left|\sum_{i\in\mathcal{D}_{\mathrm{tr}}}w_i(a,x)\{Y_i-\eta_{A_i}(X_i)\}\right|>u\,\middle|\,\{X_i,A_i\}\right) \\&\le2\exp\left(-\frac{2u^2}{\sum_i w_i(a,x)^2}\right)\leq 2\exp\left\{-c\,n_{\mathrm{eff}}^\eta(a)h_a^p u^2\right\}.
\end{aligned}
\end{equation}
Apply \eqref{eq:lem1_9} to every $a\in\mathcal{A}$ and every $x'\in\mathcal{N}$, with
\begin{align*}
u=C\sqrt{\frac{\Lambda_\eta(\delta_\eta)}{n_{\mathrm{eff}}^\eta(a)h_a^p}}.
\end{align*}
For each fixed pair $(a,x')$, the conditional failure probability is at most
\(
2\exp\left\{-cC^2\Lambda_\eta(\delta_\eta)\right\}
\).
Therefore, a union bound over the $K|\mathcal{N}|$ pairs yields a total conditional failure probability bounded by
\begin{align*}
2K|\mathcal{N}|\exp\left\{-cC^2\Lambda_\eta(\delta_\eta)\right\}.
\end{align*}
By \eqref{eq:lem1_0.5} and the definition of $\Lambda_\eta(\delta_\eta)$, the multiplicative constant $C$ can be chosen sufficiently large so that this probability is at most $\delta_\eta/2$. Hence, conditionally on the covariates and group labels satisfying \eqref{eq:lem1_1}, with probability at least $1-\delta_\eta/2$,
\begin{align*}
\max_{a\in\mathcal{A}}\max_{x'\in\mathcal{N}}\left|\sum_{i\in\mathcal{D}_{\mathrm{tr}}}w_i(a,x')\{Y_i-\eta_{A_i}(X_i)\}\right|\leq C\max_{a\in\mathcal{A}}\sqrt{\frac{\Lambda_\eta(\delta_\eta)}{n_{\mathrm{eff}}^\eta(a)h_a^p}}.
\end{align*}
It remains to extend the stochastic bound from the net to $\mathcal X$. On the event in Equation~\eqref{eq:lem1_1}, $\|\widetilde\Gamma_a(x)^{-1}\|_{\mathrm{op}}\le C h_a^{-p}$. The inverse matrix identity and Equation~\eqref{eq:lem1_0.51} give
\begin{align*}
\|\widetilde\Gamma_a(x)^{-1}-\widetilde\Gamma_a(x')^{-1}\|_{\mathrm{op}}&\le\|\widetilde\Gamma_a(x)^{-1}\|_{\mathrm{op}}\|\widetilde\Gamma_a(x')-\widetilde\Gamma_a(x)\|_{\mathrm{op}}\|\widetilde\Gamma_a(x')^{-1}\|_{\mathrm{op}}\le C h_a^{-(2p+1)}\|x-x'\|_2.
\end{align*}
We also need to control the joint variation of the kernel and the local polynomial basis. When $v$ and $v'$ both lie in the unit ball, 
\begin{align*}
    &\left\|K(v)\phi_{r_\beta}(v)-K(v')\phi_{r_\beta}(v')\right\|_2\\&\leq |K(v)-K(v')|\|\phi_{r_\beta}(v)\|_2+|K(v')|\|\phi_{r_\beta}(v)-\phi_{r_\beta}(v')\|_2\leq C\|v-v'\|_2,
\end{align*}
where the last inequality follows from the boundedness and Lipschitz continuity of $K$ and $\phi_{r_\beta}$.

If $v$ lies in the unit ball and $v'$ lies outside it, then $K(v')=0$, and hence
\begin{align*}
\left\|K(v)\phi_{r_\beta}(v)-K(v')\phi_{r_\beta}(v')\right\|_2=|K(v)-K(v')|\|\phi_{r_\beta}(v)\|_2\leq C\|v-v'\|_2.
\end{align*}
The case in which $v'$ lies inside the unit ball and $v$ lies outside is identical, while if both points lie outside the unit ball, both products vanish. Therefore, the map $v\longmapsto K(v)\phi_{r_\beta}(v)$ is globally Lipschitz.

To extend the stochastic bound, standardize the weighted sum of centered responses using the same transformation as for $\Gamma_a(x)$. For fixed $a$, write
\begin{align*}
H_a(x)=\sum_i v_{A_i}\otimes\left[\mathcal K\!\left(\frac{X_i-x}{h_a}\right)\phi_{r_\beta}\!\left(\frac{X_i-x}{h_a}\right)\right]\{Y_i-\eta_{A_i}(X_i)\}.
\end{align*}
Inverting the defining congruence gives $\Gamma_a(x)^{-1}=(M_{\eta,q}^{-1/2}\otimes I_{m_\beta})\widetilde\Gamma_a(x)^{-1}(M_{\eta,q}^{-1/2}\otimes I_{m_\beta})$. Thus the definition of $w_i(a,x)$ gives
\begin{align*}
\sum_i w_i(a,x)\{Y_i-\eta_{A_i}(X_i)\}&=(x_a^{(q)}\otimes\phi_{r_\beta}(0))^\top\Gamma_a(x)^{-1}\sum_i k_i Z_i(a,x)\{Y_i-\eta_{A_i}(X_i)\}\\ &=(v_a\otimes\phi_{r_\beta}(0))^\top\widetilde\Gamma_a(x)^{-1}H_a(x).
\end{align*}
The matrix with block columns $v_{A_i}\otimes I_{m_\beta}$ satisfies the following identity upon multiplication by its transpose.
\begin{align*}
\sum_i(v_{A_i}\otimes I_{m_\beta})(v_{A_i}^\top\otimes I_{m_\beta})=\left(\sum_i v_{A_i}v_{A_i}^\top\right)\otimes I_{m_\beta}=I_{p_qm_\beta}.
\end{align*}
Its operator norm is therefore one. Applying it to a vector with blocks $y_i\in\mathbb R^{m_\beta}$ gives $\|\sum_i v_{A_i}\otimes y_i\|_2^2\le\sum_i\|y_i\|_2^2$. For fixed $a$, write $y_i(x)=\mathcal K((X_i-x)/h_a)\phi_{r_\beta}((X_i-x)/h_a)\{Y_i-\eta_{A_i}(X_i)\}$. Then $H_a(x)=\sum_i v_{A_i}\otimes y_i(x)$. Applying the preceding inequality to the blocks $y_i(x)$ gives the first bound below, since $\|y_i(x)\|_2\le C$. For the second bound, apply it to the blocks $y_i(x)-y_i(x')$. The residual is the same at both evaluation points, and the Lipschitz continuity of $u\mapsto\mathcal K(u)\phi_{r_\beta}(u)$ gives $\|y_i(x)-y_i(x')\|_2\le C\|x-x'\|_2/h_a$. Thus
\begin{align*}
\|H_a(x)\|_2 &\le \left(\sum_i C^2\right)^{1/2}=C\sqrt{n^{\mathrm{tr}}},\\ \|H_a(x)-H_a(x')\|_2 &\le \left(\sum_i C^2\frac{\|x-x'\|_2^2}{h_a^2}\right)^{1/2}=C\sqrt{n^{\mathrm{tr}}}\,\frac{\|x-x'\|_2}{h_a}.
\end{align*}

By the definition of the weights, the centered stochastic term equals $(v_a\otimes\phi_{r_\beta}(0))^\top\widetilde\Gamma_a(x)^{-1}H_a(x)$. Subtracting this expression at $x'$ and using $\|\phi_{r_\beta}(0)\|_2=1$ gives
\begin{align*}
&\left|\sum_i\{w_i(a,x)-w_i(a,x')\}\{Y_i-\eta_{A_i}(X_i)\}\right|\\ &\quad\le\|v_a\|_2\left\{\|\widetilde\Gamma_a(x)^{-1}-\widetilde\Gamma_a(x')^{-1}\|_{\mathrm{op}}\|H_a(x)\|_2+\|\widetilde\Gamma_a(x')^{-1}\|_{\mathrm{op}}\|H_a(x)-H_a(x')\|_2\right\}\\ &\quad\le C\sqrt{\frac{n^{\mathrm{tr}}}{n_{\mathrm{eff}}^\eta(a)}}\,\|x-x'\|_2\left(h_a^{-(2p+1)}+h_a^{-(p+1)}\right).
\end{align*}
Choose $x'$ according to Equation~\eqref{eq:lem1_grid_construction}. Using $\min_b h_b\le h_a\le1$ gives
\begin{align*}
\sqrt{\frac{n^{\mathrm{tr}}}{n_{\mathrm{eff}}^\eta(a)}}\|x-x'\|_2\left(h_a^{-(2p+1)}+h_a^{-(p+1)}\right)&\le\frac{c(\min_b h_b)^{p+1}}{\sqrt{n^{\mathrm{tr}}n_{\mathrm{eff}}^\eta(a)}}\left(h_a^{-(2p+1)}+h_a^{-(p+1)}\right)\\ &\quad\le\frac{c(h_a^{-p}+1)}{\sqrt{n^{\mathrm{tr}}n_{\mathrm{eff}}^\eta(a)}}\le\frac{2c}{\sqrt{n^{\mathrm{tr}}n_{\mathrm{eff}}^\eta(a)}\,h_a^p}.
\end{align*}
By (iv) and $\underline n_{\mathrm{eff}}^\eta\le n^{\mathrm{tr}}$, we have $n^{\mathrm{tr}}h_a^p\ge C\Lambda_\eta(\delta_\eta)$. Since $\Lambda_\eta(\delta_\eta)\ge1$, the last expression is absorbed into the grid-point bound as follows.
\begin{align*}
\frac{C}{\sqrt{n^{\mathrm{tr}}n_{\mathrm{eff}}^\eta(a)}\,h_a^p}&=\frac{C}{\sqrt{n^{\mathrm{tr}}h_a^p\,\Lambda_\eta(\delta_\eta)}}\sqrt{\frac{\Lambda_\eta(\delta_\eta)}{n_{\mathrm{eff}}^\eta(a)h_a^p}}\le C'\sqrt{\frac{\Lambda_\eta(\delta_\eta)}{n_{\mathrm{eff}}^\eta(a)h_a^p}}.
\end{align*}

Combining the grid-point bound with the preceding approximation bound via the triangle inequality yields
\begin{align}\label{eq:lem1_9.1}
\max_{a\in\mathcal{A}}\sup_{x\in\mathcal{X}}\left|\sum_{i\in\mathcal{D}_{\mathrm{tr}}}w_i(a,x)\{Y_i-\eta_{A_i}(X_i)\}\right|\leq C\max_{a\in\mathcal{A}}\sqrt{\frac{\Lambda_\eta(\delta_\eta)}{n_{\mathrm{eff}}^\eta(a)h_a^p}}
\end{align}
with conditional probability at least $1-\delta_\eta/2$ given any realization of the training covariates and labels satisfying Equation~\eqref{eq:lem1_1}.

Combining Equations~\eqref{eq:lem1_3}, \eqref{eq:lem1_8} and~\eqref{eq:lem1_9.1} on their joint event gives
\begin{align}\label{eq:lem1_11}
\max_{a\in\mathcal A}\sup_{x\in\mathcal X}|x_a^{(q)\top}\widehat b_a(x)-\eta_a(x)|\le C\max_{a\in\mathcal A}\left\{L_b h_a^\beta\sqrt{\frac{n^{\mathrm{tr}}}{n_{\mathrm{eff}}^\eta(a)}\sum_{j=0}^{q}\binom{d}{j}}+\sqrt{\frac{\Lambda_\eta(\delta_\eta)}{n_{\mathrm{eff}}^\eta(a)h_a^p}}\right\}.
\end{align}
Here the sum of the two separate maxima is at most twice the maximum of the sum of their nonnegative terms. Projection onto $[0,1]$ preserves this upper bound because $\eta_a(x)\in[0,1]$. The upper and lower bandwidth comparisons in Algorithm~\ref{alg:eta}, respectively, imply
\begin{align*}
h_a^\beta&\le C\left\{\frac{\Lambda_\eta(\delta_\eta)}{n_{\mathrm{eff}}^\eta(a)}\right\}^{\frac{\beta}{2\beta+p}},\\ \sqrt{\frac{\Lambda_\eta(\delta_\eta)}{n_{\mathrm{eff}}^\eta(a)h_a^p}}&=\left\{\frac{\Lambda_\eta(\delta_\eta)}{n_{\mathrm{eff}}^\eta(a)}\right\}^{1/2}h_a^{-p/2}\le C\left\{\frac{\Lambda_\eta(\delta_\eta)}{n_{\mathrm{eff}}^\eta(a)}\right\}^{\frac12-\frac{p}{2(2\beta+p)}}=C\left\{\frac{\Lambda_\eta(\delta_\eta)}{n_{\mathrm{eff}}^\eta(a)}\right\}^{\frac{\beta}{2\beta+p}}.
\end{align*}
Since $p_q\le p_d=K$ and $p,\beta$ are fixed, the logarithmic factor satisfies
\begin{align*}
\Lambda_\eta(\delta_\eta)&\le p\log(en^{\mathrm{tr}})+\log(2K^3m_\beta^2/\delta_\eta)\le C\log(2n^{\mathrm{tr}}K/\delta_\eta).
\end{align*}
There are at most $\log_2 K$ attributes with at least two levels, since $2^{\#\{k\in[d]:K_k\ge2\}}\le\prod_{k=1}^dK_k=K$. Only these attributes contribute nonzero indicators. Each subset of at most $q$ such attributes can be encoded by listing its indices in increasing order and padding with zeros to length $q$. This gives the following count, with $\binom{m}{j}=0$ for $j>m$ and $1+\log_2 K\le 2\log_2 K$ for $K\ge2$.
\begin{align*}
\max_{b\in\mathcal D_\eta}\|x_b^{(q)}\|_2^2 \le \sum_{j=0}^{q}\binom{\#\{k\in[d]:K_k\ge2\}}{j}\le (1+\log_2 K)^q\le \left(\frac{2}{\log 2}\right)^q(\log K)^q.
\end{align*}
Use this count for $\|x_{A_i}^{(q)}\|_2$ in Equation~\eqref{eq:lem1_4} and then apply Equation~\eqref{eq:lem1_2.3}. Since $q$ is fixed, the absolute bias in Equation~\eqref{eq:lem1_3} is at most $C L_b h_a^\beta(\log K)^{q/2}\sqrt{n^{\mathrm{tr}}/n_{\mathrm{eff}}^\eta(a)}$. Combining this estimate with Equation~\eqref{eq:lem1_9.1}, the bandwidth bounds and the bound on $\Lambda_\eta(\delta_\eta)$ gives the first conclusion after projection. Under the additional design condition, $\sqrt{n^{\mathrm{tr}}/n_{\mathrm{eff}}^\eta(a)}\le\sqrt{p_q/c}$ and $1/n_{\mathrm{eff}}^\eta(a)\le p_q/(c\,n^{\mathrm{tr}})$ for every $a$. Substitution gives the second conclusion.

The matrix comparison in \eqref{eq:lem1_1} holds, conditionally on the observed group labels, with probability at least $1-\delta_\eta/2$. Moreover, for every realization of the covariates and group labels satisfying \eqref{eq:lem1_1}, the stochastic error bound in \eqref{eq:lem1_9.1} holds with conditional probability at least $1-\delta_\eta/2$. Integrating the latter bound over covariate realizations satisfying Equation~\eqref{eq:lem1_1} contributes at most $\delta_\eta/2$ given the training labels. Adding the conditional probability of failure of the matrix comparison gives a total at most $\delta_\eta$ for every label realization satisfying Condition~\ref{ass:fullrank_eta} and the sample-dependent conditions in {Section}~\ref{app:regularity}. This completes the proof.
\end{proof}

\subsection{\texorpdfstring{Proof of Theorem~\ref{thm:alpha}}{Proof of Theorem 2}}
\begin{proof}[Proof of Theorem~\ref{thm:alpha}]
By {Section}~\ref{app:syn-deriv}, the weights $\omega_a^\star=N_1X_D^\top M_{1,q}^{-1}x_a^{(q)}$ satisfy $X_D\omega_a^\star=x_a^{(q)}$ and $\sum_{b\in\mathcal D_1}(\omega_{a,b}^\star)^2/n_{b,1}^{\mathrm{cal}}=1/n_{\mathrm{eff}}(a)$; see \eqref{eq:neff_variational} and \eqref{eq:syn_effective_size}. Define the information set $\mathcal{H}=\sigma\left(\widehat{\eta},\{A_i,Y_i\}_{i=1}^{n_{\mathrm{cal}}}\right)$. By the identity \eqref{eq:syn_distribution_identity} and the independence of $\widehat\eta$ and $\mathcal D_{\mathrm{cal}}$ (Section~\ref{subsec:tpr_estimation}), $\mathbb E[\widehat G_a^{\mathrm{syn},(\widehat\eta)}(t)\mid\mathcal H]=G_a^{(\widehat\eta)}(t)$ for every $t$.
Now we define the centered error process:
\begin{equation}
\begin{aligned}\label{eq:lem2_1}
\Delta_a(t)&=\hat{G}_a^{\mathrm{syn},(\hat{\eta})}(t)-G_a^{(\hat{\eta})}(t)
\\&=\sum_{b\in\mathcal{D}_1}\omega_{a,b}^\star\left[\frac{1}{n_{b,1}^{\mathrm{cal}}}\sum_{i:A_i=b,Y_i=1}\mathbf{1}\{2\hat{\eta}_a(X_i)-1>t\}-P\left(2\hat{\eta}_a(X)-1>t\mid Y=1,A=b,\hat{\eta}\right)\right]
\\&=\sum_{b\in\mathcal{D}_1}\frac{\omega_{a,b}^\star}{n_{b,1}^{\mathrm{cal}}}\sum_{i:A_i=b,Y_i=1}\left[\mathbf{1}\{2\hat{\eta}_a(X_i)-1>t\}-P\left(2\hat{\eta}_a(X)-1>t\mid Y=1,A=b,\hat{\eta}\right)\right].
\end{aligned}
\end{equation}
Conditional on $\mathcal{H}$, the summands in the preceding display are independent and have conditional mean zero. Moreover, the sum of their squared coefficients is
\begin{align}\label{eq:lem2_2}
\sum_{b\in\mathcal{D}_1}\sum_{i:A_i=b,Y_i=1}\left(\frac{\omega_{a,b}^\star}{n_{b,1}^{\mathrm{cal}}}\right)^2 = \sum_{b\in\mathcal{D}_1}n_{b,1}^{\mathrm{cal}}\left(\frac{\omega_{a,b}^\star}{n_{b,1}^{\mathrm{cal}}}\right)^2 = \sum_{b\in\mathcal{D}_1}\frac{(\omega_{a,b}^\star)^2}{n_{b,1}^{\mathrm{cal}}} = \frac{1}{n_{\mathrm{eff}}(a)}.
\end{align}
For every positive calibration observation $X_i$, let $X_i'$ be an independent copy of $X_i$, conditional on $\mathcal{H}$. Then, by the standard symmetrization inequality,
\begin{align*}
&\mathbb{E}\left[\sup_{t\in[-1,1]}\Delta_a(t)\mid\mathcal{H}\right] \\&= \mathbb{E}\left[\sup_{t\in[-1,1]}\mathbb{E}\left[\sum_{b\in\mathcal{D}_1}\frac{\omega_{a,b}^\star}{n_{b,1}^{\mathrm{cal}}}\sum_{i:A_i=b,Y_i=1}\left(\mathbf{1}\{2\hat{\eta}_a(X_i)-1>t\}-\mathbf{1}\{2\hat{\eta}_a(X_i')-1>t\}\right)\,\middle|\,\{X_i\},\mathcal{H}\right]\,\middle|\,\mathcal{H}\right] \\ &\leq \mathbb{E}\left[\sup_{t\in[-1,1]}\sum_{b\in\mathcal{D}_1}\frac{\omega_{a,b}^\star}{n_{b,1}^{\mathrm{cal}}}\sum_{i:A_i=b,Y_i=1}\left(\mathbf{1}\{2\hat{\eta}_a(X_i)-1>t\}-\mathbf{1}\{2\hat{\eta}_a(X_i')-1>t\}\right)\,\middle|\,\mathcal{H}\right],
\end{align*}
where the inequality holds by $\sup_t\mathbb{E}[Z_t]\leq\mathbb{E}\left[\sup_t Z_t\right]$.
Let $\xi_i$ be independent Rademacher random variables, independent of the calibration and ghost samples. Since each pair $(X_i,X_i')$ is exchangeable conditional on $\mathcal{H}$,
\begin{align*}
\mathbb{E}\left[\sup_{t\in[-1,1]}\Delta_a(t)\mid\mathcal{H}\right] &\leq \mathbb{E}\left[\sup_{t\in[-1,1]}\sum_{b\in\mathcal{D}_1}\frac{\omega_{a,b}^\star}{n_{b,1}^{\mathrm{cal}}}\sum_{i:A_i=b,Y_i=1}\xi_i\left(\mathbf{1}\{2\hat{\eta}_a(X_i)-1>t\}-\mathbf{1}\{2\hat{\eta}_a(X_i')-1>t\}\right)\,\middle|\,\mathcal{H}\right].
\end{align*}
Using $\sup_t(A_t-B_t)\leq\sup_t A_t+\sup_t(-B_t)$, the equality in conditional distribution of the calibration and ghost samples, and the fact that $(-\xi_i)$ has the same distribution as $(\xi_i)$, we obtain
\begin{align}\label{eq:lem2_3}
\mathbb{E}\left[\sup_{t\in[-1,1]}\Delta_a(t)\mid\mathcal{H}\right] &\leq 2\mathbb{E}\left[\sup_{t\in[-1,1]}\sum_{b\in\mathcal{D}_1}\frac{\omega_{a,b}^\star}{n_{b,1}}\sum_{i:A_i=b,Y_i=1}\xi_i\mathbf{1}\{2\hat{\eta}_a(X_i)-1>t\}\,\middle|\,\mathcal{H}\right].
\end{align}
Conditional further on the calibration covariates, relabel the $n_1^{\mathrm{cal}}=\sum_{b\in\mathcal{D}_1}n_{b,1}^{\mathrm{cal}}$ positive-label donor observations such that
\begin{align*}
2\hat{\eta}_a(X_1)-1\geq\cdots\geq 2\hat{\eta}_a(X_{n_1})-1.
\end{align*}
The grouped sum can then be written as a sum over the relabeled observations. Moreover, for every $t$, the observations satisfying $2\hat{\eta}_a(X_i)-1>t$ form a prefix of this ordering. Consequently,
\begin{equation}
\begin{aligned}\label{eq:lem2_4}
\sup_{t\in[-1,1]}\sum_{b\in\mathcal{D}_1}\frac{\omega_{a,b}^\star}{n_{b,1}^{\mathrm{cal}}}\sum_{i:A_i=b,Y_i=1}\xi_i\mathbf{1}\{2\hat{\eta}_a(X_i)-1>t\} &= \sup_{t\in[-1,1]}\sum_{i=1}^{n_1}\xi_i\frac{\omega_{a,A_i}^\star}{n_{A_i,1}^{\mathrm{cal}}}\mathbf{1}\{2\hat{\eta}_a(X_i)-1>t\} \\ &\leq \max_{0\leq k\leq n_1}\sum_{i=1}^k\xi_i\frac{\omega_{a,A_i}^\star}{n_{A_i,1}^{\mathrm{cal}}}.
\end{aligned}
\end{equation}
Conditional on the calibration covariates, the increments on the right-hand side of \eqref{eq:lem2_4} are independent and symmetric. Hence, L\'evy's maximal inequality implies that, for every $u>0$,
\begin{equation}
\begin{aligned}\label{eq:lem2_5}
P_{\xi}\left(\max_{0\leq k\leq n_1^{\mathrm{cal}}}\sum_{i=1}^{k}\xi_i\frac{\omega_{a,A_i}^{\star}}{n_{A_i,1}^{\mathrm{cal}}}>u\,\middle|\,\{X_i\},\mathcal{H}\right) &\leq 2P_{\xi}\left(\sum_{i=1}^{n_1}\xi_i\frac{\omega_{a,A_i}^{\star}}{n_{A_i,1}^{\mathrm{cal}}}>u\,\middle|\,\{X_i\},\mathcal{H}\right) .
\end{aligned}
\end{equation}
Because the maximum in \eqref{eq:lem2_5} includes $k=0$, it is nonnegative. Therefore, using the tail-integral identity for nonnegative random variables and integrating \eqref{eq:lem2_5} over $u>0$, we obtain
\begin{align*}
\mathbb{E}_{\xi}\left[\max_{0\leq k\leq n_1}\sum_{i=1}^{k}\xi_i\frac{\omega_{a,A_i}^{\star}}{n_{A_i,1}^{\mathrm{cal}}}\,\middle|\,\{X_i\},\mathcal{H}\right] &\leq 2\int_{0}^{\infty}P_{\xi}\left(\sum_{i=1}^{n_1}\xi_i\frac{\omega_{a,A_i}^{\star}}{n_{A_i,1}^{\mathrm{cal}}}>u\,\middle|\,\{X_i\},\mathcal{H}\right)\,du \\ &=2\mathbb{E}_{\xi}\left[\left(\sum_{i=1}^{n_1}\xi_i\frac{\omega_{a,A_i}^{\star}}{n_{A_i,1}^{\mathrm{cal}}}\right)_{+}\,\middle|\,\{X_i\},\mathcal{H}\right].
\end{align*}
Conditional on $\{X_i\}$ and $\mathcal{H}$, the terminal Rademacher sum is symmetric about zero. Hence, twice its expected positive part equals its expected absolute value. It follows that
\begin{equation}
\begin{aligned}\label{eq:lem2_6}
\mathbb{E}_{\xi}\left[\max_{0\leq k\leq n_1}\sum_{i=1}^{k}\xi_i\frac{\omega_{a,A_i}^{\star}}{n_{A_i,1}^{\mathrm{cal}}}\,\middle|\,\{X_i\},\mathcal{H}\right] &\leq \mathbb{E}_{\xi}\left[\left|\sum_{i=1}^{n_1}\xi_i\frac{\omega_{a,A_i}^{\star}}{n_{A_i,1}^{\mathrm{cal}}}\right|\,\middle|\,\{X_i\},\mathcal{H}\right] \\ &\leq \left[\sum_{i=1}^{n_1}\left(\frac{\omega_{a,A_i}^{\star}}{n_{A_i,1}^{\mathrm{cal}}}\right)^2\right]^{1/2}=\frac{1}{\sqrt{n_{\mathrm{eff}}(a)}}.
\end{aligned}
\end{equation}
Combining \eqref{eq:lem2_3}, \eqref{eq:lem2_4}, and \eqref{eq:lem2_6}, we obtain
\begin{align}\label{eq:lem2_7}
\mathbb{E}\left[\sup_{t\in[-1,1]}\Delta_a(t)\mid\mathcal{H}\right]\leq\frac{2}{\sqrt{n_{\mathrm{eff}}(a)}}.
\end{align}
Applying the same argument to $-\Delta_a(t)$ gives
\begin{align}\label{eq:lem2_8}
\mathbb{E}\left[\sup_{t\in[-1,1]}-\Delta_a(t)\mid\mathcal{H}\right]\leq\frac{2}{\sqrt{n_{\mathrm{eff}}(a)}}.
\end{align}
Changing one calibration covariate $X_i$ with $A_i=b$ and $Y_i=1$, while holding all other observations fixed, changes either $\sup_t\Delta_a(t)$ or $\sup_t[-\Delta_a(t)]$ by at most $\frac{|\omega_{a,b}^\star|}{n_{b,1}^{\mathrm{cal}}}$.
By equation\eqref{eq:lem2_2}, the sum of the squared bounded-difference constants is
\begin{align*}
\sum_{b\in\mathcal{D}_1}n_{b,1}^{\mathrm{cal}}\left(\frac{|\omega_{a,b}^\star|}{n_{b,1}^{\mathrm{cal}}}\right)^2=\frac{1}{n_{\mathrm{eff}}(a)}.
\end{align*}
Therefore, McDiarmid's inequality, together with inequalities \eqref{eq:lem2_7} and \eqref{eq:lem2_8}, gives, for every $x>0$,
\begin{align*}
P\left(\sup_{t\in[-1,1]}\Delta_a(t)>\frac{2}{\sqrt{n_{\mathrm{eff}}(a)}}+x\,\middle|\,\mathcal{H}\right) &\leq \exp\{-2n_{\mathrm{eff}}(a)x^2\}, \\ P\left(\sup_{t\in[-1,1]}[-\Delta_a(t)]>\frac{2}{\sqrt{n_{\mathrm{eff}}(a)}}+x\,\middle|\,\mathcal{H}\right) &\leq \exp\{-2n_{\mathrm{eff}}(a)x^2\}.
\end{align*}
Since $\sup_t|\Delta_a(t)|=\max\left\{\sup_t\Delta_a(t),\sup_t[-\Delta_a(t)]\right\}$, a union bound over the two directions yields
\begin{align}\label{eq:lem2_9}
P\left(\sup_{t\in[-1,1]}|\Delta_a(t)|>\frac{2}{\sqrt{n_{\mathrm{eff}}(a)}}+x\,\middle|\,\mathcal{H}\right)\leq 2\exp\{-2n_{\mathrm{eff}}(a)x^2\}.
\end{align}
For each $a\in\mathcal{A}$, set
\begin{align*}
x=\sqrt{\frac{\log(2K/\delta)}{2n_{\mathrm{eff}}(a)}}.
\end{align*}
Substituting this choice into inequality \eqref{eq:lem2_9} gives
\begin{align*}
P\left(\sup_{t\in[-1,1]}\left|\widehat{G}_a^{\mathrm{syn},(\hat{\eta})}(t)-G_a^{(\hat{\eta})}(t)\right|>\frac{2+\sqrt{\frac{1}{2}\log(2K/\delta)}}{\sqrt{n_{\mathrm{eff}}(a)}}\,\middle|\,\mathcal{H}\right)\leq\frac{\delta}{K}.
\end{align*}
Finally, applying a union bound over the $K$ groups, we conclude that, conditional on $\mathcal{H}$, with probability at least $1-\delta$,
\begin{align*}
\sup_{t\in[-1,1]}\left|\widehat{G}_a^{\mathrm{syn},(\hat{\eta})}(t)-G_a^{(\hat{\eta})}(t)\right|\leq\frac{2+\sqrt{\frac{1}{2}\log(2K/\delta)}}{\sqrt{n_{\mathrm{eff}}(a)}}
\end{align*}
simultaneously for all $a\in\mathcal{A}$. Therefore, for every realization of \(\mathcal H\) satisfying {Condition} \ref{ass:fullrank} and for which the fitted scores are well-defined, the uniform estimation bound holds with conditional probability at least \(1-\delta\).

{It remains to extend the bound to $\tau\in[0,1]$. Work on the preceding event. For $t\in(-1,1]$, the weak-threshold indicator satisfies $\mathbf 1\{S\ge t\}=\lim_{u\uparrow t}\mathbf 1\{S>u\}$. Since $\widehat G_a^{\mathrm{syn},(\widehat\eta)}(u,0)$ is a finite weighted sum of such indicators and $G_a^{(\widehat\eta)}(u,0)$ is a probability, letting $u\uparrow t$ shows that the bound also holds for $\widehat G_a^{\mathrm{syn},(\widehat\eta)}(t,1)$ and $G_a^{(\widehat\eta)}(t,1)$. At $t=-1$, both weak-threshold quantities equal $1$, because the fitted scores lie in $[-1,1]$ and the synthetic weights sum to one. Finally, $\widehat G_a^{\mathrm{syn},(\widehat\eta)}(t,\tau)$ and $G_a^{(\widehat\eta)}(t,\tau)$ are the same convex combinations, with weights $1-\tau$ and $\tau$, of their values at $\tau=0$ and $\tau=1$. Hence the bound holds uniformly over $t\in[-1,1]$ and $\tau\in[0,1]$.}

\end{proof}

\subsection{\texorpdfstring{Auxiliary Lemma for Proposition~\ref{pro:bayes-optimal}}{Auxiliary Lemma for Proposition 1}}\label{app:np-lemma}
\begin{lemma} \label{lem:NP-lemma}
Under Assumption~\ref{ass:no_atom}, for any $r \in [0,1]$, among all classifiers satisfying $TPR_a(f)=r$, there exists a risk-minimizing classifier of the form
\begin{align*} 
f_{a,r}^*(x) = \mathbf{1}\{S^{(\eta)}(x,a) > t_a(r)\} ,\end{align*}
where $t_a(r)$ is some tuning parameter.
\end{lemma}

\begin{proof}[Proof of Lemma \ref{lem:NP-lemma}]
Fix a group $a \in \mathcal{A}$, for a classifier $f$, define the group-wise false positive rate 
\begin{align*} 
\text{FPR}_a(f) = P(f(X,A) = 1 \mid Y=0, A=a) 
\end{align*}
By definition, the group-wise misclassification risk is
\begin{align*} 
R_a(f) & = P(f(X,A)=0, Y=1, A=a) + P(f(X,A)=1, Y=0, A=a)\\ &= P(f(X,A) = 0 \mid Y=1, A=a)P(Y=1, A=a) \\& + P(f(X,A) = 1 \mid Y=0, A=a) P(Y=0, A=a) \\ &=p_{1,a}\{1 - \text{TPR}_a(f)\} + p_{0,a}\text{FPR}_a(f).
\end{align*}
When the $TPR_a(f)=r$ is fixed, in order to minimize $R_a(f)$, it's suffice to minimize $FPR_a(f)$. By Neyman-Pearson lemma, we first let
\begin{align*} 
B = \{x : f(x,a) = 1\} .
\end{align*}
we also have
\begin{align*} 
\text{TPR}_a(f) = P(X \in B \mid Y=1, A=a), \quad \text{FPR}_a(f) = P(X \in B \mid Y=0, A=a).
\end{align*}
Then the optimal classifier has a decision region given by an upper level set of the likelihood ratio
\begin{align*} 
\frac{dP_{X \mid Y=1, A=a}}{dP_{X \mid Y=0, A=a}}(x) .
\end{align*}
Let $ \pi_a = P(Y=1 \mid A=a)$, by Bayes' rule
\begin{align} \label{eq:lem_NPlemma_1}
P(X \in B, Y=1 \mid A=a) = \pi_a P(X \in B \mid Y=1, A=a) .\end{align}
In another way, combining law of total expectation, we have
\begin{equation}
\begin{aligned} 
P(X\in B,Y=1\mid A=a)
&=\mathbb E[
\mathbf 1\{X\in B\}\mathbf 1\{Y=1\}
\mid A=a] \\
&=\mathbb E\!\left[
\mathbb E[
\mathbf 1\{X\in B\}\mathbf 1\{Y=1\}
\mid X,A=a]
\mid A=a
\right] \\
&=\mathbb E[
\mathbf 1\{X\in B\}
\mathbb E[\mathbf 1\{Y=1\}\mid X,A=a]
\mid A=a] \\
&=\mathbb E[
\mathbf 1\{X\in B\}\eta_a(X)
\mid A=a] =\int_B\eta_a(x)\,dP_{X\mid A=a}(x).
\end{aligned}
\label{eq:lem_NPlemma_2}
\end{equation}
Combining equations \eqref{eq:lem_NPlemma_1} and \eqref{eq:lem_NPlemma_2}, we obtain
\begin{align*} 
\int_B \eta_a(x)\, dP_{X \mid A=a}(x) = \pi_a P(X \in B \mid Y=1, A=a) .
\end{align*}
Then by taking its derivative, we get
\begin{align} \label{eq:lem_NPlemma_3}
dP_{X \mid Y=1, A=a}(x) = \frac{\eta_a(x)}{\pi_a}\, dP_{X \mid A=a}(x) .
\end{align}
Similarly, we can get
\begin{align*} 
P(X \in B, Y=0 \mid A=a) = \int_B (1-\eta_a(x))\, dP_{X \mid A=a}(x) = (1-\pi_a)P(X \in B \mid Y=0, A=a).
\end{align*}
Then by taking derivative, we have
\begin{align} \label{eq:lem_NPlemma_4}
dP_{X \mid Y=0, A=a}(x) = \frac{1-\eta_a(x)}{1-\pi_a}\, dP_{X \mid A=a}(x) .
\end{align}
By Assumption \ref{ass:no_atom}, \(P(\eta_a(X)=1\mid Y=1,A=a)=0\). Combining this with equations \eqref{eq:lem_NPlemma_3} and \eqref{eq:lem_NPlemma_4}, we have \(P_{X\mid Y=1,A=a}\ll P_{X\mid Y=0,A=a}\). Therefore, the likelihood ratio is well-defined \(P_{X\mid Y=0,A=a}\)-almost everywhere and is given by
\begin{align*} 
\frac{dP_{X \mid Y=1, A=a}}{dP_{X \mid Y=0, A=a}}(x) = \frac{1-\pi_a}{\pi_a} \cdot \frac{\eta_a(x)}{1-\eta_a(x)} .
\end{align*}
Since $\frac{1-\pi_a}{\pi_a} > 0$ and $\frac{\eta_a(x)}{1-\eta_a(x)}$ is strictly increasing in $\eta_a(x)$, thus is also strictly increasing in $S^{(\eta)}(x,a)$. Therefore, an upper level set of the likelihood ratio is equivalently an upper level set of $S^{(\eta)}(x,a)$, and the NP decision region is
\begin{align*} 
\{x : S^{(\eta)}(x,a) > t_a(r)\} 
\end{align*}
for some threshold $t_a(r) \in [-1, 1]$. Under Assumption \ref{ass:no_atom}, no boundary randomization is needed, hence the minimizing-risk classifier with fixed $TPR_a(f)=r$ can be chosen as
\begin{align*}
f_{a,r}^*(x) = \mathbf{1}\{S^{(\eta)}(x,a) > t_a(r)\} .
\end{align*}
\end{proof}

\subsection{Proof of Proposition \ref{pro:bayes-optimal}}
\begin{proof}[Proof of Proposition \ref{pro:bayes-optimal}]

First, we fix $s \in [0,1-\alpha]$. Since both the objective $R(f) = \sum_a R_a(f)$ and the constraint $\mathcal{F}_s(\alpha)$ are group-wise separable, we consider the following optimization problem:
\begin{align*} 
\min_f R_a(f) \quad \text{s.t.} \quad \text{TPR}_a(f) \in [s, s+\alpha] .\end{align*}
Equivalently, it can be reformulated as:
\begin{align} \label{eq:pro:bayes-optimal_eq1}
\min_{r \in [s, s+\alpha]} \inf_{f : \text{TPR}_a(f) = r} R_a(f) .
\end{align}
By Lemma~\ref{lem:NP-lemma}, for each fixed $r$, the inner infimum is attained by a threshold classifier
\begin{align*}
f_{a,r}^*(x) = \mathbf{1}\{S^{(\eta)}(x,a) > t_a(r)\} .
\end{align*}
We also have
\begin{align*} 
r=\text{TPR}_a(f_{a,r}^*) = P(S^{(\eta)}(X,A) > t_a(r) \mid Y=1, A=a) = G_a^{(\eta)}(t_a(r)) .
\end{align*}
Therefore, the original fixed-$s$ problem \eqref{eq:pro:bayes-optimal_eq1} reduces to choosing the best tuning parameter $t$ such that $G_a^{(\eta)}(t) \in [s,s+\alpha]$.
Now we consider the optimal classifier without constraint. We define
\begin{align*} 
f_{a,t}(x) = \mathbf{1}\{S^{(\eta)}(x,a) > t\} .
\end{align*}
The group-wise joint risk contribution can be written as:
\begin{align*} 
R_a(f_{a,t}) &= P(f_{a,t}(X) \neq Y, A=a)=\mathbb{E}\left[\mathbf{1}(A=a)\{\eta_a(X)(1-f_{a,t}(X)) + (1-\eta_a(X))f_{a,t}(X)\}\right] \\ &=\mathbb{E}\left[\mathbf{1}(A=a)\{\eta_a(X) + (1-2\eta_a(X))f_{a,t}(X)\}\right]\\&=\mathbb{E}[\mathbf{1}(A=a)\eta_a(X)] - \mathbb{E}\left[\mathbf{1}(A=a)S^{(\eta)}(X,a)f_{a,t}(X)\right].
\end{align*}
The first term does not depend on $t$, therefore minimizing the risk $R_a(f_{a,t})$ is equivalent to maximizing the second term. Now, without any fairness constraint, the pointwise optimal decision is obtained by choosing $f_{a,t}(x)=1$ whenever $S^{(\eta)}(x,a) > 0$ and choosing $f_{a,t}(x)=0$ otherwise. Thus the unconstrained Bayes optimal classifier is
\begin{align*} 
f_{a,0}(x) = \mathbf{1}\{S^{(\eta)}(x,a) > 0\} 
\end{align*}
with the best threshold $t=0$.

\textbf{(a).} If $G_a^{(\eta)}(0) \in [s,s+\alpha]$, the optimal threshold is $t_{\alpha}^*(a,s)=0$.

\textbf{(b).} If $G_a^{(\eta)}(0) > s+\alpha$, we have
\begin{align*}
    G_a^{(\eta)}(t)=\mathbb{E}[\mathbf{1}(2{\eta}_A(X) - 1 > t)|A=a,Y=1,\eta],
\end{align*}
since it's clear that $G_a^{(\eta)}(t)$ is nonincreasing in $t$, then the optimal threshold $t_{\alpha}^*(a,s)>0$. For any $0 \leq t_1 < t_2$, we have
\begin{align*} 
R_a(f_{a,t_2}) - R_a(f_{a,t_1}) &=-\mathbb{E}\left[\mathbf{1}(A=a)S^{(\eta)}(X,a)\left(\mathbf{1}\{S^{(\eta)}(X,a) > t_2\}-\mathbf{1}\{S^{(\eta)}(X,a) > t_1\} \right)\right]\\ &= \mathbb{E}\left[S^{(\eta)}(X,a)\mathbf{1}\{0 \le t_1 < S^{(\eta)}(X,a) \le t_2, A=a\}\right] \geq 0.
\end{align*}
Therefore, when $t>0$, $R_a(f_{a,t})$ is nondecreasing in $t$. Hence to minimize the risk, we choose the optimal feasible threshold which is the smallest threshold satisfying the upper TPR constraint:
\begin{align*} 
t_\alpha^*(a,s) = \inf\{t \in [0,1] : G_a^{(\eta)}(t) \leq s+\alpha\} .
\end{align*}

\textbf{(c).} If $G_a^{(\eta)}(0) < s$, the optimal threshold $t_{\alpha}^*(a,s)<0$. For any $0 \geq t_1 > t_2$, we have
\begin{align*} 
R_a(f_{a,t_2}) - R_a(f_{a,t_1}) &=-\mathbb{E}\left[\mathbf{1}(A=a)S^{(\eta)}(X,a)\left(\mathbf{1}\{S^{(\eta)}(X,a) > t_2\}-\mathbf{1}\{S^{(\eta)}(X,a) > t_1\} \right)\right]\\ &=-\mathbb{E}\left[S^{(\eta)}(X,a)\mathbf{1}\{t_2 < S^{(\eta)}(X,a) \le t_1 \le 0, A=a\}\right] \geq 0.
\end{align*}
Therefore, when $t<0$, $R_a(f_{a,t})$ is nonincreasing in $t$. Hence to minimize the risk, we choose the optimal feasible threshold which is the largest threshold satisfying the lower TPR constraint:
\begin{align*} 
t_\alpha^*(a,s) = \sup\{t \in [-1,0] : G_a^{(\eta)}(t) \geq s\} .
\end{align*}

By Assumption \ref{ass:no_atom}, $G_a^{(\eta)}(t)$ is continuous on $[-1,1]$, with $G_a^{(\eta)}(-1)=1$ and $G_a^{(\eta)}(1)=0$. Consequently, the thresholds defined in cases (b) and (c) satisfy $G_a^{(\eta)}(t_\alpha^*(a,s))=s+\alpha$ and $G_a^{(\eta)}(t_\alpha^*(a,s))=s$, respectively, ensuring feasibility of the selected thresholds.

Combining the three cases, for each fixed $s$, the group-wise optimal tuning parameter is exactly
\begin{align*} 
t_{\alpha}^*(a,s) = \begin{cases} 0, & \text{if } G_a^{(\eta)}(0) \in [s, s+\alpha], \\ \inf\left\{t \in [0,1] : G_a^{(\eta)}(t) \leq s+\alpha\right\}, & \text{if } G_a^{(\eta)}(0) > s+\alpha, \\ \sup\left\{t \in [-1,0] : G_a^{(\eta)}(t) \geq s\right\}, & \text{if } G_a^{(\eta)}(0) < s \end{cases} .
\end{align*}
Finally, since the Range EOO constraint is equivalent to the union of the fixed-$s$ feasible classes,
\begin{align*}
\{f : U_{EOO}^{(\text{range})}(f) \leq \alpha\} = \bigcup_{s \in [0,1-\alpha]} \mathcal{F}_s(\alpha) ,
\end{align*}
the Bayes-optimal fair classifier is obtained by choosing the best $s$:
\begin{align*} 
s_\alpha^* \in \arg\min_{s \in [0,1-\alpha]} R(f_s^*) .
\end{align*}
Then $f_\alpha^* = f_{s_\alpha^*}^*$ is the Bayes-optimal classifier under the constraint $\mathcal{U}^{(\mathrm{range})}_{\mathrm{EOO}}(f) \le \alpha$.

\end{proof}

\subsection{Proof of Theorem \ref{thm:unfairness_under_control}}
\begin{proof}[Proof of Theorem \ref{thm:unfairness_under_control}]
{By Theorem~\ref{thm:alpha}, with probability at least $1-\delta$, the following inequality holds simultaneously for all $a\in\mathcal A$:
\begin{align*}
\sup_{t\in[-1,1],\,\tau\in[0,1]}\left|\widehat G_a^{\mathrm{syn},(\widehat\eta)}(t,\tau)-G_a^{(\widehat\eta)}(t,\tau)\right| &\le \epsilon_a.
\end{align*}
We work on this event throughout the proof. Fix $s\in\mathcal S$ and $a\in\mathcal A$, and abbreviate $\widehat t=\widehat t_\alpha(a;s)$ and $\widehat\tau=\widehat\tau_\alpha(a;s)$. As shown in Section~\ref{subsec:threshold}, the selected pair satisfies
\begin{align*}
\widehat G_a^{\mathrm{syn},(\widehat\eta)}(\widehat t,\widehat\tau)=\Pi_{[s,s+\alpha]}\left\{\widehat G_a^{\mathrm{syn},(\widehat\eta)}(0,0)\right\}\in[s,s+\alpha].
\end{align*}
The true positive rate of $\widehat f_s$ for group $a$, averaged over the boundary randomization, is $\mathrm{TPR}_a(\widehat f_s)=G_a^{(\widehat\eta)}(\widehat t,\widehat\tau)$. The uniform estimation bound therefore gives, for every $s\in\mathcal S$ and every $a\in\mathcal A$,
\begin{align*}
s-\epsilon_a &\le \mathrm{TPR}_a(\widehat f_s)\le s+\alpha+\epsilon_a.
\end{align*}
This argument requires neither monotonicity of the synthetic TPR curves nor continuity of $G_a^{(\widehat\eta)}$.}
For any two groups $a,b\in\mathcal A$, the preceding inequalities imply
\begin{align*}
\mathrm{TPR}_a(\widehat f_s)-\mathrm{TPR}_b(\widehat f_s) &\le \alpha+\epsilon_a+\epsilon_b\le\alpha+2\max_{a\in\mathcal A}\epsilon_a.
\end{align*}
Taking the maximum over all pairs of groups and using Definition~\ref{def:range_eoo}, we obtain
\begin{align*}
\mathcal U_{\mathrm{EOO}}^{(\mathrm{range})}(\widehat f_s) &\le\alpha+2\max_{a\in\mathcal A}\epsilon_a.
\end{align*}
The estimation bound in Theorem~\ref{thm:alpha} holds simultaneously over all groups and thresholds. Accordingly, the preceding argument applies to every candidate $s\in\mathcal S$ on the same event, including the data-dependent choice $\widehat s$ returned by Algorithm~\ref{alg:multi}. Since this event has probability at least $1-\delta$, the asserted fairness bound follows.

\end{proof}
\subsection{Proof of Lemma \ref{lem:selection_error}}\label{proof:lem3}
\begin{proof}[Proof of Lemma \ref{lem:selection_error}]

In this part of the proof, we condition on the training dataset $D_{tr}$ and the calibration dataset $D_{cal}$, then the only remaining source of randomness arises from the independent selection dataset $D_{sel}$ {and the auxiliary variables $U_i$}.

{For a threshold pair $p=(t,\tau)$, write $\pi_p(x,a)=\mathbf 1\{S^{(\widehat\eta)}(x,a)>t\}+\tau\mathbf 1\{S^{(\widehat\eta)}(x,a)=t\}$ for the probability of predicting $1$. Order threshold pairs by $(t,\tau)\preceq(t',\tau')$ if $t<t'$, or if $t=t'$ and $\tau\ge\tau'$. If $p\preceq p'$, then $\pi_p(x,a)\ge\pi_{p'}(x,a)$ for every $(x,a)$. Indeed, when $t<t'$, every point with $S^{(\widehat\eta)}(x,a)\ge t'$ has $\pi_p(x,a)=1$, and every point with $S^{(\widehat\eta)}(x,a)<t'$ has $\pi_{p'}(x,a)=0$. When $t=t'$, the claim follows from $\tau\ge\tau'$.

Fix a group $a$, and write $\widehat G(t,\tau)=\widehat G_a^{\mathrm{syn},(\widehat\eta)}(t,\tau)$ and $p(s)=\bigl(\widehat t_\alpha(a;s),\widehat\tau_\alpha(a;s)\bigr)$. Let $s_1<s_2$ belong to $\mathcal S$. We show that $p(s_2)\preceq p(s_1)$.

\noindent\textbf{(a).} Suppose $\widehat G(0,0)>s_1+\alpha$, so that $\widehat t_\alpha(a;s_1)>0$. If $\widehat G(0,0)\le s_2+\alpha$, then $\widehat t_\alpha(a;s_2)\le0<\widehat t_\alpha(a;s_1)$. Otherwise, the set $\{t\in(0,1]:\widehat G(t,0)\le s+\alpha\}$ grows with $s$, so $\widehat t_\alpha(a;s_2)\le\widehat t_\alpha(a;s_1)$. If the two thresholds are equal, the formula for $\widehat\tau_\alpha$ has the same denominator for $s_1$ and $s_2$ and a larger numerator for $s_2$, so $\widehat\tau_\alpha(a;s_2)\ge\widehat\tau_\alpha(a;s_1)$.

\noindent\textbf{(b).} Suppose $\widehat G(0,0)<s_1$. Then $\widehat G(0,0)<s_2$, and the set $\{t\in[-1,0]:\widehat G(t,1)\ge s\}$ shrinks as $s$ increases, so $\widehat t_\alpha(a;s_2)\le\widehat t_\alpha(a;s_1)$. If the two thresholds are equal, the same comparison of numerators gives $\widehat\tau_\alpha(a;s_2)\ge\widehat\tau_\alpha(a;s_1)$.

\noindent\textbf{(c).} Suppose $s_1\le\widehat G(0,0)\le s_1+\alpha$, so that $p(s_1)=(0,0)$. If $\widehat G(0,0)\ge s_2$, then $p(s_2)=(0,0)$. Otherwise, case (b) applies to $s_2$, which gives $\widehat t_\alpha(a;s_2)\le0$ and $\widehat\tau_\alpha(a;s_2)\ge0$.

In all cases, $p(s_2)\preceq p(s_1)$. Consequently, $\widehat f_s(x,a)=\pi_{p(s)}(x,a)$ is non-decreasing in $s$ for every $(x,a)$.}

Denote the selection dataset as $D_{\text{sel}} = \{(X_i, A_i, Y_i)\}_{i=1}^{n_{\text{sel}}}${, with auxiliary variables $U_1,\ldots,U_{n_{\mathrm{sel}}}$ drawn independently from the uniform distribution on $(0,1)$ as in Algorithm~\ref{alg:multi}. For $s\in\mathcal S$ and $u\in(0,1)$, define the realized prediction
\begin{align*}
\widehat y_s(x,a,u)=\mathbf 1\{u<\widehat f_s(x,a)\},
\end{align*}
which equals $\widehat Y_i(s)$ in Algorithm~\ref{alg:multi} at $(x,a,u)=(X_i,A_i,U_i)$. Let $U$ be uniformly distributed on $(0,1)$ and independent of $(X,A,Y)$. Since $P\{U<\widehat f_s(x,a)\}=\widehat f_s(x,a)$, the population accuracy is
\begin{align*}
\mathrm{Acc}(s)=1-R(\widehat f_s)=P\{\widehat y_s(X,A,U)=Y\},
\end{align*}
and the empirical accuracy obtained from Algorithm~\ref{alg:multi} is
\begin{align*}
\widehat{\mathrm{Acc}}(s)=\frac{1}{n_{\mathrm{sel}}}\sum_{i\in D_{\mathrm{sel}}}\mathbf 1\{\widehat y_s(X_i,A_i,U_i)=Y_i\}.
\end{align*}
Let the loss function be the misclassification indicator
\begin{align*}
\ell_s(x,a,u,y)=\mathbf 1\{\widehat y_s(x,a,u)\neq y\}.
\end{align*}}
Then we have:
\begin{align*}
\widehat{\text{Acc}}(s) = 1 - \frac{1}{n_{\text{sel}}} \sum_{i \in D_{\text{sel}}} \ell_s(X_i, A_i, {U_i,} Y_i), \quad \text{Acc}(s) = 1 - E[\ell_s(X,A,{U,}Y)],
\end{align*}
and we also have
\begin{align*}
|\widehat{\text{Acc}}(s) - \text{Acc}(s)| = \left| \frac{1}{n_{\text{sel}}} \sum_{i \in D_{\text{sel}}} \ell_s(X_i, A_i, {U_i,} Y_i) - E[\ell_s(X,A,{U,}Y)] \right|. \end{align*}
For notational convenience, define
\begin{align*}
P_{\mathrm{sel}}h=\frac{1}{n_{\mathrm{sel}}}\sum_{i\in D_{\mathrm{sel}}}h(X_i,A_i,{U_i,}Y_i), \quad Ph=E\!\left[h(X,A,{U,}Y)\right].
\end{align*}
{Since $\widehat f_s(x,a)$ is non-decreasing in $s$, so is $\widehat y_s(x,a,u)$ for every $u$. Define its cutoff on the candidate grid by
\begin{align*}
\kappa(x,a,u) &= \min\left(\{s\in\mathcal S:\widehat y_s(x,a,u)=1\}\cup\{2-\alpha\}\right).
\end{align*}}
Since $2-\alpha>1-\alpha$, this definition also covers observations that are never classified as positive on $\mathcal S$. By monotonicity, for every $s\in\mathcal S$,
\begin{align*}
{\widehat y_s(x,a,u)} &= \mathbf{1}\{{\kappa(x,a,u)}\le s\}.
\end{align*}
Thus, for every $s\in\mathcal S$, the loss function is
\begin{align*}
\ell_s(x,a,{u,}y) = & \mathbf{1}\{\mathbf{1}\{{\kappa(x,a,u)} \leq s\} \neq y\}
=  \mathbf{1}\{y=0, {\kappa(x,a,u)} \leq s\} + \mathbf{1}\{y=1, {\kappa(x,a,u)} > s\} \\
= & \mathbf{1}\{y=1\} + \mathbf{1}\{y=0, {\kappa(x,a,u)} \leq s\} - \mathbf{1}\{y=1, {\kappa(x,a,u)} \leq s\}.
\end{align*}
Therefore, the statistical error can be formulated as
\begin{align*}
(P_{\text{sel}} - P)\ell_s = (P_{\text{sel}} - P)\mathbf{1}\{Y=1\} + (P_{\text{sel}} - P)\mathbf{1}\{Y=0, {\kappa(X,A,U)} \leq s\}\\ - (P_{\text{sel}} - P)\mathbf{1}\{Y=1, {\kappa(X,A,U)} \leq s\}.
\end{align*}
Taking the supremum over $s\in\mathcal S$ and applying the triangle inequality, we obtain
\begin{align} \label{neq:3A}
\sup_{s\in\mathcal S} |(P_{\text{sel}} - P)\ell_s| \leq A_Y + A_0 + A_1 ,\end{align}
where
\begin{align*}
&A_Y = \left|(P_{\text{sel}} - P)\mathbf{1}\{Y=1\}\right|, \quad  A_0 = \sup_{s\in\mathcal S} \left|(P_{\text{sel}} - P)\mathbf{1}\{Y=0, {\kappa(X,A,U)} \leq s\}\right|, \\ & A_1 = \sup_{s\in\mathcal S} \left|(P_{\text{sel}} - P)\mathbf{1}\{Y=1, {\kappa(X,A,U)} \leq s\}\right|. \end{align*}
Notice that $A_Y$ is the deviation of the empirical mean of the Bernoulli random variable $\mathbf{1}\{Y=1\}$, then by Hoeffding's inequality
\begin{align} \label{neq:3A1}
P\left(A_Y > \sqrt{\frac{\log(6/\delta)}{2n_{\text{sel}}}}\right) \leq \frac{\delta}{3} .
\end{align}
We next control $A_0$. Define the random variable
\begin{align*}
V_0 = \begin{cases} {\kappa(X,A,U)}, & Y=0, \\ 2-\alpha, & Y=1 \end{cases} .\end{align*}
Therefore, we can get
\begin{align*}
\mathbf{1}\{V_0 \leq s\} = \mathbf{1}\{Y=0, {\kappa(X,A,U)} \leq s\}, \quad A_0 = \sup_{s\in\mathcal S} \left|(P_{\text{sel}} - P)\mathbf{1}\{V_0 \leq s\}\right| .
\end{align*}
This quantity is bounded by the supremum distance between the empirical distribution function and the population distribution function of $V_0$. By the Dvoretzky–Kiefer–Wolfowitz inequality, we have
\begin{align} \label{neq:3A2}
P\left(A_0 > \sqrt{\frac{\log(6/\delta)}{2n_{\text{sel}}}}\right) \leq \frac{\delta}{3} .
\end{align}
Similarly, for $A_1$, we can define random variable
\begin{align*}
V_1 = \begin{cases} {\kappa(X,A,U)}, & Y=1, \\ 2-\alpha, & Y=0 \end{cases} .\end{align*}
and obtain
\begin{align*}
\mathbf{1}\{V_1 \leq s\} = \mathbf{1}\{Y=1, {\kappa(X,A,U)} \leq s\}, \quad A_1 = \sup_{s \in \mathcal S} \left|(P_{\text{sel}} - P)\mathbf{1}\{V_1 \leq s\}\right|.
\end{align*}
By the Dvoretzky–Kiefer–Wolfowitz inequality, we have
\begin{align} \label{neq:3A3}
P\left(A_1 > \sqrt{\frac{\log(6/\delta)}{2n_{\text{sel}}}}\right) \leq \frac{\delta}{3} .
\end{align}
In summary, combine inequalities \eqref{neq:3A}-\eqref{neq:3A3}, we can get the selection error bound
\begin{align*}
\epsilon_{\mathrm{sel}} &= \sup_{s\in\mathcal S}\left|\widehat{\mathrm{Acc}}(s)-\mathrm{Acc}(s)\right|=\sup_{s\in\mathcal S}\left|(P_{\mathrm{sel}}-P)\ell_s\right|\le3\sqrt{\frac{\log(6/\delta)}{2n_{\mathrm{sel}}}}.
\end{align*}
\end{proof}

\subsection{\texorpdfstring{{Proof of Lemma}~\ref{lem:tpr_true_score}}{Proof of Lemma 2}}\label{proof:lem4}
\begin{proof}[{Proof of Lemma}~\ref{lem:tpr_true_score}]
{If $\|\widehat\eta-\eta\|_\infty\le\epsilon_\eta$, the fitted and true scores differ by at most $2\epsilon_\eta$. Hence
\begin{align*}
\{S^{(\eta)}(X,a)>t+2\epsilon_\eta\}\subseteq\{S^{(\widehat\eta)}(X,a)>t\}\subseteq\{S^{(\widehat\eta)}(X,a)\ge t\}\subseteq\{S^{(\eta)}(X,a)\ge t-2\epsilon_\eta\}.
\end{align*}
Given $Y=1$ and $A=a$, the quantity $G_a^{(\widehat\eta)}(t,\tau)$ lies between the probabilities of the two middle events. It therefore differs from $G_a^{(\eta)}(t)$ by at most $P(|S^{(\eta)}(X,a)-t|\le2\epsilon_\eta\mid Y=1,A=a)$, which is at most $C_1(2\epsilon_\eta)^\theta$ for $t\in\mathcal N_a(r_1)$ by Assumption~\ref{ass:CDFregularity}, since $2\epsilon_\eta\le r_1$. The result follows from Theorem~\ref{thm:alpha} and the triangle inequality.}
\end{proof}

\subsection{Proof of Theorem \ref{thm:riskUB}}
\begin{proof}[Proof of Theorem \ref{thm:riskUB}]

Fix a realization of the training data and the
calibration group-label pairs satisfying the
conditions of Theorem~\ref{thm:riskUB}. Define
\[
\mathcal E_{\mathrm{syn}}
=
\left\{
\sup_{t\in[-1,1]{,\,\tau\in[0,1]}}
\left|
\widehat G_a^{\mathrm{syn},(\widehat\eta)}(t{,\tau})
-
G_a^{(\widehat\eta)}(t{,\tau})
\right|
\leq\epsilon_a,\quad
\forall a\in\mathcal A
\right\}.
\]
We establish the claimed excess-risk bound
on the event $\mathcal E_{\mathrm{syn}}$.
By the score-estimation bound assumed, we have
\begin{align} \label{eq:thm1_0}
\left|S^{(\widehat\eta)}(X,a) - S^{(\eta)}(X,a)\right| = \left|2\hat{\eta}_{a}(X) - 2{\eta}_{a}(X)\right| \leq 2\epsilon_\eta .
\end{align}
On $\mathcal E_{\mathrm{syn}}$, Lemma~\ref{lem:tpr_true_score} gives, for every $a\in\mathcal A$,
\begin{align*} 
\sup_{t \in \mathcal{N}_a(r_1)} \left|\widehat{G}_a^{\text{syn},(\hat{\eta})}(t) - G_a^{(\eta)}(t)\right| \le \epsilon_a + C_1(2\epsilon_\eta)^\theta\lesssim \epsilon_a + \epsilon_\eta^\theta .
\end{align*}
Particularly, $0 \in \mathcal{N}_a(r_1)$, thus 
\begin{align} \label{eq:thm1_4}
\left|\widehat{G}_a^{\text{syn},(\hat{\eta})}(0) - G_a^{(\eta)}(0)\right| \leq \epsilon_a + C_1(2\epsilon_\eta)^\theta.
\end{align}
Now fix $s=s^* = s_\alpha^*$ and $t_a^* = t_\alpha^*(a, s^*)$, let
\begin{align*} 
\ell = s^*, \qquad u = s^* + \alpha, \quad \tilde{t}_a = \hat{t}_\alpha(a; s^*).
\end{align*}
From equation \eqref{eq:thm1_0}, we have
\begin{align*} 
\{S^{(\eta)}(X,a) > t + 2\epsilon_\eta\}
\subseteq
\{S^{(\widehat\eta)}(X,a) > t\}
\subseteq
\{S^{(\eta)}(X,a) > t - 2\epsilon_\eta\}.
\end{align*}
Thus we obtain
\begin{align*} 
G_a^{(\eta)}(t + 2\epsilon_\eta) \leq G_a^{(\hat{\eta})}(t) \leq G_a^{(\eta)}(t - 2\epsilon_\eta).
\end{align*}
{The same bounds hold for $G_a^{(\hat{\eta})}(t,\tau)$ for every $\tau\in[0,1]$, because $\{S^{(\widehat\eta)}(X,a)\ge t\}
\subseteq
\{S^{(\eta)}(X,a)\ge t-2\epsilon_\eta\}$ and $G_a^{(\eta)}$ is continuous under Assumption~\ref{ass:no_atom}.} Together with {Theorem}~\ref{thm:alpha}, we have
\begin{align} \label{eq:thm1_4.5}
G_a^{(\eta)}(t + 2\epsilon_\eta) - \epsilon_a \leq \widehat{G}_a^{\text{syn},(\hat{\eta})}(t{,\tau}) \leq G_a^{(\eta)}(t - 2\epsilon_\eta) + \epsilon_a{,\qquad\tau\in[0,1]} .
\end{align}
Let $I=[\ell,u]$, where $\ell=s^*$ and $u=s^*+\alpha$, and let $\Pi_I$ denote the Euclidean projection onto $I$. By Proposition~\ref{pro:bayes-optimal}, the oracle target is
\begin{align*}
r_a^* &= \Pi_I\left(G_a^{(\eta)}(0)\right)=G_a^{(\eta)}(t_a^*).
\end{align*}
The estimated target is obtained by projecting the synthetic TPR at zero onto the same interval:
\begin{align*}
\tilde r_a &= \Pi_I\left(\widehat G_a^{\mathrm{syn},(\hat\eta)}(0)\right).
\end{align*}
Since the Euclidean projection onto a closed interval is nonexpansive, Equation~\eqref{eq:thm1_4} implies
\begin{align}\label{eq:thm1_5}
|\tilde r_a-r_a^*| &\le\left|\widehat G_a^{\mathrm{syn},(\hat\eta)}(0)-G_a^{(\eta)}(0)\right|\le\epsilon_a+C_1(2\epsilon_\eta)^\theta.
\end{align}
By the definition of $\rho_a$ in Equation~\eqref{eq:rho}, we have
\begin{align*}
\rho_a-2\epsilon_\eta &\ge\frac{\rho_a}{2},\qquad c_1\left(\frac{\rho_a}{2}\right)^\kappa\ge2^\kappa\left[3\epsilon_a+C_1(2\epsilon_\eta)^\theta\right].
\end{align*}
If $\rho_a=0$, both estimation errors vanish, so the estimated and oracle threshold rules coincide. The desired bound is immediate. We therefore consider $\rho_a>0$, in which case
\begin{align*}
c_1\left(\frac{\rho_a}{2}\right)^\kappa &>3\epsilon_a+C_1(2\epsilon_\eta)^\theta.
\end{align*}
Define the comparison thresholds
\begin{align*}
t_+ &= t_a^*+\rho_a,\qquad t_-=t_a^*-\rho_a.
\end{align*}
Suppose $t_+<1$. Since $\rho_a\le r_2$ and $t_+-2\epsilon_\eta\ge t_a^*+\rho_a/2$, Equation~\eqref{eq:thm1_4.5}, the monotonicity of $G_a^{(\eta)}$, and Assumption~\ref{ass:inverseTPRgrowth} imply that, for every $t\in[t_+,1]$,
\begin{align*}
\widehat G_a^{\mathrm{syn},(\hat\eta)}(t) &\le G_a^{(\eta)}(t-2\epsilon_\eta)+\epsilon_a \le G_a^{(\eta)}\left(t_a^*+\frac{\rho_a}{2}\right)+\epsilon_a \\ &\le G_a^{(\eta)}(t_a^*)-c_1\left(\frac{\rho_a}{2}\right)^\kappa+\epsilon_a =r_a^*-c_1\left(\frac{\rho_a}{2}\right)^\kappa+\epsilon_a \\ &<r_a^*-2\epsilon_a-C_1(2\epsilon_\eta)^\theta \le\tilde r_a.
\end{align*}
Suppose $t_->-1$. Since $\rho_a\le r_2$ and $t_-+2\epsilon_\eta\le t_a^*-\rho_a/2$, the same arguments imply that, for every $t\in[-1,t_-]$,
\begin{align*}
\widehat G_a^{\mathrm{syn},(\hat\eta)}(t) &\ge G_a^{(\eta)}(t+2\epsilon_\eta)-\epsilon_a \\ &\ge G_a^{(\eta)}\left(t_a^*-\frac{\rho_a}{2}\right)-\epsilon_a \ge G_a^{(\eta)}(t_a^*)+c_1\left(\frac{\rho_a}{2}\right)^\kappa-\epsilon_a \\ &=r_a^*+c_1\left(\frac{\rho_a}{2}\right)^\kappa-\epsilon_a >r_a^*+2\epsilon_a+C_1(2\epsilon_\eta)^\theta \ge\tilde r_a.
\end{align*}
{Since Equation~\eqref{eq:thm1_4.5} holds for every $\tau\in[0,1]$, both of the preceding inequalities also hold with $\widehat G_a^{\mathrm{syn},(\hat\eta)}(t)$ replaced by $\widehat G_a^{\mathrm{syn},(\hat\eta)}(t,\tau)$ for any $\tau\in[0,1]$.}

\noindent\textbf{Case (a).} Suppose $\widehat G_a^{\mathrm{syn},(\hat\eta)}(0)>u$. Then $\tilde r_a=u$, and Algorithm~\ref{alg:multi} selects
\begin{align*}
\tilde t_a &= \inf\left\{t\in(0,1]:\widehat G_a^{\mathrm{syn},(\hat\eta)}(t)\le\tilde r_a\right\}.
\end{align*}
If $t_+\ge1$, then $\tilde t_a\le1\le t_+$. Otherwise, the right-side inequality established above implies that $t_+>0$, since $t_+\le0$ would contradict $\widehat G_a^{\mathrm{syn},(\hat\eta)}(0)>\tilde r_a$. Applying that inequality at $t=t_+$ gives
\begin{align*}
\widehat G_a^{\mathrm{syn},(\hat\eta)}(t_+) &\le G_a^{(\eta)}(t_+-2\epsilon_\eta)+\epsilon_a \le G_a^{(\eta)}\left(t_a^*+\frac{\rho_a}{2}\right)+\epsilon_a \\ &\le r_a^*-c_1\left(\frac{\rho_a}{2}\right)^\kappa+\epsilon_a <\tilde r_a.
\end{align*}
Therefore, $t_+$ satisfies the condition defining the infimum, and hence
\begin{align*}
\tilde t_a &\le t_+=t_a^*+\rho_a.
\end{align*}
If $t_-\le0$, then $\tilde t_a\ge0\ge t_-$. Otherwise, for any $t\in(0,t_-]$, the left-side inequality gives
\begin{align*}
\widehat G_a^{\mathrm{syn},(\hat\eta)}(t) &\ge G_a^{(\eta)}(t+2\epsilon_\eta)-\epsilon_a \ge G_a^{(\eta)}\left(t_a^*-\frac{\rho_a}{2}\right)-\epsilon_a \\ &\ge r_a^*+c_1\left(\frac{\rho_a}{2}\right)^\kappa-\epsilon_a >\tilde r_a.
\end{align*}
Thus, no threshold in $(0,t_-]$ satisfies the condition defining the infimum. Consequently,
\begin{align*}
\tilde t_a &\ge t_-=t_a^*-\rho_a.
\end{align*}
Combining the upper and lower bounds yields
\begin{align*}
|\tilde t_a-t_a^*| &\le\rho_a.
\end{align*}
\noindent\textbf{Case (b).} Suppose $\widehat G_a^{\mathrm{syn},(\hat\eta)}(0)<\ell$. Then $\tilde r_a=\ell$, and Algorithm~\ref{alg:multi} selects
{\begin{align*}
\tilde t_a &= \sup\left\{t\in[-1,0]:\widehat G_a^{\mathrm{syn},(\hat\eta)}(t,1)\ge\tilde r_a\right\}.
\end{align*}}
If $t_-\le-1$, then $\tilde t_a\ge-1\ge t_-$. Otherwise, the left-side inequality implies $t_-<0$, since $t_-\ge0$ would contradict $\widehat G_a^{\mathrm{syn},(\hat\eta)}(0)<\tilde r_a$. Thus $t_-\in(-1,0)$, and
\begin{align*}
\widehat G_a^{\mathrm{syn},(\hat\eta)}(t_-{,1}) &\ge G_a^{(\eta)}(t_-+2\epsilon_\eta)-\epsilon_a \ge G_a^{(\eta)}\left(t_a^*-\frac{\rho_a}{2}\right)-\epsilon_a \\ &\ge r_a^*+c_1\left(\frac{\rho_a}{2}\right)^\kappa-\epsilon_a >\tilde r_a.
\end{align*}
Therefore, $t_-$ belongs to the set defining the supremum, which gives
\begin{align*}
\tilde t_a &\ge t_-=t_a^*-\rho_a.
\end{align*}
If $t_+\ge0$, then $\tilde t_a\le0\le t_+$. Otherwise, for any $t\in[t_+,0{]}$, the right-side inequality gives
\begin{align*}
\widehat G_a^{\mathrm{syn},(\hat\eta)}(t{,1}) &\le G_a^{(\eta)}(t-2\epsilon_\eta)+\epsilon_a \le G_a^{(\eta)}\left(t_a^*+\frac{\rho_a}{2}\right)+\epsilon_a \\ &\le r_a^*-c_1\left(\frac{\rho_a}{2}\right)^\kappa+\epsilon_a <\tilde r_a.
\end{align*}
Hence no threshold in $[t_+,0{]}$ satisfies the condition defining the supremum. Consequently,
\begin{align*}
\tilde t_a &\le t_+=t_a^*+\rho_a.
\end{align*}
Combining the two bounds yields
\begin{align*}
|\tilde t_a-t_a^*| &\le\rho_a.
\end{align*}
\noindent\textbf{Case (c).} Suppose $\widehat G_a^{\mathrm{syn},(\hat\eta)}(0)\in[\ell,u]$. Then $\tilde t_a=0$ and $\tilde r_a=\widehat G_a^{\mathrm{syn},(\hat\eta)}(0)$.
Suppose $t_+<0$. Since $0\in[t_+,1]$, the right-side inequality applied at zero implies
\begin{align*}
\widehat G_a^{\mathrm{syn},(\hat\eta)}(0) &\le G_a^{(\eta)}(-2\epsilon_\eta)+\epsilon_a \le G_a^{(\eta)}\left(t_a^*+\frac{\rho_a}{2}\right)+\epsilon_a \\ &\le r_a^*-c_1\left(\frac{\rho_a}{2}\right)^\kappa+\epsilon_a <\tilde r_a=\widehat G_a^{\mathrm{syn},(\hat\eta)}(0).
\end{align*}
This is a contradiction. Therefore, $t_+\ge0$.
Similarly, suppose $t_->0$. Since $0\in[-1,t_-]$, the left-side inequality gives
\begin{align*}
\widehat G_a^{\mathrm{syn},(\hat\eta)}(0) &\ge G_a^{(\eta)}(2\epsilon_\eta)-\epsilon_a \ge G_a^{(\eta)}\left(t_a^*-\frac{\rho_a}{2}\right)-\epsilon_a \\ &\ge r_a^*+c_1\left(\frac{\rho_a}{2}\right)^\kappa-\epsilon_a >\tilde r_a=\widehat G_a^{\mathrm{syn},(\hat\eta)}(0).
\end{align*}
This is also a contradiction. Hence $t_-\le0$.
We conclude that
\begin{align*}
t_a^*-\rho_a &\le0=\tilde t_a\le t_a^*+\rho_a.
\end{align*}
Therefore, $|\tilde t_a-t_a^*|\le\rho_a$. Combining Cases (a)--(c) gives, for every $a\in\mathcal A$,
\begin{align}\label{eq:thm1_6}
|\tilde t_a-t_a^*| &\le\rho_a=4\left[\epsilon_\eta+\left\{\frac{3\epsilon_a+C_1(2\epsilon_\eta)^\theta}{c_1}\right\}^{1/\kappa}\right].
\end{align}

{Let $\tilde\tau_a=\widehat\tau_\alpha(a;s^*)$ denote the boundary probability selected together with $\tilde t_a$. By the construction in Algorithm~\ref{alg:multi}, $\widehat G_a^{\mathrm{syn},(\hat\eta)}(\tilde t_a,\tilde\tau_a)=\tilde r_a$ in all three cases. On $\mathcal E_{\mathrm{syn}}$, therefore,
\begin{align*}
\left|G_a^{(\hat\eta)}(\tilde t_a,\tilde\tau_a)-\tilde r_a\right| &\le\epsilon_a.
\end{align*}
Since Equation~\eqref{eq:thm1_6} and the condition $\rho_a\le r_1$ imply $\tilde t_a\in\mathcal N_a(r_1)$, the argument in the proof of Lemma~\ref{lem:tpr_true_score} yields
\begin{align*}
\left|G_a^{(\eta)}(\tilde t_a)-G_a^{(\hat\eta)}(\tilde t_a,\tilde\tau_a)\right| &\le C_1(2\epsilon_\eta)^\theta.
\end{align*}}
Combining the two inequalities gives
\begin{align}\label{eq:thm1_8}
\left|G_a^{(\eta)}(\tilde t_a)-\tilde r_a\right| &\le\left|G_a^{(\eta)}(\tilde t_a)-G_a^{(\hat\eta)}(\tilde t_a{,\tilde\tau_a})\right|+\left|G_a^{(\hat\eta)}(\tilde t_a{,\tilde\tau_a})-\tilde r_a\right|\le\epsilon_a+C_1(2\epsilon_\eta)^\theta.
\end{align}
Recall that $r_a^*=G_a^{(\eta)}(t_a^*)$. Applying the triangle inequality to Equations~\eqref{eq:thm1_5} and~\eqref{eq:thm1_8}, we obtain
\begin{align}\label{eq:thm1_9}
\left|G_a^{(\eta)}(\tilde t_a)-G_a^{(\eta)}(t_a^*)\right| &\le\left|G_a^{(\eta)}(\tilde t_a)-\tilde r_a\right|+|\tilde r_a-r_a^*|\le2\epsilon_a+2C_1(2\epsilon_\eta)^\theta.
\end{align}

{The classifier returned by Algorithm~\ref{alg:multi} at $s^*$ is
\begin{align*}
\widehat f_{s^*}(x,a)=(1-\tilde\tau_a)\,\mathbf 1\{S^{(\hat\eta)}(x,a)>\tilde t_a\}+\tilde\tau_a\,\mathbf 1\{S^{(\hat\eta)}(x,a)\ge\tilde t_a\}.
\end{align*}
Since $R(f)$ is linear in $f$ within each group, it suffices to bound the disagreement probability for the strict- and weak-threshold rules in each group. We give the argument for the strict rule. For the weak rule, the same inclusions hold with $S^{(\hat\eta)}(X,a)\ge\tilde t_a$ in place of $S^{(\hat\eta)}(X,a)>\tilde t_a$.}

Write
\begin{align*}
&f_{s^*}^*(x,a) = \mathbf{1}\{S^{(\eta)}(x,a) > t_a^*\}, \quad \tilde{f}_{s^*}(x,a) = \mathbf{1}\{S^{(\hat{\eta})}(x,a) > \tilde{t}_a\}.
\end{align*}
By the score and threshold bounds in Equations~\eqref{eq:thm1_0} and~\eqref{eq:thm1_6},
\begin{align} \label{eq:thm1_10}
    \left\{\mathbf{1}\{S^{(\eta)}(X,a) > t_a^*\} \neq \mathbf{1}\{S^{(\hat{\eta})}(X,a) > \tilde{t}_a\}\right\} \subseteq \left\{\left|S^{(\eta)}(X,a) - t_a^*\right| \leq 2\epsilon_\eta + \rho_a\right\}.
\end{align}

For any group $a$, the difference between the oracle and estimated classification decisions can be decomposed into the effect of score estimation at the estimated threshold and the effect of threshold estimation under the true score. In particular, Equation~\eqref{eq:thm1_0} implies
\begin{align*}
\left\{\mathbf{1}\{S^{(\eta)}(X,a)>\tilde t_a\}\neq\mathbf{1}\{S^{(\hat\eta)}(X,a)>\tilde t_a\}\right\} &\subseteq\left\{|S^{(\eta)}(X,a)-\tilde t_a|\le2\epsilon_\eta\right\}.
\end{align*}
Since Equation~\eqref{eq:thm1_6} and $\rho_a\le r_1$ imply $\tilde t_a\in\mathcal N_a(r_1)$, Assumption~\ref{ass:CDFregularity} applies at $\tilde t_a$. Combining this observation with Equation~\eqref{eq:thm1_9}, we obtain
\begin{align*}
&P\left(f_{s^*}^*(X,a)\neq\tilde f_{s^*}(X,a)\mid Y=1,A=a\right) \\ &=\mathbb E\left[\left|\mathbf{1}\{S^{(\eta)}(X,a)>t_a^*\}-\mathbf{1}\{S^{(\hat\eta)}(X,a)>\tilde t_a\}\right|\mid Y=1,A=a\right] \\ &\le\mathbb E\left[\left|\mathbf{1}\{S^{(\eta)}(X,a)>t_a^*\}-\mathbf{1}\{S^{(\eta)}(X,a)>\tilde t_a\}\right|\mid Y=1,A=a\right] \\ &\quad+\mathbb E\left[\left|\mathbf{1}\{S^{(\eta)}(X,a)>\tilde t_a\}-\mathbf{1}\{S^{(\hat\eta)}(X,a)>\tilde t_a\}\right|\mid Y=1,A=a\right] \\ &=\left|G_a^{(\eta)}(\tilde t_a)-G_a^{(\eta)}(t_a^*)\right|+P\left(\mathbf{1}\{S^{(\eta)}(X,a)>\tilde t_a\}\neq\mathbf{1}\{S^{(\hat\eta)}(X,a)>\tilde t_a\}\mid Y=1,A=a\right) \\ &\le\left|G_a^{(\eta)}(\tilde t_a)-G_a^{(\eta)}(t_a^*)\right|+P\left(|S^{(\eta)}(X,a)-\tilde t_a|\le2\epsilon_\eta\mid Y=1,A=a\right) \\ &\le\left|G_a^{(\eta)}(\tilde t_a)-G_a^{(\eta)}(t_a^*)\right|+C_1(2\epsilon_\eta)^\theta \le2\epsilon_a+3C_1(2\epsilon_\eta)^\theta.
\end{align*}
We next control the disagreement probability among negative-class observations. {By}~\eqref{eq:thm1_10}, disagreement between the two classifiers can occur only within a neighborhood of the oracle threshold. Since $2\epsilon_\eta+\rho_a\le r_{\mathrm{lr},a}$, we have
\begin{align*}
\left\{x:f_{s^*}^*(x,a)\neq\tilde f_{s^*}(x,a)\right\} &\subseteq\left\{x:\left|S^{(\eta)}(x,a)-t_a^*\right|\le2\epsilon_\eta+\rho_a\right\} \\ &\subseteq\left\{x:\left|S^{(\eta)}(x,a)-t_a^*\right|\le r_{\mathrm{lr},a}\right\} =\mathcal B_a(r_{\mathrm{lr},a}).
\end{align*}
The disagreement set is therefore contained in the neighborhood specified by Assumption~\ref{ass:Y0}. Applying that assumption and then using the positive-class disagreement bound gives
\begin{align}
&P\left(Y=0,A=a,f_{s^*}^*(X,a)\neq\tilde f_{s^*}(X,a)\right)\notag \\ &\le C_{\mathrm{lr},a}P\left(Y=1,A=a,f_{s^*}^*(X,a)\neq\tilde f_{s^*}(X,a)\right)\notag \\ &=C_{\mathrm{lr},a}p_{1,a}P\left(f_{s^*}^*(X,a)\neq\tilde f_{s^*}(X,a)\mid Y=1,A=a\right)\notag \\ &\le C_{\mathrm{lr},a}p_{1,a}\left[2\epsilon_a+3C_1(2\epsilon_\eta)^\theta\right]\label{eq:thm1_11}.
\end{align}
The excess risk is bounded by the probability of disagreement. Summing the two class bounds over groups and averaging over the strict and weak rules within each group gives
\begin{align*}
R(\widehat f_{s^*})-R(f_\alpha^*) &\le \sum_{a\in\mathcal A}p_{1,a}(1+C_{\mathrm{lr},a})\left[2\epsilon_a+3C_1(2\epsilon_\eta)^\theta\right]
\\ &\lesssim \max_{a\in\mathcal A}\epsilon_a+\epsilon_\eta^\theta,
\end{align*}
since $C_{\mathrm{lr},a}$ is uniformly bounded and $\sum_{a\in\mathcal A}p_{1,a}\le1$.

Now by {Lemma}~\ref{lem:selection_error} and {Algorithm}~\ref{alg:multi}, we know
\begin{align*}
\hat{s} = \arg\max_{s \in \mathcal{S}} \widehat{\text{Acc}}(s).
\end{align*}
Then we have
\begin{align*}
\text{Acc}(\hat{s}) &\geq \widehat{\text{Acc}}(\hat{s}) - \epsilon_{\text{sel}} \geq \widehat{\text{Acc}}(s^*) - \epsilon_{\text{sel}} \geq \text{Acc}(s^*) - 2\epsilon_{\text{sel}}.
\end{align*}
On the other hand,
\begin{equation}
\begin{aligned} \label{eq:thm1_sel}
R(\hat{f}_{\hat{s}}) &= 1 - \text{Acc}(\hat{s}) \leq 1 - \text{Acc}(s^*) + 2\epsilon_{\text{sel}} = R(\hat{f}_{s^*}) + 2\epsilon_{\text{sel}}.
\end{aligned}
\end{equation}
Combining Equation~\eqref{eq:thm1_sel} with the preceding risk bound gives
\begin{align*}
R(\hat{f}_{\hat{s}})-R(f_\alpha^*)\lesssim \epsilon_{\mathrm{sel}}+\max_{a\in\mathcal A}\epsilon_a+\epsilon_\eta^\theta.
\end{align*}

Finally, conditional on the training-data realization
and calibration group-label pairs specified, Theorem~\ref{thm:alpha} implies that
\[
\mathbb P\left(
\mathcal E_{\mathrm{syn}}
\,\middle|\,
\mathcal D_{\mathrm{tr}},
\{(A_i,Y_i):i\in\mathcal D_{\mathrm{cal}}\}
\right)
\geq 1-\delta.
\]
Since the preceding excess-risk bound holds on
$\mathcal E_{\mathrm{syn}}$ for every realization of the
selection sample, the claimed conditional
probability guarantee follows.
\end{proof}

\section{Compatibility of the Conditional Interaction Structures}\label{app:structure-compatibility}
\begin{proposition}[Compatibility of the Conditional Interaction Structures]\label{prop:conditional-compatibility}
Fix $1\le q<d$. Let $\{\eta_a:a\in\mathcal A\}$ be any family of conditional class probability functions satisfying the order-$q$ representation in Assumption~\ref{ass:eta_ANOVA}, and let $\{\mu_a^+:a\in\mathcal A\}$ be any family of probability measures satisfying the order-$q$ representation in Assumption~\ref{ass:A2}. Suppose that $0<\eta_a(x)<1$ for every $a\in\mathcal A$ and $x\in\mathcal X$, and that
\begin{align*}
\int_{\mathcal X}\frac{1}{\eta_a(x)}\,\mu_a^+(dx) &<\infty,\qquad \forall a\in\mathcal A.
\end{align*}
Then the prescribed conditional quantities can be jointly realized by a distribution of $(X,Y,A)$. Moreover, if the class probability functions are uniformly bounded away from zero and one, the two conditional model classes are variation independent.
\end{proposition}
\begin{proof}
Fix $a\in\mathcal A$. Define
\begin{align*}
Z_a:=\int_{\mathcal X}\frac{1}{\eta_a(x)}\,\mu_a^+(dx),\qquad \pi_a:=Z_a^{-1},\qquad \nu_a(B):=\pi_a\int_B\frac{1}{\eta_a(x)}\,\mu_a^+(dx).
\end{align*}
Since $0<\eta_a(x)<1$ and $Z_a<\infty$, we have $0<\pi_a<1$ and $\nu_a(\mathcal X)=\pi_a Z_a=1$, so $\nu_a$ is a probability measure. Choose any $p_a>0$ with $\sum_{a\in\mathcal A}p_a=1$. We construct a joint distribution of $(X,Y,A)$ by defining, for every $a\in\mathcal A$, $B\in\mathcal B(\mathcal X)$, and $y\in\{0,1\}$,
\begin{align*}
P(A=a,X\in B,Y=y):=p_a\int_B\eta_a(x)^y\{1-\eta_a(x)\}^{1-y}\,\nu_a(dx).
\end{align*}
This defines a probability distribution because $\nu_a$ is a probability measure and $\eta_a(x)\in(0,1)$. By construction, the conditional class probability satisfies $P(Y=1\mid X=x,A=a)=\eta_a(x)=x_a^{(q)\top}b(x)$, as required by Assumption~\ref{ass:eta_ANOVA}. Moreover,
\begin{align*}
P(Y=1\mid A=a)=\int_{\mathcal X}\eta_a(x)\,\nu_a(dx)=\pi_a\int_{\mathcal X}\mu_a^+(dx)=\pi_a.
\end{align*}
Thus, under the constructed joint distribution,
\begin{align*}
\pi_a=P(Y=1\mid A=a),\qquad \nu_a(B)=P(X\in B\mid A=a).
\end{align*}
Consequently, for every $B\in\mathcal B(\mathcal X)$,
\begin{align*}
P(X\in B\mid Y=1,A=a)=\frac{1}{\pi_a}\int_B\eta_a(x)\,\nu_a(dx)=\mu_a^+(B)=x_a^{(q)\top}C(B).
\end{align*}
Thus, the same joint distribution satisfies Assumptions~\ref{ass:eta_ANOVA} and~\ref{ass:A2} simultaneously. The prescribed families $\{\eta_a\}$ and $\{\mu_a^+\}$ can be chosen independently within their respective model classes, subject to the stated positivity and integrability conditions, and the group probabilities $\{p_a\}$ can be chosen arbitrarily subject to positivity and normalization. In contrast, $\pi_a$ and $\nu_a$ are uniquely determined by the prescribed $\eta_a$ and $\mu_a^+$. Finally, if the class probability functions are uniformly bounded away from zero and one, the integrability condition holds for every admissible $\mu_a^+$, establishing the claimed joint compatibility.
\end{proof}

\section{Robustness to Approximate Interaction Structures}\label{app:approx-structure}
\subsection{Estimation under Approximate Interaction Structures}\label{app:approx-estimation}
\begin{proposition}[Score Estimation with Approximate Bias]\label{prop:approx-score}
Under the approximate score structure in Equation~\eqref{eq:approx-structure} and the remaining conditions of Theorem~\ref{thm:eta_error}, the estimator in Algorithm~\ref{alg:eta} satisfies, with probability at least $1-\delta_\eta$,
\begin{align*}
\|\widehat\eta-\eta\|_\infty\le\bar\epsilon_\eta=\epsilon_\eta+(1+C_w)\Delta_\eta.
\end{align*}
\end{proposition}

\begin{proof}
For score estimation, the polynomial reproduction identity in Equation~\eqref{eq:lem1_2.1} still gives $\sum_iw_i(a,x)x_{A_i}^{(q)\top}T_{r_\beta,x}b(X_i)=x_a^{(q)\top}b(x)$. Compared with the error decomposition in Equation~\eqref{eq:lem1_3}, the approximate structure introduces the additional term
\begin{align*}
\sum_iw_i(a,x)\left\{\eta_{A_i}(X_i)-x_{A_i}^{(q)\top}b(X_i)\right\}+x_a^{(q)\top}b(x)-\eta_a(x),
\end{align*}
whose absolute value is bounded, by Equation~\eqref{eq:approx-structure} and the weight bound in Equation~\eqref{eq:lem1_2.3}, as
\begin{align*}
\left|\sum_iw_i(a,x)\left\{\eta_{A_i}(X_i)-x_{A_i}^{(q)\top}b(X_i)\right\}+x_a^{(q)\top}b(x)-\eta_a(x)\right|\le(1+C_w)\Delta_\eta.
\end{align*}
The stochastic term remains centered at the true $\eta$, while the Taylor remainder is unchanged. Applying the remaining bounds in the proof of Theorem~\ref{thm:eta_error} and the nonexpansiveness of projection onto $[0,1]$ yields $\|\widehat\eta-\eta\|_\infty\le\bar\epsilon_\eta$.

\end{proof}

\begin{proposition}[Synthetic TPR Estimation with Approximate Bias]\label{prop:approx-tpr}
Under the approximate distributional structure in Equation~\eqref{eq:approx-structure} and the remaining conditions of Theorem~\ref{thm:alpha}, the estimator in Algorithm~\ref{alg:syntpr} satisfies, with probability at least $1-\delta_{\mathrm{syn}}$,
\begin{align*}
\sup_{t\in[-1,1]{,\,\tau\in[0,1]}}\left|\widehat G_a^{\mathrm{syn},(\widehat\eta)}(t{,\tau})-G_a^{(\widehat\eta)}(t{,\tau})\right|\le\bar\epsilon_a=\epsilon_a+(1+\|\omega_a^\star\|_1)\Delta_\mu,\qquad \forall a\in\mathcal A.
\end{align*}
\end{proposition}

\begin{proof}
For synthetic TPR estimation, the balancing constraint in Equation~\eqref{pro:1} and the approximate distributional structure give, for every measurable set $B$,
\begin{align*}
\left|\mu_a^+(B)-\sum_{b\in\mathcal D_1}\omega_{a,b}^\star\mu_b^+(B)\right|\le\left(1+\sum_{b\in\mathcal D_1}|\omega_{a,b}^\star|\right)\Delta_\mu.
\end{align*}
Unlike the exact identity in Equation~\eqref{eq:syn_distribution_identity}, this representation now has a bounded approximation error. Conditional on the fitted scores and calibration group-label pairs, the synthetic estimator is centered at the weighted donor probabilities rather than $G_a^{(\widehat\eta)}(t)$. Nevertheless, the concentration argument in the proof of Theorem~\ref{thm:alpha}, including Equation~\eqref{eq:lem2_2}, remains unchanged and gives
\begin{align*}
\sup_{t\in[-1,1]}\left|\widehat G_a^{\mathrm{syn},(\widehat\eta)}(t)-\sum_{b\in\mathcal D_1}\omega_{a,b}^\star P(2\widehat\eta_a(X)-1>t\mid Y=1,A=b,\widehat\eta)\right|\le\epsilon_a.
\end{align*}
Applying the preceding distributional bound to $\{x:2\widehat\eta_a(x)-1>t\}$ and using the triangle inequality yields $\sup_t|\widehat G_a^{\mathrm{syn},(\widehat\eta)}(t)-G_a^{(\widehat\eta)}(t)|\le\bar\epsilon_a$. A union bound over the two estimation events {gives the bound for $\tau=0$. Since the distributional bound applies to every measurable set, including $\{x:2\widehat\eta_a(x)-1\ge t\}$, the extension to $\tau\in[0,1]$ follows as in the proof of Theorem~\ref{thm:alpha}.}

\end{proof}

\subsection{Fairness and Excess-Risk Guarantees under Approximate Structures}\label{app:approx-classification}
\begin{corollary}[Fairness under Approximate Structures]\label{cor:approx-fairness}
Under the conditions of Proposition~\ref{prop:approx-tpr}, conditional on the required calibration configuration, with probability at least $1-\delta_{\mathrm{syn}}$, Algorithm~\ref{alg:multi} satisfies
\begin{align*}
\mathcal U_{\mathrm{EOO}}^{(\mathrm{range})}(\widehat f_{\widehat s})\le\alpha+2\max_{a\in\mathcal A}\bar\epsilon_a.
\end{align*}
\end{corollary}
\begin{proof}
{Proposition~\ref{prop:approx-tpr} gives $\sup_{t,\tau}|\widehat G_a^{\mathrm{syn},(\widehat\eta)}(t,\tau)-G_a^{(\widehat\eta)}(t,\tau)|\le\bar\epsilon_a$ uniformly over all groups. The proof of Theorem~\ref{thm:unfairness_under_control} uses only this uniform error bound and the construction of the threshold pair in Algorithm~\ref{alg:multi}. Therefore,
\begin{align*}
s-\bar\epsilon_a\le G_a^{(\widehat\eta)}\bigl(\widehat t_\alpha(a;s),\widehat\tau_\alpha(a;s)\bigr)\le s+\alpha+\bar\epsilon_a,\qquad \forall a\in\mathcal A,\ s\in\mathcal S.
\end{align*}}
Taking the maximum TPR difference across groups gives the asserted bound. Since the event holds uniformly over $s\in\mathcal S$, the result also applies to the selected $\widehat s$.
\end{proof}

\begin{corollary}[Excess Risk under Approximate Structures]\label{cor:approx-risk}
Suppose the conditions of Propositions~\ref{prop:approx-score} and~\ref{prop:approx-tpr}, {Assumptions~\ref{ass:no_atom} and~\ref{ass:regularity}} hold, and $s_\alpha^*\in\mathcal S$. Let $\bar\rho_a$ be defined in Equation~\eqref{eq:approx-rho}, and assume that, for every $a\in\mathcal A$,
\begin{align*}
2\bar\epsilon_\eta\le r_1,\qquad \bar\rho_a\le r_1\wedge r_2,\qquad 2\bar\epsilon_\eta+\bar\rho_a\le r_{\mathrm{lr},a}.
\end{align*}
Then, conditional on the required sample configurations, with probability at least $1-\delta_\eta-\delta_{\mathrm{syn}}-\delta_{\mathrm{sel}}$,
\begin{align*}
R(\widehat f_{\widehat s})-R(f_\alpha^*)\lesssim\epsilon_{\mathrm{sel}}+\max_{a\in\mathcal A}\bar\epsilon_a+\bar\epsilon_\eta^\theta.
\end{align*}
\end{corollary}
\begin{proof}
Work on the estimation events in Propositions~\ref{prop:approx-score} and~\ref{prop:approx-tpr}. The score bound gives $|S^{(\widehat\eta)}(x,a)-S^{(\eta)}(x,a)|\le2\bar\epsilon_\eta$. By Assumption~\ref{ass:CDFregularity} and the synthetic TPR bound,
\begin{align*}
\sup_{t\in\mathcal N_a(r_1)}\left|\widehat G_a^{\mathrm{syn},(\widehat\eta)}(t)-G_a^{(\eta)}(t)\right|\le\bar\epsilon_a+C_1(2\bar\epsilon_\eta)^\theta.
\end{align*}
Moreover, the score perturbation implies the following counterpart of Equation~\eqref{eq:thm1_4.5}:
\begin{align*}
G_a^{(\eta)}(t+2\bar\epsilon_\eta)-\bar\epsilon_a\le\widehat G_a^{\mathrm{syn},(\widehat\eta)}(t{,\tau})\le G_a^{(\eta)}(t-2\bar\epsilon_\eta)+\bar\epsilon_a{,\qquad\tau\in[0,1]}.
\end{align*}

Fix $s^*=s_\alpha^*$ and retain the notation $\tilde t_a$, $r_a^*$, and $\tilde r_a$ from the proof of Theorem~\ref{thm:riskUB}. By the nonexpansiveness of projection onto $[s^*,s^*+\alpha]$, the preceding TPR bound gives
\begin{align*}
|\tilde r_a-r_a^*|\le\bar\epsilon_a+C_1(2\bar\epsilon_\eta)^\theta.
\end{align*}
For $\bar\rho_a>0$, its definition in Equation~\eqref{eq:approx-rho} ensures
\begin{align*}
\bar\rho_a-2\bar\epsilon_\eta\ge\frac{\bar\rho_a}{2},\qquad c_1\left(\frac{\bar\rho_a}{2}\right)^\kappa>3\bar\epsilon_a+C_1(2\bar\epsilon_\eta)^\theta.
\end{align*}
Consequently, the comparison-threshold argument in the proof of Theorem~\ref{thm:riskUB} applies with $\bar\epsilon_\eta$, $\bar\epsilon_a$, and $\bar\rho_a$ in place of $\epsilon_\eta$, $\epsilon_a$, and $\rho_a$. The two threshold barriers and the original three cases yield
\begin{align*}
|\tilde t_a-t_a^*|\le\bar\rho_a.
\end{align*}
The zero-error case follows directly from the same threshold argument.

By the score and threshold bounds, disagreement between the oracle and fitted classifiers can occur only when $|S^{(\eta)}(X,a)-t_a^*|\le2\bar\epsilon_\eta+\bar\rho_a$. As in the proof of Theorem~\ref{thm:riskUB}, the TPR comparison and Assumption~\ref{ass:CDFregularity} bound the positive-class disagreement probability in group $a$ by $2\bar\epsilon_a+3C_1(2\bar\epsilon_\eta)^\theta$. Since $2\bar\epsilon_\eta+\bar\rho_a\le r_{\mathrm{lr},a}$, Assumption~\ref{ass:Y0} applies on the disagreement set. Summing over groups and applying the selection bound in Lemma~\ref{lem:selection_error} gives
\begin{align*}
R(\widehat f_{\widehat s})-R(f_\alpha^*) &\le 2\epsilon_{\mathrm{sel}}+\sum_{a\in\mathcal A}p_{1,a}(1+C_{\mathrm{lr},a})\left[2\bar\epsilon_a+3C_1(2\bar\epsilon_\eta)^\theta\right]\\
&\lesssim \epsilon_{\mathrm{sel}}+\max_{a\in\mathcal A}\bar\epsilon_a+\bar\epsilon_\eta^\theta.
\end{align*}
A union bound over the score, synthetic TPR, and selection events completes the proof.

\end{proof}

\end{document}